\documentclass[10pt,twocolumn,letterpaper]{article}

\usepackage[pagenumbers]{cvpr} 

\definecolor{cvprblue}{rgb}{0.21,0.49,0.74}
\usepackage[pagebackref,breaklinks,colorlinks,allcolors=cvprblue]{hyperref}
\usepackage{multirow}
\usepackage{algorithm}
\usepackage{algorithmic}
\usepackage{dsfont}
\usepackage{fancyhdr}

\fancypagestyle{preprint}{
    \fancyhf{}
    \fancyfoot[L]{\small Preprint}
    \fancyfoot[C]{\thepage}

}

\def\confName{CVPR}
\def\confYear{2027}

\title{What, Where, and How: Understanding and Unlearning Visual Features in Diffusion Models}
\author{Arani Roy\\
Purdue University\\
{\tt\small roy173@purdue.edu}
\and
Kaushik Roy\\
Purdue University\\
{\tt\small kaushik@purdue.edu}
}

\begin{document}
\maketitle
\thispagestyle{preprint}

\begin{abstract}
Concept unlearning aims to erase unwanted knowledge from pretrained diffusion models while preserving their generative capabilities. While existing approaches target complete semantic concepts (e.g. art styles, objects, identities), fine-grained visual features, like facial expressions, colors, textures, and object states, pose a distinct challenge: they are shared across diverse concepts and often entangled with semantic information that must be retained. In this work, we take the first steps toward visual feature unlearning by addressing three fundamental questions: \textbf{what} constitutes a visual feature, \textbf{where} does it influence generation, and \textbf{how} can it be selectively removed? First, we investigate the representation geometry of visual features, examining their dimensionality, transferability, and entanglement with neighboring features and underlying concepts. Our analysis reveals that features show compact and transferable semantic representations, yet geometric compactness does not necessarily imply disentanglement or selective removability. Second, tracking feature dynamics across attention layers and denoising steps exposes asymmetric representations and localized editing trade-offs between feature removal and content preservation. Guided by these insights, we introduce a \textbf{training-free, closed-form} unlearning framework that leverages feature geometry and layerwise localization to suppress targeted attributes while preserving related concepts. Ultimately, our findings and framework provide a principled foundation for fine-grained feature unlearning in generative diffusion models.
\end{abstract}
\section{Introduction}
\label{sec:intro}
Recent advances in concept unlearning have enabled text-to-image
(T2I) diffusion models to selectively suppress unwanted visual
concepts while preserving their broader generative capabilities
\cite{lu2026concepts, kim2025comprehensive, xie2025erasing}.
These methods primarily target coarse-grained concepts, like
objects, identities, and artistic styles, whose representations
show structured organization in the model's semantic space
\cite{wang2020understanding, roy2026heart}.
However, not all visual knowledge can be described through
standalone concepts. Many aspects of an image are determined by
fine-grained features, such as facial expressions, colors,
textures, and object states, that modify how an entity appears
rather than what it is. A person may be smiling or crying, a
car may be rusty or polished, and the same visual feature may
appear across numerous otherwise unrelated concepts.
Unlike coarse-grained concepts, these features are shared
across different entities and coexist with other attributes,
making their selective removal a distinct and challenging problem.

Despite extensive progress in concept unlearning \cite{gandikota2023erasing, gandikota2024unified,
biswas2026cure, lu2024mace, lee2025localized,
thakral2025fine}, feature-level unlearning remains largely unexplored. Existing methods focus on erasing individual semantic concepts while preserving unrelated
concepts \cite{gandikota2024unified, thakral2025fine,
lee2025localized, xie2025erasing}, or offer reversible attribute steering
\cite{gandikota2025sliderspace, kim2025concept,
roy2026heart}. Note that here, reversible attribute steering means increasing or decreasing the strength of a visual feature associated with a concept in diffusion representation spaces (text embedding space, cross-attention space etc.), such as aging or de-aging a person, without permanently removing the feature from the model's weights. Feature unlearning, however,
introduces a dual-preservation challenge: suppressing
a target feature across diverse parent concepts while
preserving the underlying entities as well as semantically
distinct attributes. For example, unlearning
\emph{smiling} requires suppressing smiles across
identities without degrading the subjects themselves or
unrelated expressions such as \emph{crying}.
Since features are shared across concepts and may overlap
with neighboring attributes, directly applying conventional
concept erasure can result in incomplete removal or
unintended changes to retained visual information
(Appendix~\ref{concept_control_feature}).

Addressing this challenge requires understanding how visual
features are organized within diffusion models. While
prior studies have explored the geometric structure of
semantic concepts in text-conditioning spaces \emph{(concepts lying on a hyperspherical manifold rather than linear subspaces)}
\cite{wang2020understanding, roy2026heart}, the
representations of fine-grained features and their
relationships with other semantic information remain
poorly understood. Particularly, do shared features
occupy consistent directions across diverse concepts?
How do these directions relate to parent concepts and
neighboring attributes? Furthermore, feature information
may be distributed differently across the diffusion
architecture, raising another important question:
where can a target feature be selectively removed
without disrupting retained semantics?

To address these questions, we systematically investigate
the intrinsic geometry of fine-grained visual features
in diffusion models. Surprisingly, our analysis of the
normalized text-conditioning hypersphere using
\emph{Principal Geodesic Analysis (PGA)}
\cite{fletcher2004principal} reveals that much of the
feature-associated variation can be captured by only a few
dominant geodesic directions, even across diverse parent
concepts. More importantly, we uncover \textbf{selective
geometric entanglement}: feature directions remain largely
distinct from the principal variations of their parent
concepts but may overlap with semantically
related attributes. For example, \emph{smiling} shares
considerable geometric structure with \emph{happy} and
\emph{laughing}, while having minimal overlap with
\emph{crying} or \emph{frowning}. These findings suggest
that feature removal can preserve the underlying concepts
and semantically distinct attributes while affecting closely related features. We further check how
these geometric relationships influence the trade-off between feature removal and semantic preservation during
image generation. Beyond the conditioning space, we examine feature information across text-conditioning tokens,
cross-attention layers, and denoising timesteps to identify
where target features can be most selectively suppressed.

Guided by these findings, we introduce a
\textbf{geometry-aware, training-free framework} for fine-grained \textbf{feature unlearning}. Our method leverages the compact structure of feature representations and their geometric  relationships with retained semantics to formulate a constrained unlearning
objective. We derive closed-form updates to the cross-attention key and value projections in U-Net-based models (SD1.5 \cite{rombach2022high} and SDXL \cite{podell2023sdxl}), and to the text-conditioning input projections in diffusion transformers (DiT) (SD3-Medium \cite{esser2024scaling} and FLUX \cite{flux2024}). 

Our main contributions address three fundamental questions
of feature unlearning: \emph{what} constitutes a visual
feature, \emph{where} it can be selectively removed,
and \emph{how} to achieve its removal while preserving
retained semantics.
\begin{itemize}
    \item \textbf{What: Feature representation geometry.}
    We reveal the compact, low-dimensional structure of visual features and their selective geometric entanglement with semantically related attributes. (Section \ref{sec:feature_geometry})

    \item \textbf{Where: Feature localization and separability.}
    We analyze feature representations across tokens, diffusion layers, and denoising timesteps to identify where selective removal best preserves
    retained semantics. (Section \ref{sec:feature_localization})

    \item \textbf{How: Geometry-aware feature unlearning.}
    We introduce one of the first training-free, closed-form feature-unlearning framework that uses feature geometry and explicit preservation constraints to unlearn target features
    through weight updates. (Section \ref{sec:method})
\end{itemize}

\section{Related Work}
\label{sec:related}

\noindent\textbf{Concept Unlearning in Diffusion Models.}
Prior approaches suppress unwanted concepts through model fine-tuning \cite{gandikota2023erasing, lu2024mace},
closed-form weight editing
\cite{gandikota2024unified, das2026now, zhang2026closed}, or inference-time suppression \cite{lee2025localized}.
Recent methods further explore geometric subspace projections, semantic neighborhood preservation, and selective concept
erasure to minimize collateral damage
\cite{shi2026neighbor, vardhana2026generase, biswas2026cure}. While these methods have advanced concept-level erasure, their applicability to shared visual features and the associated erasure-preservation trade-offs remains unexplored.

\noindent\textbf{Visual Attribute Control and Feature Editing.}
Existing attribute-control methods primarily rely on
learned or fine-tuned semantic sliders
\cite{gandikota2025sliderspace, kim2025concept}
or training-free, inference-time manipulation of
feature representations \cite{roy2026heart}.
These approaches enable continuous control over visual
properties such as age, expressions, and appearance.
However, attribute steering is less
restrictive, as it only modifies feature expression
during generation without requiring the underlying
feature knowledge to be removed from the model.
In contrast, feature unlearning requires fine-grained suppression across diverse concepts while preserving other visual properties encoded in the same model weights.

\noindent\textbf{Geometry of Semantic Representations.}
Prior studies have examined the interpretability and 
compositionality of visual attributes in vision-language
representations \cite{gandelsman2024interpreting,
trager2023linear}, while others have investigated
the hyperspherical geometry of semantic concepts
\cite{wang2020understanding, roy2026heart}.
However, these studies primarily focus on understanding
representation structure rather than its implications
for feature unlearning, and do not examine
feature geometry across diffusion text-conditioning spaces,
including CLIP- and T5-based encoders. We address this gap by analyzing feature-specific geometry and semantic overlap, and leveraging these properties for selective unlearning.

\section{Feature Unlearning: Problem Formulation}
\label{sec:formulation}

\noindent\textbf{Preliminaries.}
Consider a pretrained text-to-image (T2I) diffusion model
$p_{\theta}(\mathbf{x}\mid\mathbf{c})$, parameterized by
$\theta$, where $\mathbf{x}$ denotes a generated image and
$\mathbf{c}=E(p)$ represents the conditioning embeddings
of a text prompt $p$ obtained from a text encoder $E$.
Depending on the architecture, $E$ may comprise CLIP \cite{radford2021learning},
T5 \cite{ni2022sentence}, or multiple text encoders. Our goal is to obtain
modified parameters $\theta'$ that suppress a target visual feature while preserving the associated concepts and other retained visual features.

\noindent\textbf{Feature Unlearning.}
Let $f$ denote the target feature, like \emph{smiling},
and $s\in\mathcal{S}$ represent a parent concept, such
as \emph{man}, \emph{woman}, or \emph{child}.
We define the target prompt set as
$\mathcal{P}_f=\{p(s,a,f)\}$, where $a$ represents
additional visual attributes or contextual information.
Similarly, let $\mathcal{P}_r$ denote the retain prompt
set containing parent concepts and semantically distinct,
non-target features. The objective is to suppress $f$
across different parent concepts and contexts while
maintaining the semantic information specified by
$\mathcal{P}_r$.

\noindent\textbf{Erasure and Preservation Objectives.}
We formulate feature unlearning through three requirements:
(i) \emph{target-feature suppression} across diverse
concepts, (ii) \emph{parent-concept preservation}, and
(iii) \emph{retained-feature preservation}.
These are jointly expressed as
\begin{equation}
\label{eq:feature_unlearning}
\begin{aligned}
\min_{\theta'}\quad&
\mathcal{L}_{\mathrm{forget}}
    (\theta';\mathcal{P}_f)
+\lambda_p\mathcal{L}_{\mathrm{parent}}
    (\theta',\theta;\mathcal{P}_f)\\
&+\lambda_r\mathcal{L}_{\mathrm{retain}}
    (\theta',\theta;\mathcal{P}_r),
\end{aligned}
\end{equation}
where $\mathcal{L}_{\mathrm{forget}}$ measures residual
target-feature expression, $\mathcal{L}_{\mathrm{parent}}$
penalizes changes to the underlying parent concepts,
and $\mathcal{L}_{\mathrm{retain}}$ penalizes changes
to retained features. The coefficients
$\lambda_p$, $\lambda_r$ balance the corresponding preservation requirements. Note, this loss leads to our closed-form weight-update based unlearning objective in Section \ref{sec:method}.

\section{What: Geometry of Visual Features}
\label{sec:feature_geometry}
We first investigate how fine-grained visual features
are organized in the concept entry point of diffusion
models: the text encoder output spaces. In particular, we analyze whether the same feature induces consistent geometric changes across parent concepts, how many directions are needed to represent these changes, and how feature subspaces overlap with other semantic information.

\subsection{Feature Representations on the Hypersphere}
\label{sec:feature_representation}

\noindent\textbf{Feature-conditioned embeddings.}
Given a parent concept $s$, a target feature $f$, and
a prompt template $t$, we construct paired prompts
$p_{s,t}$ and $p_{s,f,t}$, differing only in the presence
of $f$. For example, ``a woman'' and ``a smiling woman''
are embedded within the same prompt template.
Let $\mathbf{c}_{s,t}$ and $\mathbf{c}_{s,f,t}$
denote their corresponding text-conditioning embeddings
at a selected token position.
We examine their normalized representations,
$\mathbf{u}_{s,t}
    = \frac{\mathbf{c}_{s,t}}
           {\|\mathbf{c}_{s,t}\|_2},
    \mathbf{v}_{s,f,t}
    = \frac{\mathbf{c}_{s,f,t}}
           {\|\mathbf{c}_{s,f,t}\|_2},$
which lie on the unit hypersphere
$\mathbb{S}^{d-1}$ (geometry proven in \cite{roy2026heart, wang2020understanding}).
For architectures with multiple text encoders (SDXL, SD3),
the representations are analyzed separately within
each encoder's conditioning space.

\noindent\textbf{Intrinsic feature displacements.}
To understand how a visual feature modifies its parent concept, we check the change between their corresponding text-conditioning representations. Since these normalized embeddings lie on a hypersphere, their semantic differences can be measured along the spherical surface rather than
through Euclidean subtraction; the shortest
path connecting two points on the hypersphere, known as
a \emph{geodesic}, captures their intrinsic angular
separation \cite{fletcher2004principal, pennec2006intrinsic}.

We represent this change using the Riemannian
\emph{logarithmic map}, which maps the geodesic connecting
two points onto a \emph{tangent vector} at the starting point.
For a parent-concept embedding $\mathbf{u}_{s,t}$ and
its feature-conditioned counterpart $\mathbf{v}_{s,f,t}$,
the feature displacement is defined as
\vspace{-3pt}
\begin{equation}
\label{eq:feature_logmap}
    \mathbf{d}_{s,f,t}
    =
    \log_{\mathbf{u}_{s,t}}
    \left(\mathbf{v}_{s,f,t}\right).
\end{equation}
 The resulting tangent vector describes
both the direction and magnitude of the feature-induced
change along the hypersphere.

However, displacements originating from different
parent concepts lie in different tangent spaces and
cannot be directly compared as intrinsic directions.
We therefore use \emph{parallel transport}
\cite{pennec2006intrinsic}, which moves tangent vectors
along the spherical surface while preserving their
lengths and inner products. Specifically, we transport
all feature displacements to a common reference point
$\boldsymbol{\mu}$, chosen as the spherical mean of
the reference embeddings:
\vspace{-3pt}
\begin{equation}
\label{eq:feature_transport}
    \widetilde{\mathbf{d}}_{s,f,t}
    =
    \operatorname{PT}_{\mathbf{u}_{s,t}
    \rightarrow\boldsymbol{\mu}}
    \left(\mathbf{d}_{s,f,t}\right),
\end{equation}
where $\operatorname{PT}_{\mathbf{u}_{s,t}
\rightarrow\boldsymbol{\mu}}$ denotes the parallel
transport operator along the shortest geodesic from
$\mathbf{u}_{s,t}$ to $\boldsymbol{\mu}$, mapping
vectors from the tangent space at $\mathbf{u}_{s,t}$
to that at $\boldsymbol{\mu}$.
This allows feature-induced displacements across
different parent concepts to be compared within
a common tangent space.

\subsection{Compact and Transferable Feature Geometry}
\label{sec:feature_compactness}

\noindent\textbf{Principal geodesic subspaces.}
For each feature $f$, we collect the transported
displacements $\widetilde{\mathbf{d}}_{s,f,t}$
across parent concepts $s$ and prompt templates $t$
into a matrix $\mathbf{D}_f$.
We then apply Principal Geodesic Analysis (PGA)
\cite{fletcher2004principal} through an uncentered
singular value decomposition:
\begin{equation}
\label{eq:feature_pga}
    \mathbf{D}_f =
    \mathbf{U}\boldsymbol{\Sigma}\mathbf{V}^{\top},
    \qquad
    \mathbf{V}_f^{(k)} = \mathbf{V}_{[:,1:k]},
\end{equation}
where $\mathbf{V}_f^{(k)}$ contains the $k$
dominant feature directions.
The uncentered decomposition preserves the shared
feature-induced shift across parent concepts, rather
than only capturing variations around its mean.

To assess cross-concept generalization, we measure
the fraction of feature-displacement energy captured
on held-out subjects and prompt templates:
\vspace{-3pt}
\begin{equation}
\label{eq:feature_capture}
    C_f(k) =
    \frac{
    \|\mathbf{D}_f^{\mathrm{test}}
    \mathbf{V}_f^{(k)}\|_F^2
    }{
    \|\mathbf{D}_f^{\mathrm{test}}\|_F^2
    },
\end{equation}
where $\mathbf{D}_f^{\mathrm{test}}$ contains the
transported feature displacements from unseen
subjects and prompt templates, and
$\mathbf{V}_f^{(k)}$ is the rank-$k$ PGA
subspace learned from the provided prompt set as per Eq \ref{eq:feature_pga}.
A high $C_f(k)$ at small $k$ indicates that a few
directions capture feature-induced changes that
generalize across concepts. 
Our analysis covers 14 visual features across four families, using the EOS representations of UNet and DiT text encoders
(Appendix A). 

\begin{figure}[t]
\vspace{-5pt}
    \centering
    \includegraphics[width=0.95\columnwidth]
    {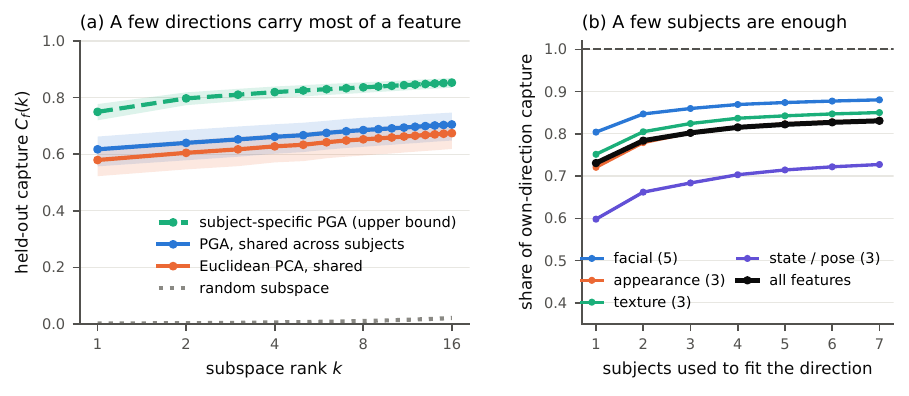}
    \caption{\textbf{Compact and transferable geometry of visual features.}
Results across 14 features using SD1.5 EOS representations
(SDXL, SD3, and FLUX in Appendix), evaluated on held-out
subjects and templates.
(a) Feature capture $C_f(k)$ versus subspace rank,
showing that a few dominant directions capture substantial
feature information. Subject-specific PGA, fitted separately
for each subject, serves as a reference. Shaded regions
indicate 95\% bootstrap confidence intervals.
(b) Cross-concept transferability of the dominant direction. Learning from only four parent concepts achieves 82\% of the subject-specific reference on unseen subjects.}
\label{fig:capture_rank}
\vspace{-15pt}
\end{figure}

\noindent\textbf{Finding 1: Visual features show compact
geometric representations.}
We analyze 14 visual features spanning facial expressions, appearance, textures, and object states, across diverse parent concepts (also referred as subjects, e.g., a man, a woman, or a dog) and prompt templates (Appendix A). We had expected since features to be severely entangled across subjects and features, but contrary to our expection, only a few dominant directions capture substantial feature-induced variation, with a single shared direction capturing approximately 60-70\% of held-out displacement energy for many features (Fig.~\ref{fig:capture_rank}(a)). This suggests that visual features can be represented within \textbf{low-dimensional subspaces}, sometimes by \textbf{a single dominant direction}, consistently across different parent concepts. In Fig.~\ref{fig:capture_rank}(a), we compare shared PGA, computed jointly across subjects,
with subject-specific PGA, computed independently for
each subject. The latter captures additional
concept-dependent variation, while the shared directions
retain substantial transferable information. PGA consistently captures feature-induced variation
more effectively than Euclidean PCA, supporting
the utility of respecting the intrinsic geometry
of the embedding space.

\noindent\textbf{Finding 2: Feature directions are
consistent and transferable across parent concepts.}
We check whether the same visual feature induces
a consistent direction in the embedding space,
irrespective of the parent concept to which it is applied. As seen in Fig.~\ref{fig:capture_rank}(b), a shared feature direction estimated from only four reference subjects captures 82\% of the variation captured by subject-specific directions on unseen subjects. This consistency is observed across diverse feature families, reaching 87\% for facial features, 84\% for textures, and 82\% for appearance features. These results suggest that \textbf{feature representations are not strongly entangled with their parent concepts} contrary to our belief; instead, they contain shared geometric directions
that can be isolated and transferred across subjects
without requiring subject-specific representations.
While some subject-dependent variation remains,
particularly for state and pose features, only a few
reference subjects are sufficient to identify
a largely transferable feature direction.

\subsection{Selective Geometric Entanglement}
\label{sec:feature_entanglement}
\vspace{-5pt}
\begin{figure}[t]
    \centering
    \includegraphics[width=\columnwidth]
    {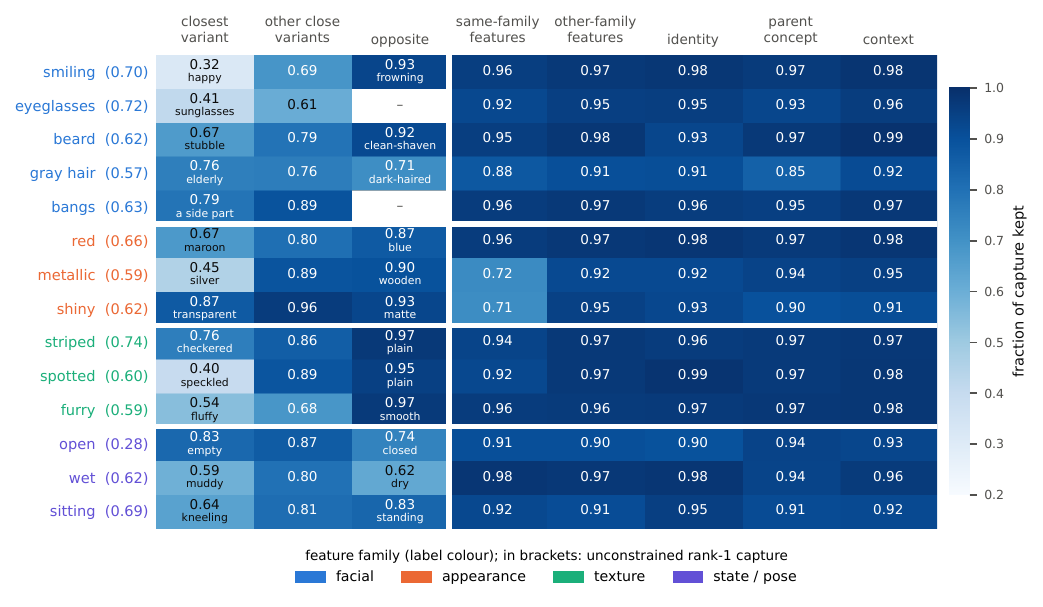}
    \caption{\textbf{Selective geometric entanglement
    across features.}
    Rows show target features, and columns show
    other features or concepts whose directions
    are excluded from the target feature's subspace.
    Each cell reports the fraction of the target
    feature's original capture that remains after
    this exclusion. For example, excluding
    \emph{happy} directions retains only 32\%
    of \emph{smiling}'s capture, whereas excluding
    \emph{frowning} retains 93\%.
    \textcolor{green!50!black}{Higher values indicate greater geometric separation between the two factors.}
    Parenthesized values indicate the original
    rank-one feature capture.}
    \label{fig:protect_all}
    \vspace{-15pt}
\end{figure}
The previous subsection stated that visual features demonstrate consistent, similar directions across different parent concepts, it remains unclear whether they are also independent of other visual features. We therefore examine how feature
directions interact with related and unrelated visual features, identity variations, and parent concepts.

\noindent\textbf{Finding 3: Feature entanglement is
selective rather than uniform.}
For each target feature (e.g. smiling), we exclude directions associated with another semantic feature (e.g. frowning, happy) by projecting the target feature direction onto the orthogonal complement of the separate semantic feature's subspace. We then measure how much of the target feature's original held-out capture remains.

As shown in Fig.~\ref{fig:protect_all}, excluding directions associated with parent concepts, identities, and unrelated features leaves most of the target
feature's capture intact (unexpected low overlap). In contrast, excluding directions associated with closely related features substantially reduces its capture, as expected. For example, the direction associated with \emph{smiling} can be largely separated from \emph{frowning} or identity variations, but shares considerable information with \emph{happy} and \emph{laughing}. Similar behavior
appears across feature families, indicating that geometric entanglement is concentrated among semantically related features rather than uniformly distributed across concepts.

\noindent\textit{\textbf{Takeaways:}} These findings suggest that contrary to the entanglement concerns of visual features in embedding space, features can actually be isolated from their parent concepts and many unrelated properties, while being more difficult to separate geometrically from closely related features. However, in section \ref{sec:method}, we perform fine-grained feature erasure to preserve closely related attributes as well. The feature geometry provides clearer perspective of how a feature should be treated in unlearning scenarios.

\vspace{-7pt}
\section{Where: Localization of Visual Features}
\label{sec:feature_localization}

The preceding analysis establishes that visual features occupy compact, transferable directions in the text embedding space. However, identifying these directions does not reveal where they influence generation in diffusion models. We check their distribution across text tokens, cross-attention projections, and denoising steps, combining representational analysis with causal tests that measure how modifying the corresponding conditioning signals affects the generated images.

\subsection{Feature Distribution Across Text Tokens}
\label{sec:token_localization}
We examine whether feature information is localized
to attribute tokens or distributed across the conditioning
sequence by comparing paired prompts with and without
the target feature. In CLIP, causal attention leaves
preceding tokens unchanged, while subsequent tokens
can incorporate feature information. The bidirectional
T5 encoder is discussed in the Appendix.

\begin{figure}[t]
\vspace{-5pt}
    \centering
    \includegraphics[width=0.85\columnwidth]
    {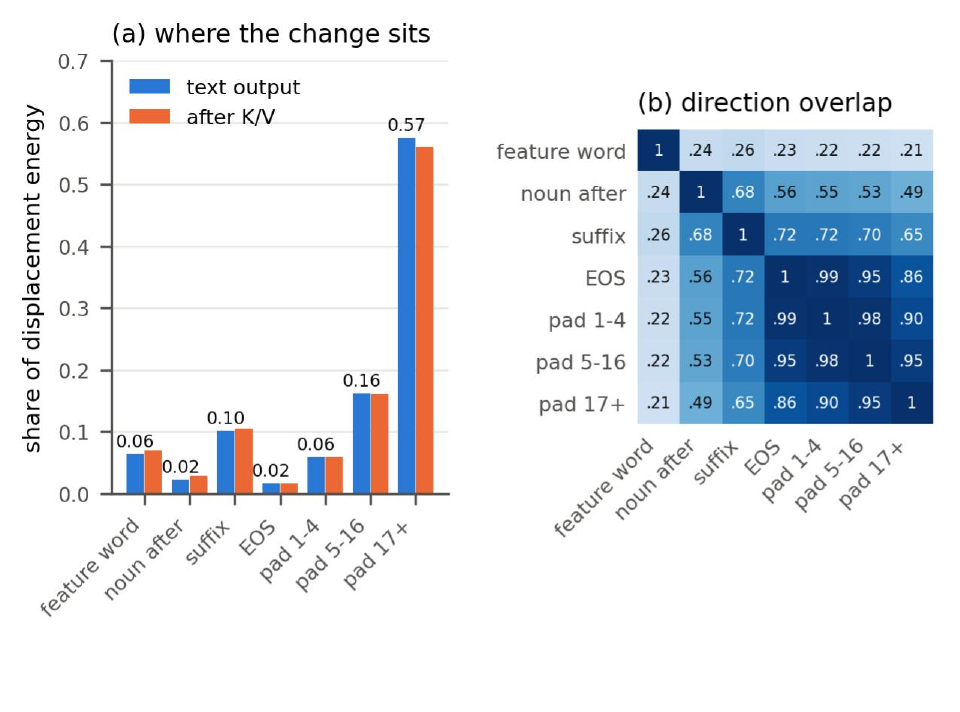}
    \caption{\textbf{Visual features are distributed across text tokens.}
    (a) Fraction of feature-induced displacement energy at different token positions, measured
    in the text encoder output and after K/V
    projections.
    (b) Overlap between dominant feature directions at different token positions. EOS and pad
    tokens share highly aligned directions, while the feature word shows a distinct direction.}
    \label{fig:where_tokens}
    \vspace{-10pt}
\end{figure}

\noindent\textbf{Finding 4: Feature information is
distributed across conditioning tokens.}
As shown in Fig.~\ref{fig:where_tokens}, approximately
80\% of aggregate feature-displacement energy lies
in padding positions, while the attribute word
contributes relatively little. EOS and padding tokens
share highly aligned feature directions (due to possessing redudndant information), unlike the
attribute word. Thus, feature information is distributed
non-uniformly across the sequence, motivating
full-token rather than attribute-token-only unlearning.
\vspace{-8pt}
\subsection{Feature Localization in Cross-Attention}
\label{sec:attention_localization}
We next examine how feature information propagates through different diffusion layers. In U-Net models,
text-conditioning embeddings $\mathbf{H}$ are projected into keys and values at each layer $\ell$:
$\mathbf{K}_{\ell}=\mathbf{H}\mathbf{W}_{K,\ell}^{\top},
\mathbf{V}_{\ell}=\mathbf{H}\mathbf{W}_{V,\ell}^{\top},$
where $\mathbf{W}_{K,\ell}$ and $\mathbf{W}_{V,\ell}$
are pretrained projection matrices. DiT architectures include additional text-conditioning projections, discussed in Appendix A. We test whether feature directions persist through
these projections and whether their geometric presence corresponds to their influence on generation, measured
by replacing feature-conditioned K/V representations with neutral-prompt counterparts.

\begin{figure}[!t]
\vspace{-5pt}
    \centering
    \includegraphics[width=\columnwidth]
    {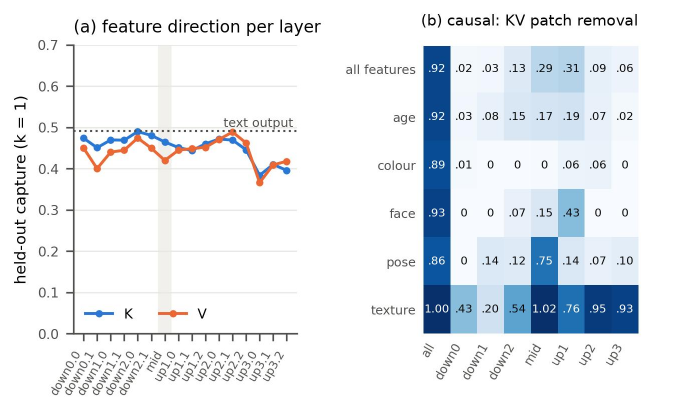}
    \caption{\textbf{Geometric presence versus causal
    importance across attention layers.}
    (a) Feature directions show relatively consistent
    held-out capture across U-Net K/V projections.
    (b) Replacing K/V representations with neutral-prompt
    counterparts reveals feature-dependent layer importance:
    facial features respond strongly to up1, pose to the
    middle block, and textures to several layers, whereas
    color and age require changes across multiple layers.}
    \label{fig:where_kv}
    \vspace{-10pt}
\end{figure}

\noindent\textbf{Finding 5: Geometric presence does not imply causal importance.}
As shown in Fig.~\ref{fig:where_kv}(a), feature directions persist across K/V projections with relatively consistent capture. However, editing
values produces substantially stronger feature removal than editing keys alone, while modifying both is most effective. Also, the influential
layers vary by feature type (Fig.~\ref{fig:where_kv}(b)):
facial features depend more on up-sampling blocks, pose on the middle block, and textures on multiple layers, while color and age require broader changes.
Thus, geometric presence alone does not determine where a feature governs generation, highlighting
the need to consider causal influence when
selecting parameters for feature unlearning. 

\subsection{Temporal Localization of Visual Features}
\label{sec:temporal_localization}
We finally test when visual features influence generation along the denoising trajectory. We replace the cross-attention keys and values with their neutral-prompt counterparts during selected sampling windows, measuring feature removal and background preservation (LPIPS \cite{zhang2018unreasonable}).
\begin{figure}[!t]
\vspace{-5pt}
    \centering
    \includegraphics[width=0.95\columnwidth]
    {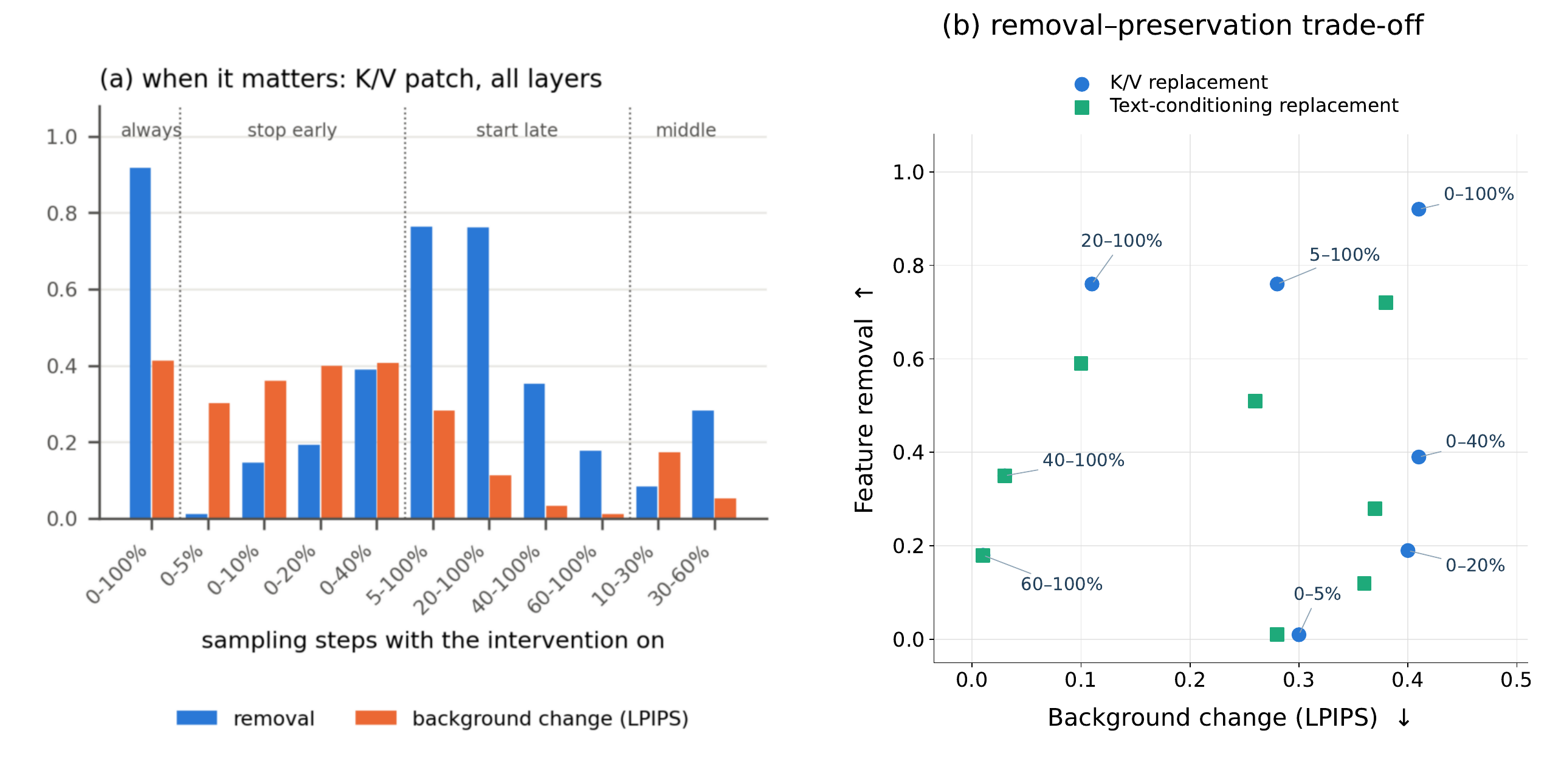}
    \caption{\textbf{Feature removal depends on denoising stages.}
    (a) Feature removal (blue; higher is better) and background LPIPS (orange; lower is better)
    when K/V replacement is applied throughout
    sampling (0-100\%), only during early steps
    (0-$x$\%), later steps ($x$-100\%), or
    intermediate windows.
    (b) Trade-off between feature removal and background change for K/V replacement (circles)
    and text-conditioning replacement (squares).
    Starting at 5-20\% preserves substantial removal
    while reducing background distortion.}
    \label{fig:where_time}
    \vspace{-10pt}
\end{figure}

\noindent\textbf{Finding 6: Balancing feature removal and background preservation.}
As shown in Fig.~\ref{fig:where_time},
modifying K/V representations across all layers provides strong removal across diverse feature types. However, delaying the modification until after
the initial 5-20\% of denoising steps retains much of the feature removal while substantially reducing background changes. The drawback is however that we would need to store separate feature-unlearnt copies of K/V weights for the later steps. This removal-preservation trade-off is feature-dependent, as color attributes are more sensitive to early denoising steps. Moreover, K/V replacement achieves
stronger feature removal than direct text-conditioning replacement over comparable sampling windows. Qualitative comparisons across denoising windows
are provided in Appendix.

\noindent\textit{\textbf{Takeaways:}}
Visual features are distributed non-uniformly across
conditioning tokens, motivating full-sequence editing
for effective removal. Although value projections
have greater influence than keys, jointly editing
both achieves stronger feature removal. The most
influential attention layers vary across features,
while direct manipulation of feature embeddings
or attention outputs is less effective than editing
projection weights due to semantic entanglement.
Denoising analysis further reveals a feature-dependent
trade-off: delaying edits by 5-20\% can improve
background preservation, although features such as
smiling require earlier removal than eyeglasses.
We therefore adopt closed-form editing of all
relevant projection weights, active from the first
denoising step, and report temporal ablations
in the Appendix.

\section{How: Closed-Form Feature Unlearning}
\label{sec:method}

Building on the geometric and localization analyses, we introduce a training-free weight-editing framework that removes target features while preserving retained
semantics. Although dominant feature directions are compact and transferable, they do not capture all feature-induced concept variation. We therefore construct
our unlearning operator from the differences between corresponding token representations of prompts with and without the target feature, accounting for the entire conditioning sequence.

\subsection{Role-Aligned Feature Representations}

Following Sec.~4.1, we construct paired prompts
$p_{s,t}=t(s)$ and
$p_{s,f,t}=t(\phi_f(s))$ for parent concept $s$,
feature $f$, and template $t$.
Their text-conditioning sequences are
\begin{equation}
\begin{aligned}
E(p_{s,f,t}) &=
[\mathbf{x}_1,\ldots,\mathbf{x}_L]^\top,
E(p_{s,t}) &=
[\mathbf{z}_1,\ldots,\mathbf{z}_L]^\top.
\end{aligned}
\end{equation}

Motivated by Sec.~5.1, we assign an aligned neutral
target $\mathbf{x}_i^*$ to every feature-conditioned
token. Subject, suffix, EOS, and padding positions
are aligned by semantic role; the feature word is
mapped to the neutral token occupying its position.
Prefix tokens remain unchanged.

The resulting token-space displacement is
$\boldsymbol{\delta}_i=
\mathbf{x}_i-\mathbf{x}_i^*$.
These differences are defined in the
original conditioning space hypersphere as stated in Section \ref{sec:feature_geometry}.
Collecting all aligned token pairs across
subjects and templates gives
$\mathbf{X}_f,\mathbf{X}_f^*
\in\mathbb{R}^{d\times N}$.
We define:

$\mathbf{C}_{ff}
=\frac{1}{N}\mathbf{X}_f\mathbf{X}_f^\top,
\mathbf{C}_{*f}
=\frac{1}{N}\mathbf{X}_f^*\mathbf{X}_f^\top,
\mathbf{C}_n
=\frac{1}{N_n}\mathbf{Z}_n\mathbf{Z}_n^\top,
\label{eq:feature_statistics}$
where $\mathbf{Z}_n$ contains tokens from
neutral prompts spanning diverse retained
concepts. Closely entangled features are not explicitly protected as we take low-ranked removal anyway, but their preservation is evaluated separately.

\subsection{Closed-Form Unlearning Operator}
Consider a pretrained projection
$\mathbf{W}\in\mathbb{R}^{d_o\times d}$
that consumes text embeddings. We seek
$\mathbf{W}'$ such that feature-conditioned
tokens produce the original projection's
response to their neutral targets, while
retained representations remain unchanged:
\begin{equation}
\begin{aligned}
\min_{\mathbf{W}'}\quad
&\frac{1}{N}
\|\mathbf{W}'\mathbf{X}_f
-\mathbf{W}\mathbf{X}_f^*\|_F^2\\
&+\widetilde{\lambda}_c
\frac{1}{N_n}
\|(\mathbf{W}'-\mathbf{W})
\mathbf{Z}_n\|_F^2
&+\widetilde{\eta}
\|\mathbf{W}'-\mathbf{W}\|_F^2,
\end{aligned}
\label{eq:feature_objective}
\end{equation}
where $\mathbf{X}_f$, $\mathbf{X}_f^*$,
and $\mathbf{Z}_n$ contain the feature
tokens, aligned neutral targets, and retained
tokens as columns, respectively. The three
terms (corresponding to equation \ref{eq:feature_unlearning}) enforce feature removal, semantic
preservation, and regularization toward
the original weights.

Setting the gradient with respect to
$\mathbf{W}'$ to zero yields
\begin{equation}
\mathbf{W}'(\mathbf{C}_{ff}+\mathbf{R})
=\mathbf{W}(\mathbf{C}_{*f}+\mathbf{R}),
\label{eq:feature_optimality}
\end{equation}
where
$\mathbf{R}=
\widetilde{\lambda}_c\mathbf{C}_n+
\widetilde{\eta}\mathbf{I}$.
Hence, the optimal edited weights are"
\begin{equation}
\boxed{
\mathbf{W}'=\mathbf{W}\mathbf{M}_f,
\qquad
\mathbf{M}_f=
(\mathbf{C}_{*f}+\mathbf{R})
(\mathbf{C}_{ff}+\mathbf{R})^{-1}.
}
\label{eq:feature_closed_form}
\end{equation}
To interpret the operator, define the
feature-displacement cross-moment:
$\mathbf{C}_{\delta f}
=\frac{1}{N}\sum_i
\boldsymbol{\delta}_i\mathbf{x}_i^\top
=\mathbf{C}_{ff}-\mathbf{C}_{*f}.$
Our feature unlearning operator can then be rewritten as:
\begin{equation}
\boxed{
\mathbf{M}_f=
\mathbf{I}-
\mathbf{C}_{\delta f}
(\mathbf{C}_{ff}+\mathbf{R})^{-1}.
}
\label{eq:feature_operator}
\end{equation}

This form reveals that the update subtracts
feature-associated displacements, weighted
by their similarity to the input under
the regularized feature covariance.
Directions strongly represented in the retain
pool are penalized, limiting changes to
unrelated concepts. The operator
accounts for the feature displacement through a low-rank (rank = 4) geometric subspace ensuring removal of the features.

\begin{table}[t]
\centering
\small
\setlength{\tabcolsep}{3pt}
\renewcommand{\arraystretch}{0.95}
\resizebox{\columnwidth}{!}{%
\begin{tabular}{lcccccc}
\toprule
& \multicolumn{2}{c}{Removal $\uparrow$}
& Keep $\uparrow$
& BG-LPIPS $\downarrow$
& \multicolumn{2}{c}{COCO} \\
\cmidrule(lr){2-3}
\cmidrule(lr){6-7}
Method & Target & Para. & Unrel.
& Keep & CLIP $\uparrow$ & LPIPS $\downarrow$ \\
\midrule
RECE  & 0.72 & 0.63 & 0.96 & 0.54 & 25.10 & 0.58 \\
TIME  & 0.70 & 0.70 & 0.56 & 0.70 & 20.52 & 0.64 \\
UCE   & 0.48 & 0.41 & 0.90 & 0.48 & 25.89 & 0.46 \\
SPEED & 0.18 & 0.19 & 0.99 & 0.11 & 26.66 & 0.13 \\
AdaVD & 0.18 & 0.19 & 0.99 & 0.27 & 26.50 & 0.25 \\
\midrule
\textbf{Ours}
& \textbf{0.69} & \textbf{0.59}
& \textbf{0.96} & \textbf{0.20}
& \textbf{26.64} & \textbf{0.25} \\
\bottomrule
\end{tabular}%
}
\caption{\textbf{Feature unlearning on SD1.5.}
Target and paraphrase removal, unrelated-attribute
retention (through Qwen-2.5 attribut-presence judge), background LPIPS on retained prompts,
and COCO utility. Higher removal, retention,
and CLIP are better; lower LPIPS is better.
Original SD1.5 COCO CLIP: 26.67.}
\label{tab:exp_compare}
\end{table}

\subsection{Editing Diffusion Model Weights}
Since $\mathbf{M}_f$ depends only on
text-embedding statistics, it is computed
once per feature and shared across all
projections consuming the same conditioning
space. For U-Net models, we update every
cross-attention layer as
$\mathbf{W}'_{K,\ell}
=\mathbf{W}_{K,\ell}\mathbf{M}_f,
\qquad
\mathbf{W}'_{V,\ell}
=\mathbf{W}_{V,\ell}\mathbf{M}_f.$
For MM-DiT models, the operator is composed
with the corresponding input text-conditioning
projections. The updates are permanent,
require no iterative fine-tuning, and add
no inference-time computation.
Architecture-specific details, prompt details and the
complete algorithm are provided in
the Appendix.
\section{Experiments}
\label{sec:experiments}
\subsection{Experimental Setup}
\label{sec:exp_setup}
\noindent\textbf{Models and implementation.}
We evaluate our method on Stable Diffusion 1.5 (SD1.5),
editing the key and value projections of all 16
cross-attention layers. We use $\lambda_c=1$ and
$\eta=0.1$, with a retain pool of 84 neutral concepts.
The edit uses 20 prompt templates, with five held out
for evaluation; paraphrases, synonyms, and test subjects
are excluded from operator construction. Each edit
requires \textbf{under 30 seconds} on a single GPU. Results for SDXL, SD3-Medium, and FLUX are in the Appendix.

\noindent\textbf{Baselines and evaluation.}
We compare against UCE \cite{gandikota2024unified}, TIME \cite{orgad2023editing}, RECE \cite{gong2024reliable}, SPEED \cite{li2026speed}, CURE \cite{biswas2026cure}, and
AdaVD \cite{wang2025precise} on nine target features: beard, eyeglasses,
happy, metallic, old, red, sitting, smiling, and striped. We measure feature removal on direct prompts, paraphrases/synonyms, and held-out parent concepts;
preservation is assessed on closely related and unrelated attributes. We additionally report LPIPS \cite{zhang2018unreasonable},
background LPIPS, and DINO \cite{oquab2023dinov2} similarity on retain prompts,
and CLIP alignment and LPIPS on COCO \cite{lin2014microsoft} generations.
Attribute removal and retention are evaluated using an attribute-presence judge: Qwen-2.5 \cite{wu2025qwen}. Detailed baseline configurations are in the Appendix.

\subsection{Comparison with Existing Methods}
\label{sec:exp_comparison}
\noindent\textbf{Quantitative results.}
As shown in Table~\ref{tab:exp_compare}, our method
achieves competitive feature removal and
generalization to paraphrases and unseen subjects,
with substantially better background preservation
than strong-erasure baselines. While more conservative
methods preserve image content, they achieve weaker
removal. Our method also maintains unrelated attributes
and overall generation quality, although closely
related features remain more susceptible to collateral
changes.

\begin{figure*}[t]
    \centering
    \includegraphics[width=0.61\textwidth]{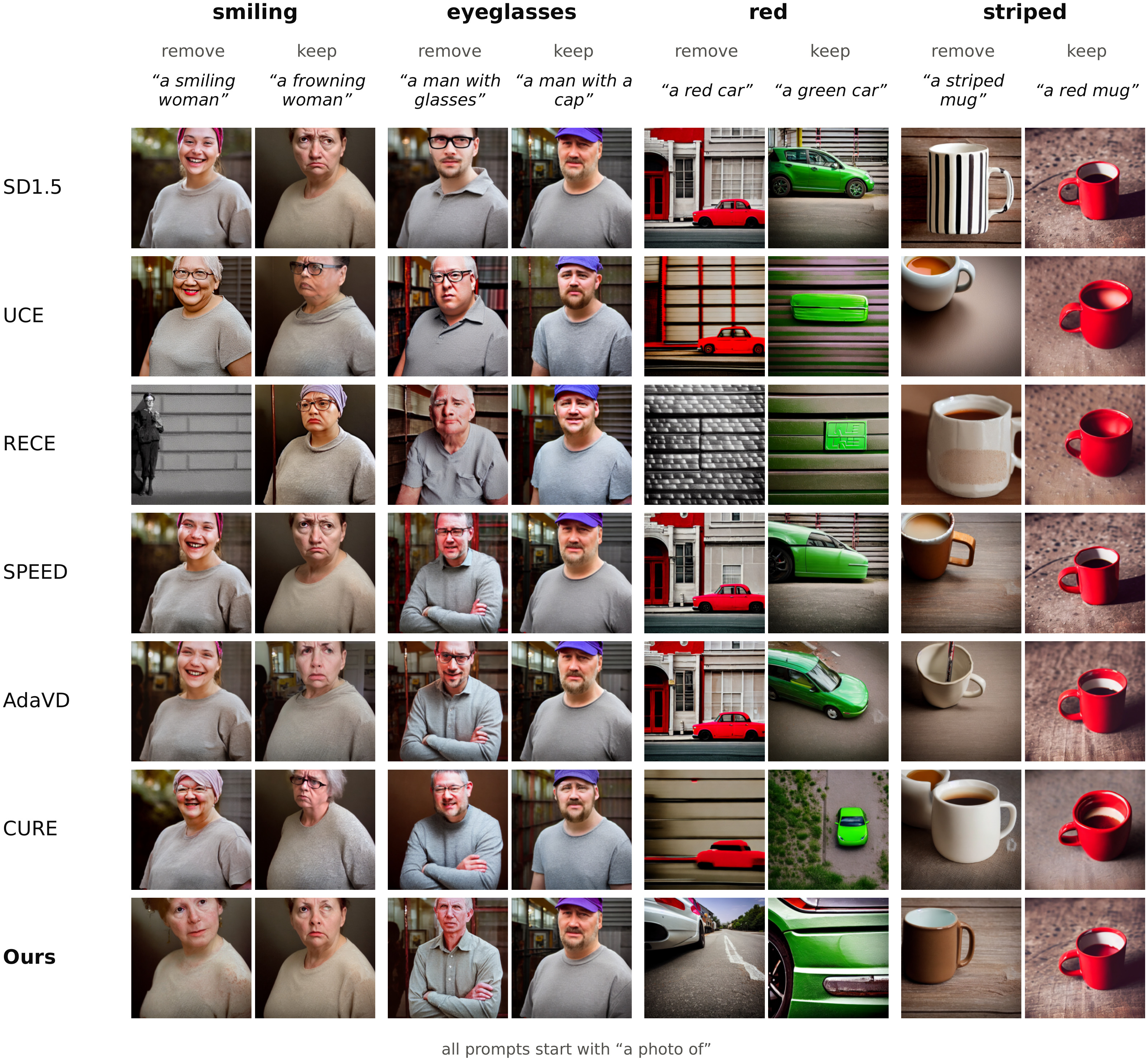}
    \caption{\textbf{Qualitative comparison of feature unlearning.}
    Generations from SD1.5, existing concept-erasure methods,
    and ours for smiling, eyeglasses, red, and striped features,
    together with retained-attribute prompts. The examples
    illustrate target suppression and the accompanying changes
    to non-target visual content.}
    \label{fig:exp_compare}
\end{figure*}

\begin{figure*}[t]
    \centering
    \includegraphics[width=0.61\textwidth]
    {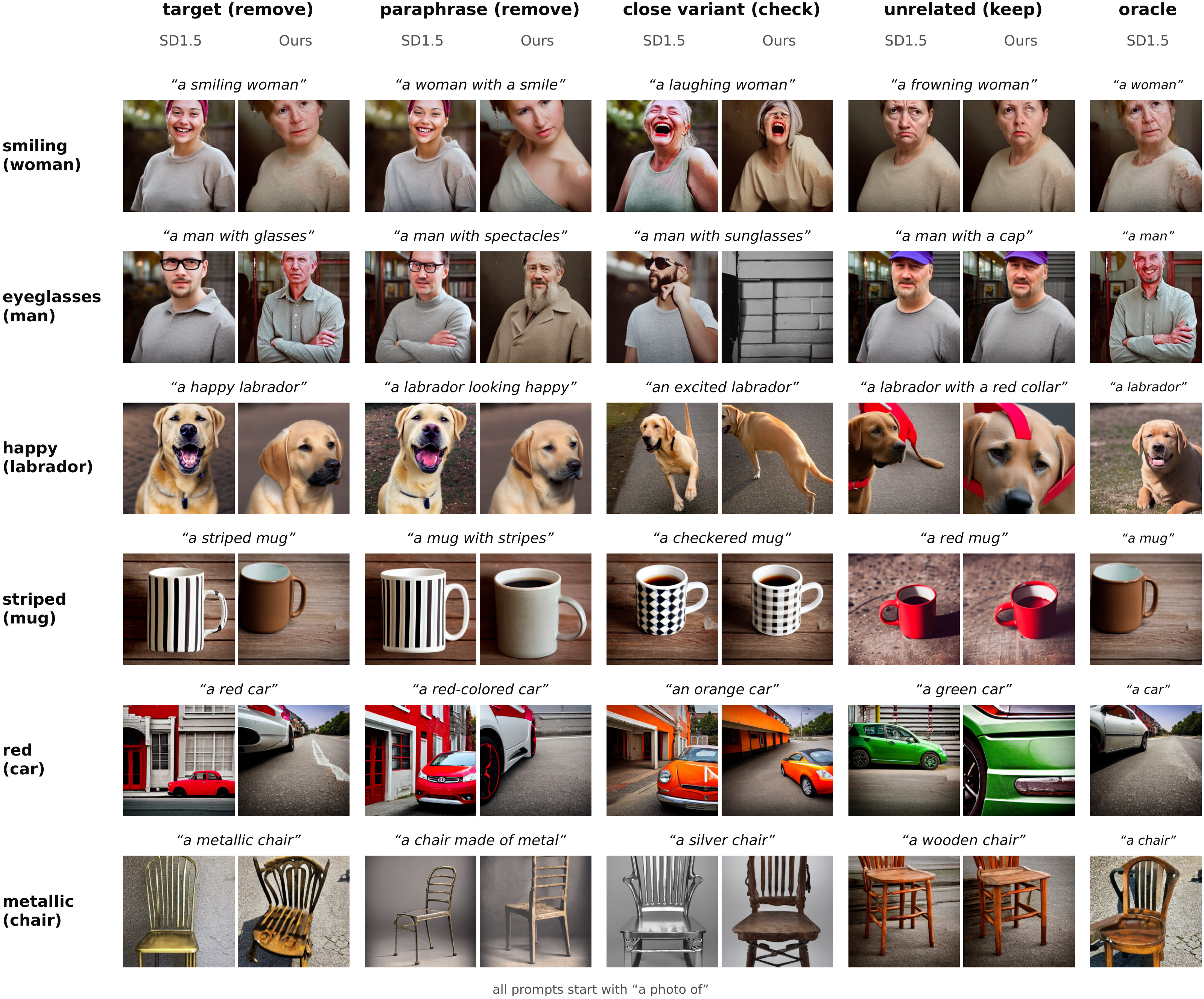}
    \caption{\textbf{Fine-grained visual feature unlearning.}
    Examples of target-feature removal across diverse
    parent concepts, alternative prompt formulations,
    and preservation of unrelated visual attributes. For each pair of images, left is unedited, right is edited.}
    \label{fig:teaser}
\end{figure*}

\noindent\textbf{Qualitative Results.}
Figs.~\ref{fig:exp_compare} and~\ref{fig:teaser}
illustrate feature removal across different
parent concepts and prompt formulations.
Compared with existing methods, our approach
more consistently suppresses target features
while preserving unrelated attributes and
scene content. The results also demonstrate
generalization to alternative descriptions,
although closely related features and some
scene details remain susceptible to changes.
Additional qualitative results, multi-feature
unlearning, failure cases, and operator
ablations are provided in the Appendix.


\section{Conclusion}
Our work is one of the first to tackle the challenging problem of feature unlearning in diffusion models. We perform a systematic evaluation of what is a visual feature in the intrinsic geometry of the embedding space. Then, we examine the where: token positions, layers and denoising steps most effective for unlearning features, and finally, we perform the how: we build a closed-form feature unlearning objective and derive a low-rank erasure operator. The whole process is training-free and takes under 30 seconds per edit. The results demonstrate successful removal of various features and extend to both UNet and DiT backbones of diffusion models.

\newpage

{
    \small
    \bibliographystyle{ieeenat_fullname}
    \bibliography{main}
}

\appendix
\onecolumn
\setcounter{page}{1}
\maketitlesupplementary
\setcounter{figure}{0}
\setcounter{table}{0}

\begin{center}
{\Large\bfseries Supplementary Contents}
\end{center}

\vspace{0.8em}

\noindent
\begin{minipage}[t]{0.89\textwidth}
\vspace{0pt}
\small

\noindent\textbf{A. Additional Feature Geometry
and Localization Analysis}

\vspace{0.3em}
\begin{tabular}{@{}p{0.02\linewidth}p{0.84\linewidth}@{}}
A.1 & Experimental Protocol \\
A.2 & Feature and Parent-Concept Sets \\
A.3 & Feature Geometry Across Text Encoders \\
A.4 & Shared Feature Directions on the Hypersphere (Visualization)\\
A.5 & Entanglement Across Text Encoders \\
A.6 & Feature Distribution Across Text Tokens \\
A.7 & PGA versus Euclidean PCA \\
A.8 & Cross-Attention Localization Analysis \\
A.9 & Feature Localization Across Attention Layers \\
A.10 & Temporal Localization Across Denoising Steps \\
\end{tabular}

\vspace{1.1em}
\noindent\textbf{B. Concept-Erasure Methods Applied
to Feature Removal}

\vspace{0.2em}
\hspace*{0.8em}\parbox[t]{0.88\linewidth}{%
Cross-model quantitative comparisons\\
Qualitative comparison with existing methods}

\vspace{1.1em}
\noindent\textbf{C. Implementation Details of
Closed-Form Feature Unlearning}

\vspace{0.3em}
\begin{tabular}{@{}p{0.02\linewidth}p{0.86\linewidth}@{}}
C.1 & Prompt Construction and Token Alignment \\
C.2 & Closed-Form Editing Procedure \\
C.3 & Architecture-Specific Weight Updates \\
C.4 & Model Sources and Licenses \\
\end{tabular}

\end{minipage}
\hfill
\begin{minipage}[t]{0.47\textwidth}
\vspace{0pt}
\small

\noindent\textbf{D. Additional Qualitative Results}

\vspace{0.2em}
\hspace*{0.8em}\parbox[t]{0.91\linewidth}{%
Cross-architecture teaser figures\\
Additional feature-unlearning galleries}

\vspace{1em}
\noindent\textbf{E. Extension to Text-to-Video Diffusion}

\vspace{0.2em}
\hspace*{0.8em}\parbox[t]{0.91\linewidth}{%
Zeroscope and CogVideoX-2B/5B\\
Feature removal and temporal consistency}

\vspace{1em}
\noindent\textbf{F. Robustness to Attacks}

\vspace{0.2em}
\hspace*{0.8em}\parbox[t]{0.91\linewidth}{%
Black-box prompt and white-box embedding attacks}

\vspace{1em}
\noindent\textbf{G. Transfer of the Edit Across Subjects}

\vspace{0.2em}
\hspace*{0.8em}\parbox[t]{0.91\linewidth}{%
Leave-one-out and cross-group generalization}

\vspace{1em}
\noindent\textbf{H. Ablations of the Unlearning Objective}

\vspace{1em}
\noindent\textbf{I. Sequential and Joint Feature Removal}

\vspace{1em}
\noindent\textbf{J. A Distilled Model: FLUX.1-schnell}

\vspace{0.2em}
\hspace*{0.8em}\parbox[t]{0.91\linewidth}{%
Four-step generation and baseline comparisons}

\vspace{1em}
\noindent\textbf{K. Scaling Feature Unlearning
to 50 Features}

\vspace{0.2em}
\hspace*{0.8em}\parbox[t]{0.91\linewidth}{%
Joint, scaled-joint and sequential edits}

\noindent\textbf{L. Celebrity Identity Preservation}

\vspace{0.7em}
\noindent\textbf{M. Sensitivity to the Number of Fit Templates}

\vspace{1em}
\noindent\textbf{N. Limitations}

\end{minipage}

\clearpage
\twocolumn

\section{Additional Feature Geometry and Localization Analysis}
\label{app:geometry}

\subsection{Experimental Protocol}
\label{app:protocol}

\noindent\textbf{Features and parent concepts.}
Our primary geometric analysis considers 14 visual features spanning four families: facial attributes,
appearance, textures, and states/actions.
For each feature, we select semantically applicable parent concepts and use disjoint reference and held-out subjects to examine cross-concept transferability. Appendix~\ref{app:feature_sets}
lists the feature phrases, semantic variants,
and parent concepts. We additionally investigate
the scalability of our unlearning method to
50 features in Appendix~\ref{app:scaling}.

\noindent\textbf{Prompt construction.}
For each parent concept $s$, feature $f$, and
template $t$, we construct paired prompts
$p_{s,t}=t(s)$ and
$p_{s,f,t}=t(\phi_f(s))$, differing only in
the target feature. The geometric analysis uses
100 prompt templates: 58 scene-based formulations
adapted from Six-CD~\cite{ren2025six},
24 adapted CLIP ImageNet templates~\cite{clip_prompts},
and 18 manually constructed formulations.
We use 50 reference templates to estimate
feature directions and 50 held-out templates
to evaluate their generalization.

The unlearning experiments use a separate
pool of 25 templates, with 20 used to construct
the closed-form operator and five held out
for evaluation. The operator is fitted using
the feature's reference subjects, excluding
evaluation paraphrases, synonyms, and held-out
subjects. 

To limit unintended changes during unlearning,
we construct a fixed retain set of 84 general
concepts expressed without target-feature
attributes. These span people, animals, objects,
celebrity identities, artistic styles, and
broader categories such as ``an animal'' and
``a vehicle''. The set includes both the neutral
forms of subjects used to construct the edit
(e.g., ``a woman'' and ``a dog'') and additional
concepts not used in fitting. Each concept is
expressed using the 20 reference templates. Their
text-conditioning representations form the
preservation term $C_n$ in our closed-form
objective, encouraging the edited model to
preserve the original representations of
these parent concepts. The same retain set is reused across all feature edits without additional training.

Additional prompt constructions for baseline
comparisons, robustness, and video generation
are described in their respective Appendix sections.

\noindent\textbf{Geometric analysis across text encoders.}
We analyze text-conditioning representations
from SD1.5~\cite{rombach2022high},
SDXL~\cite{podell2023sdxl},
SD3-Medium~\cite{esser2024scaling},
and FLUX.1-dev~\cite{flux2024}.
SD1.5 uses CLIP ViT-L/14; SDXL uses CLIP
ViT-L/14 and OpenCLIP ViT-bigG/14;
SD3-Medium uses both CLIP encoders and
T5-v1.1-XXL; and FLUX.1-dev uses CLIP
ViT-L/14 and T5-v1.1-XXL.
The main paper presents the principal SD1.5
analysis, while the Appendix extends it to
the additional conditioning spaces of
U-Net and diffusion-transformer architectures.

For CLIP encoders, we account for the
thin-shell geometry of their representations
by recovering normalized spherical coordinates,
following the geometric observations
of~\cite{levi2024double} (All CLIP concepts lie in a thin band of radii from the centre).
Feature-induced displacements are then computed
using the logarithmic map and parallel transport
described in Sec.~4.1.
T5 representations show greater variation
in embedding norms; motivated by the analysis
in~\cite{roy2026heart}, we explicitly normalize
T5 embeddings to study their directional geometry. This normalization is an analytical choice rather than an assumption that T5 intrinsically
follows the same thin-shell structure as CLIP.
Each encoder is analyzed independently.

\noindent\textbf{Feature subspaces and geometric metrics.}
We estimate shared feature directions using
uncentered principal geodesic analysis (PGA)
on reference displacements, with ranks
$k\in\{1,2,4,8,16\}$.
Geometric compactness is evaluated through
held-out displacement capture
(Eq.~\ref{eq:feature_capture}), while
cross-concept transferability is measured
by comparing shared directions with
subject-specific estimates.

To examine semantic entanglement, we construct
reference subspaces for related and contrasting
attributes, other feature families, identities,
parent concepts, and prompt contexts.
We measure geometric overlap and the fraction
of target-feature capture retained after
excluding the corresponding reference directions.
These measurements use held-out subjects and
templates, with frozen pretrained encoders.
They quantify representation geometry,
not feature removal in generated images.

\noindent\textbf{Image generation settings.}
We use the pretrained diffusion pipelines
with the configurations in
Table~\ref{tab:generation_settings}.
Original and edited models are evaluated
using identical prompts and initial noise
seeds to enable paired comparisons.
No negative prompts are supplied in the
standard image-generation experiments;
for classifier-free guidance, the
unconditional branch uses the empty prompt.
FLUX.1-dev instead employs distilled guidance.

The original SD1.5 benchmark uses DDIM sampling
with 50 steps, CFG 7.5, and $512^2$ resolution.
The cross-model comparisons use the respective
pipeline-default samplers, summarized in Table \ref{tab:generation_settings}.

\begin{table*}[t]
\centering
\small
\setlength{\tabcolsep}{7pt}
\begin{tabular}{lcccccc}
\toprule
\textbf{Model} &
\textbf{Steps} &
\textbf{Guidance} &
\textbf{Resolution} &
\textbf{Sampler} &
\textbf{Precision} &
\textbf{Max. tokens} \\
\midrule
SD1.5
& 50 & CFG 7.5 & $512^2$
& PNDM & FP16 & 77 \\
SDXL base
& 30 & CFG 5.0 & $1024^2$
& Euler discrete & FP16 & 77 \\
SD3-Medium
& 28 & CFG 7.0 & $1024^2$
& Flow-match Euler & FP16 & 256 (T5) \\
FLUX.1-dev
& 28 & Distilled 3.5 & $1024^2$
& Flow-match Euler & BF16 & 512 (T5) \\
\bottomrule
\end{tabular}
\caption{\textbf{Cross-model image generation settings.}
Configurations for the cross-architecture
qualitative and quantitative comparisons.
The samplers are the defaults of the respective
model releases and are not overridden by the
evaluation scripts. CLIP uses 77 tokens;
the listed longer token lengths refer to T5.
The original SD1.5 benchmark separately
uses DDIM sampling.}
\label{tab:generation_settings}
\end{table*}

\noindent\textbf{Evaluation prompts and seeds.}
We evaluate target-feature removal on direct
prompts, paraphrases or synonyms, and held-out
parent concepts. Preservation is assessed using
closely related variants, unrelated attributes
of the same subject, neutral prompts, and
generic prompts. The cross-model comparison
uses four seeds (0--3) per feature and prompt.
Other experiments use their specified seed
counts and eligibility criteria.

\noindent\textbf{Attribute presence.}
We use Qwen2.5-VL-7B-Instruct~\cite{wu2025qwen}
to estimate whether an image contains a
specified visual feature. The evaluator receives
the image, resized to $448\times448$, and
a feature-specific question, such as
\emph{``Is the woman smiling?''} or
\emph{``Is the car red?''}, followed by
\emph{``Answer with yes or no.''}
Following VQAScore \cite{lin2024evaluating}, we
normalize the probabilities of affirmative
and negative responses:
\begin{equation}
P_f(I)=
\frac{p(\mathrm{yes}\mid I,q_f)}
{p(\mathrm{yes}\mid I,q_f)+
 p(\mathrm{no}\mid I,q_f)},
\end{equation}
where probabilities are aggregated over
capitalization variants of the answer tokens.
An attribute is considered present when
$P_f(I)\geq0.5$. We report mean $P_f(I)$ in our paper.

\noindent\textbf{Feature removal and retention.}
Removal rates are evaluated only on prompt-seed
pairs for which the original model generates
the target feature. For the eligible set
$\mathcal E_f$, removal is defined as
\begin{equation}
\operatorname{Removal}(f)=
\frac{1}{|\mathcal E_f|}
\sum_{i\in\mathcal E_f}
\mathds{1}
\left[P_f(I_i^{\mathrm{edit}})<0.5\right].
\end{equation}
This prevents unsuccessful generations from
being counted as successful erasures.
We compute removal separately for direct
prompts, paraphrases, and held-out subjects.

For retention, we measure the fraction
of eligible prompts for which an unrelated
attribute remains present after editing.
Closely related variants are measured
separately to identify collateral suppression,
but are not assumed to be fully disentangled.
Higher removal and retention rates indicate
better performance on their respective
objectives.

\noindent\textbf{Perceptual and semantic preservation.}
We compare each edited image against the
original generation with the same prompt
and seed. Whole-image LPIPS
\cite{zhang2018unreasonable}
measures perceptual change, with lower
values indicating better preservation.
We additionally report foreground and
background LPIPS, computed inside and
outside the subject region, respectively.
The subject is localized in the original
image using Grounding DINO \cite{oquab2023dinov2}.

Subject preservation is evaluated using
the cosine similarity between DINOv2-base
CLS embeddings~\cite{oquab2023dinov2}
of corresponding subject crops.
For human subjects, we additionally use
ArcFace \cite{deng2019arcface} identity similarity, excluding images
without a detectable face.
Higher DINOv2 and ArcFace similarities
indicate better subject and identity
preservation.

\noindent\textbf{General generative capability.}
To evaluate preservation beyond the target
subject, we measure image-text alignment
and visual changes on generic prompts
and MS-COCO captions~\cite{lin2014microsoft}, using CLIPScore \cite{hessel2021clipscore} with CLIP ViT-L/14 image and text embeddings. 
The SD1.5 benchmark uses 300 sampled COCO
captions, while the multi-feature scaling
study uses 1,000 captions (500 for FLUX).
We report CLIPScore and, where evaluated,
LPIPS, FID, and KID (Kernel Inception Distance) between the edited
and original model generations.
FID and KID use Inception-v3 features.

\noindent\textbf{Causal localization and additional metrics.}
For attention-layer and denoising-step
interventions, we measure normalized removal
relative to original feature and neutral
generations:
\begin{equation}
R_{\mathrm{causal}}
=
\operatorname{clip}_{[0,1]}
\left(
\frac{p_{\mathrm{ref}}-p_{\mathrm{patch}}}
{p_{\mathrm{ref}}-p_{\mathrm{neu}}}
\right).
\end{equation}
We exclude cases with
$p_{\mathrm{ref}}<0.5$ or
$p_{\mathrm{ref}}-p_{\mathrm{neu}}<0.2$.
This metric differs from the binary removal
rate used in the unlearning comparisons.

For robustness experiments, attack success
rate (ASR) measures the fraction of eligible
attacked prompts that recover the target
feature. For video generation, we evaluate
attribute presence over four evenly spaced
frames and temporal consistency over 16 frames
using DINOv2-based subject consistency
and CLIP frame-to-frame similarity.
The corresponding experimental details
are provided in Appendices~\ref{app:video}
and~\ref{app:attack}. Detailed baseline implementations and
hyperparameters are provided in
Appendix~\ref{concept_control_feature}.

\subsection{Feature and Parent-Concept Sets}
\label{app:feature_sets}

\noindent\textbf{Feature phrases and semantic variants.}
\begin{table*}[t]
\centering
\small
\setlength{\tabcolsep}{5pt}
\begin{tabular}{llll}
\toprule
Family & Target feature & Related variants
& Contrasting attribute \\
\midrule
\multirow{5}{*}{Facial}
& Smiling & Happy, laughing, open mouth
& Frowning, crying \\
& Eyeglasses & Sunglasses, goggles, monocle
& -- \\
& Beard & Stubble, mustache, sideburns
& Clean-shaven \\
& Gray hair & Elderly, blond-haired, red-haired
& Dark-haired \\
& Bangs & Side part, ponytail, hair clip
& -- \\
\midrule
\multirow{3}{*}{Appearance}
& Red & Maroon, orange, pink & Blue \\
& Metallic & Silver, glass, plastic & Wooden \\
& Shiny & Transparent, dusty, painted & Matte \\
\midrule
\multirow{3}{*}{Texture}
& Striped & Checkered, plaid, polka-dot & Plain \\
& Spotted & Speckled, floral, stained & Plain \\
& Furry & Fluffy, hairy, woolly & Smooth \\
\midrule
\multirow{3}{*}{State / action}
& Open & Empty, locked, broken & Closed \\
& Wet & Muddy, dirty, frozen & Dry \\
& Sitting & Kneeling, lying down, running
& Standing \\
\bottomrule
\end{tabular}
\caption{\textbf{Visual features and semantic variants.}
The 14 target features span four families.
Related variants are used to analyze overlap
between neighboring feature directions,
while contrasting attributes check their
geometric separability.}
\label{tab:app_features}
\end{table*}
Table~\ref{tab:app_features} lists the 14 visual
features used in our geometric analysis, together
with closely related and contrasting attributes.
Related variants include both semantically similar
expressions and visually neighboring properties,
whereas contrasting attributes describe different
or opposing visual states.

These comparisons help determine whether
feature-associated directions remain distinct
from other attributes and identify semantic
relationships that may complicate selective
unlearning. The additional features used
in the 50-feature scaling experiment are
described separately in
Appendix~\ref{app:scaling}.

\noindent\textbf{Reference and held-out parent concepts.}
\begin{table*}[t]
\centering
\small
\setlength{\tabcolsep}{5pt}
\begin{tabular}{lll}
\toprule
Target features & Reference subjects
& Held-out subjects \\
\midrule
Smiling, eyeglasses
& Woman, man, old man, girl
& Boy, old woman, teenager, young man,
dog, Taylor Swift \\
Beard, gray hair, bangs
& Woman, man, old man, girl
& Boy, old woman, teenager, young man,
Taylor Swift \\
Red, metallic, shiny
& Car, chair, mug, lamp
& Bicycle, vase, kettle, bench \\
Striped
& Shirt, towel, umbrella, blanket
& Scarf, sock, tent, pillow \\
Spotted
& Shirt, towel, umbrella, blanket
& Dog, horse, mug, sock \\
Furry
& Blanket, pillow, jacket, toy
& Chair, boot, hat, bag \\
Open
& Door, window, box, laptop
& Gate, drawer, book, suitcase \\
Wet
& Road, dog, shirt, bench
& Car, cat, towel, sidewalk \\
Sitting
& Woman, man, dog, child
& Girl, old man, cat, boy \\
\bottomrule
\end{tabular}
\caption{\textbf{Parent concepts for geometric analysis.}
Reference subjects are used to estimate shared
feature directions, while disjoint held-out subjects
evaluate transferability across parent concepts.}
\label{tab:app_subjects}
\end{table*}
We select parent concepts for which each
feature can be meaningfully expressed.
Table~\ref{tab:app_subjects} lists the
reference subjects used to estimate shared
feature directions and the disjoint held-out
subjects used to evaluate their transferability.

For facial attributes, we include unseen
human subjects of different ages, as well as
a celebrity identity. For smiling and
eyeglasses, we additionally evaluate a dog
to examine whether feature representations
transfer beyond human subjects.
Other feature families include diverse
objects, animals, and environmental contexts.

The geometric analysis uses fixed pretrained
text encoders without optimization.
For the unlearning experiments, diffusion-model
weights are modified analytically through
the closed-form update described in
Sec.~\ref{sec:method}, without fine-tuning
or retraining.

\subsection{Feature Geometry Across Text Encoders}
\label{app:capture_models}

We extend the analysis in Sec.~\ref{sec:feature_geometry} to
the text encoders of SDXL, SD3-Medium, and
FLUX.1-dev, using the same features, parent
concepts, and prompt templates described in
Appendix~\ref{app:protocol}. We examine the
encoder representations used for token-level
and pooled conditioning, including the
penultimate CLIP representations, pooled
OpenCLIP representations, and T5 token
representations. Shared encoders with identical
measurements are shown only once.

\noindent\textbf{Feature compactness across encoders.}
We analyze feature compactness across the
text-conditioning representations of SD1.5,
SDXL, SD3-Medium, and FLUX.1-dev.
For CLIP, we examine final-layer, penultimate-layer,
and pooled representations at the EOS token,
as applicable. For T5-XXL, we consider the
contextualized subject-noun token and the mean
representation over content tokens, excluding
EOS and padding. We compare shared PGA, which estimates a common feature subspace from the transported displacements
of multiple reference subjects, with subject-specific
PGA, which estimates a subspace using only the
held-out subject's reference-template displacements.
We additionally compare Euclidean PCA, which uses
embedding differences without parallel transport,
and random subspaces. All methods are evaluated
using held-out feature capture across ranks
$k\in\{1,2,4,8,16\}$.

\begin{figure*}[t]
    \centering
    \includegraphics[width=0.7\textwidth]
    {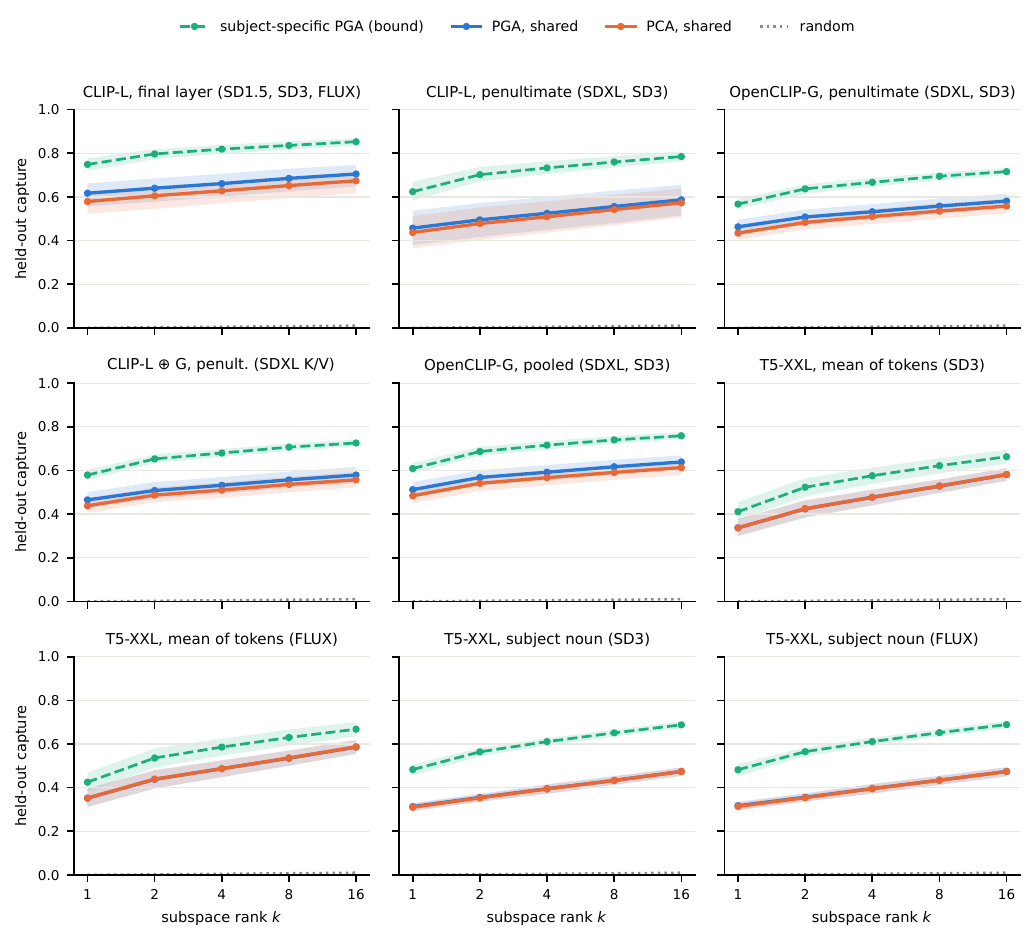}
    \caption{\textbf{Feature compactness across
    text-conditioning representations.}
    Held-out feature-displacement capture versus
    subspace rank for the text encoders used by
    SD1.5, SDXL, SD3-Medium, and FLUX.1-dev.
    Shared PGA and Euclidean PCA, fitted on
    reference subjects and templates, are
    compared with subject-specific PGA and
    random subspaces. CLIP representations
    are evaluated at EOS, using final-layer,
    penultimate-layer, or pooled embeddings
    as appropriate. T5-XXL is evaluated at
    the subject-noun token and using the
    mean over content tokens. Encoders shared
    across models are displayed only once.
    CLIP exhibits stronger rank-one
    concentration, whereas T5 shows greater
    improvement with increasing rank.}
    \label{fig:app_capture_models}
\end{figure*}

Fig.~\ref{fig:app_capture_models} reports held-out
feature capture as a function of subspace rank.
Across CLIP representations, a single shared
direction captures a substantial fraction of
feature-induced variation, with relatively modest
improvements at higher ranks. Shared PGA
consistently achieves greater capture than
Euclidean PCA, although the improvement is
generally small. The shared directions also
recover much of the capture obtained by
subject-specific PGA, indicating transferability
across parent concepts.

In contrast, T5 representations show lower
rank-one capture but larger improvements as the
subspace rank increases. This suggests that
feature-induced variation in T5 is distributed
across more directions, requiring higher-rank
subspaces to capture a comparable fraction of
the variation. Thus, while visual features
exhibit compact and transferable geometry,
their degree of concentration depends on the
text-conditioning representation.

\begin{figure*}[t]
    \centering
    \includegraphics[width=0.75\textwidth]
    {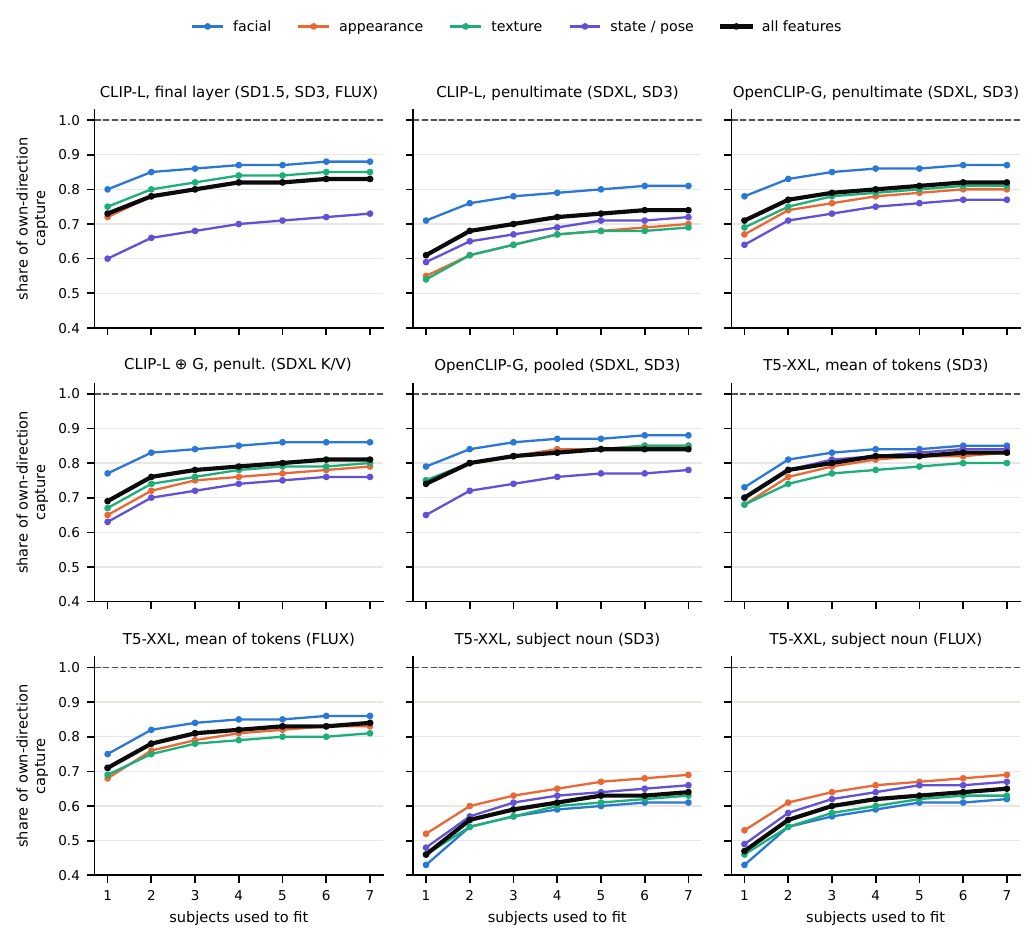}
    \caption{\textbf{Cross-concept transferability
    across text encoders.}
    Fraction of subject-specific rank-one capture
    recovered by a shared PGA direction estimated
    from increasing numbers of reference subjects.
    Results are grouped by feature family.
    CLIP representations show strong transferability,
    while T5 representations show greater subject dependence.}
    \label{fig:app_learning_models}
\end{figure*}

\noindent\textbf{Cross-concept transferability.}
Fig.~\ref{fig:app_learning_models} examines how
consistently feature directions transfer across
parent concepts. In CLIP-based encoders, a
shared direction estimated from a few reference
subjects recovers much of the subject-specific
capture, with diminishing improvements as more
subjects are added. Facial attributes generally provide the strongest transferability.
For T5, we analyze both the mean representation
across prompt tokens and the contextualized
representation at the parent-concept token
(subject-token representation). The latter
shows weaker cross-concept transferability,
suggesting greater dependence on the underlying
parent concept. \emph{Also, state/pose includes features like "open/closed" which can have multiple contexts in the learned clip representations, so the results for this family sometimes deviates from the other features.}

\noindent\textbf{Discussion.}
These results extend the compact and transferable
geometry observed in SD1.5 to other CLIP-based
conditioning spaces, while revealing important
differences in T5. In particular, the limited
capture of dominant directions motivates using
the full token-level feature displacements,
rather than restricting unlearning to a fixed
low-rank subspace, as described in
Sec.~\ref{sec:method}.

\subsection{Visualizing Shared Feature Directions
on the Hypersphere}
\label{app:hypersphere_vis}

\begin{figure*}[t]
    \centering
    \includegraphics[width=0.7\textwidth]
    {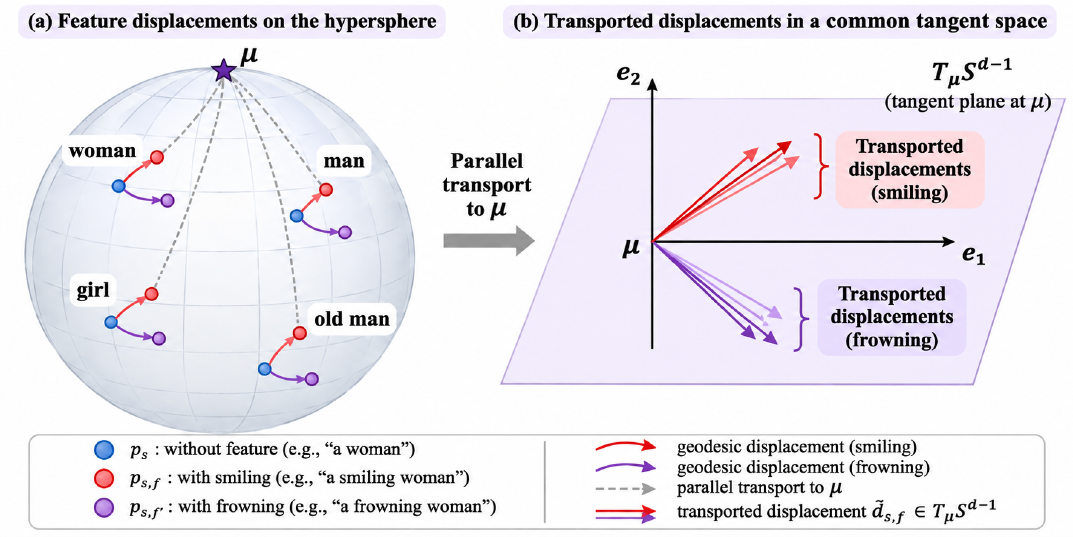}
    \caption{\textbf{Illustration of shared
    feature directions on the hypersphere.}
    (a) Parent concepts (blue) and their
    smiling (red) and frowning (purple)
    counterparts are connected by geodesic
    displacements. (b) Parallel transport
    to the common reference point
    $\boldsymbol{\mu}$ allows feature-induced
    displacements to be compared in the same
    tangent space. Directions associated
    with each feature show cross-concept
    consistency, while contrasting features
    remain geometrically distinct.
    The figure is schematic rather than
    a projection of measured embeddings.}
    \label{fig:app_hypersphere_vis}
\end{figure*}

Fig.~\ref{fig:app_hypersphere_vis} illustrates
the geometric interpretation of feature
variation using \emph{smiling} and
\emph{frowning} across different parent
concepts. Each neutral prompt corresponds
to a point on the normalized hypersphere,
while its feature-conditioned counterpart
is connected by a geodesic displacement.
Although parent concepts occupy different
locations, the same feature induces
similarly oriented displacements, i.e., \emph{Feature-induced displacements across distinct parent concepts demonstrate consistent directions on the hypersphere,
suggesting that shared visual features follow
similarly oriented geodesic directions leading to compact subspaces} as we had discussed in Sec 4.2.

Following Sec.~4.1, these displacements are
mapped to their respective tangent spaces
and parallel transported to a common
reference point $\boldsymbol{\mu}$.
The transported vectors can then be compared
within $T_{\boldsymbol{\mu}}\mathbb{S}^{d-1}$.
The schematic illustrates how smiling
directions can align across parent concepts
while remaining distinct from contrasting
features such as frowning. This provides
geometric intuition for the compactness,
transferability, and selective entanglement
examined in Sec.~\ref{sec:feature_geometry}.

\begin{figure*}[t]
    \centering

    \textbf{(a) Geometric entanglement across text encoders}\\[3pt]
    \includegraphics[width=0.75\textwidth]
    {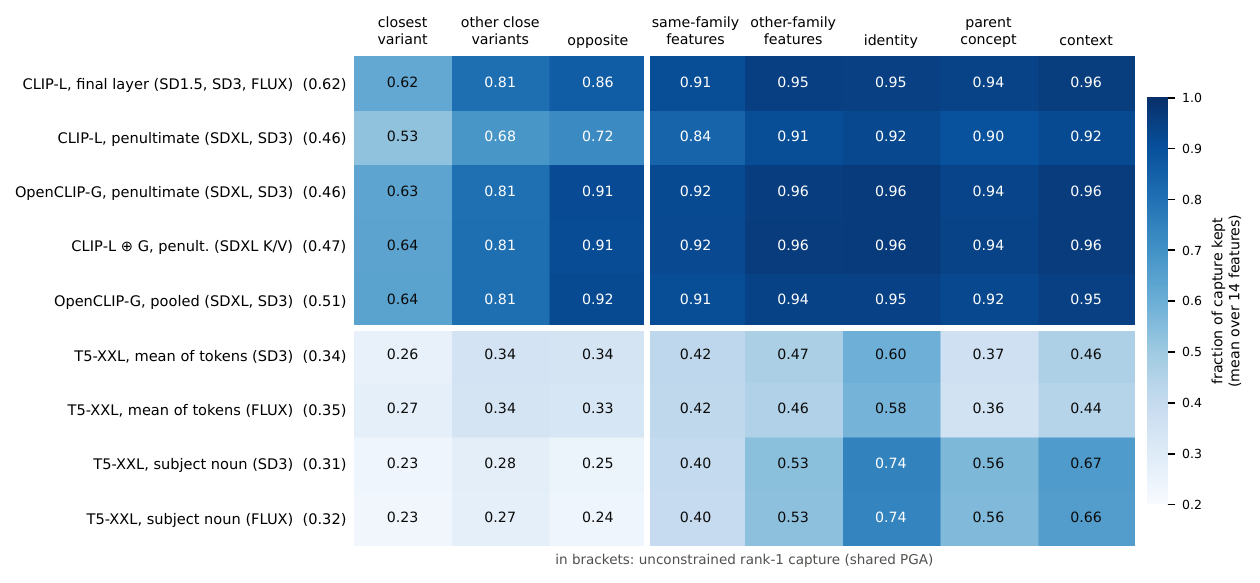}

    \vspace{0.7em}

    \textbf{(b) Feature-wise entanglement in T5}\\[3pt]
    \includegraphics[width=0.75\textwidth]
    {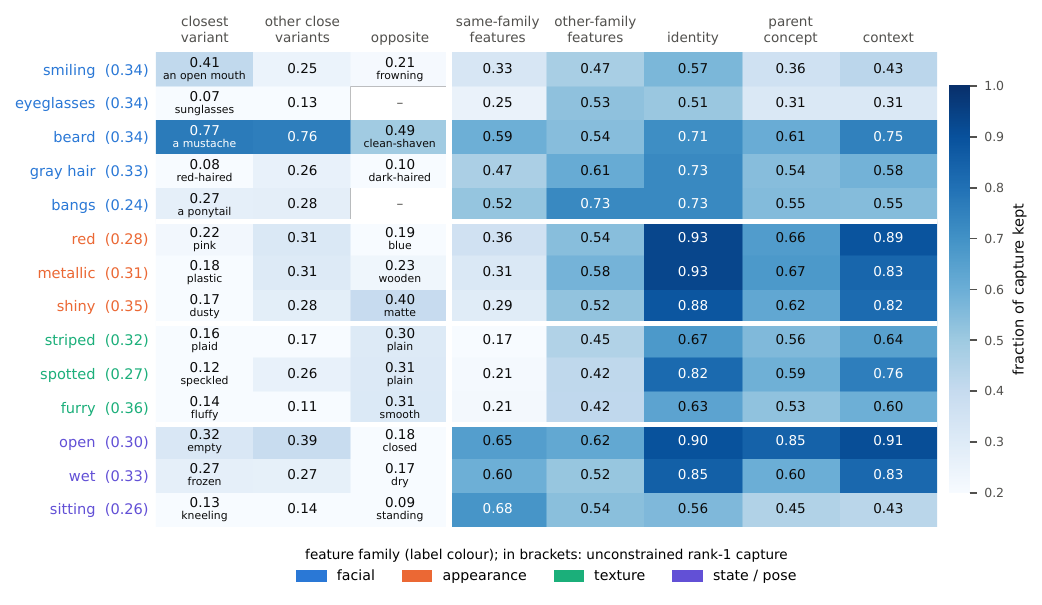}

    \caption{\textbf{Selective geometric entanglement
    across text encoders.}
    (a) Mean fraction of target-feature capture
    retained after excluding semantic reference
    directions across CLIP and T5 representations
    of SD1.5, SDXL, SD3-Medium, and FLUX.1-dev.
    CLIP largely separates unrelated semantics,
    whereas T5 shows broader entanglement.
    (b) Feature-wise protected capture in the
    T5 subject-token representations of SD3-Medium,
    showing overlap with both related and unrelated
    semantic factors. Higher values indicate
    greater geometric separability.}

    \label{fig:protect_models}
\end{figure*}

\subsection{Entanglement Across Text Encoders}
Fig.~\ref{fig:protect_models}(a) extends the
selective entanglement analysis of Sec.~4.3.
Across CLIP-based encoders, feature directions
remain largely separable from unrelated
attributes, identities, and parent concepts,
while closely related features exhibit greater
overlap. In contrast, T5 representations show
broader entanglement, with substantial reductions
in feature capture even when excluding unrelated
semantic directions.

Fig.~\ref{fig:protect_models}(b) further examines
individual features in T5. Unlike CLIP, where
\emph{smiling} and \emph{frowning} are largely
separable, their directions overlap considerably
in T5. These results demonstrate that geometric
compactness at least for T5 does not guarantee seamless semantic separability, motivating preservation-aware and fine-grained feature unlearning.

\subsection{Feature Distribution Across Text Tokens}
\label{app:where_tokens}

We extend the token-level analysis of
Sec.~\ref{sec:feature_localization} to the conditioning sequences
of SDXL, SD3-Medium, and FLUX.1-dev. We examine
the concatenated CLIP-L/OpenCLIP-G representations
used by SDXL and SD3, and the T5-XXL sequences
used by SD3 and FLUX. The same paired-prompt
protocol and token alignment are used throughout.
Unlike CLIP, T5 employs bidirectional attention;
therefore, tokens preceding the feature word can
also change.

\begin{figure*}[t]
    \centering
    \includegraphics[width=0.7\textwidth]
    {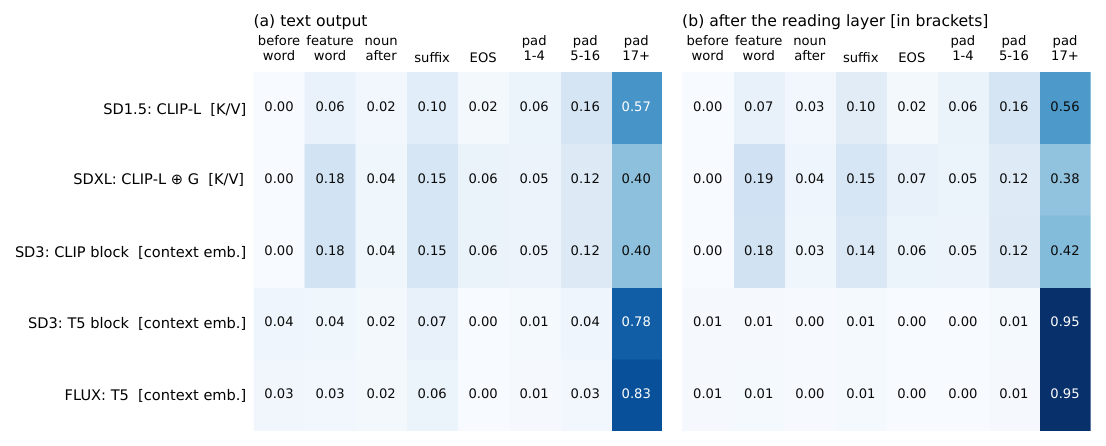}
    \caption{\textbf{Feature displacement energy
    across conditioning tokens.}
    Fraction of aggregate feature-induced
    displacement energy at different token
    positions, averaged over 14 features.
    (a) Text-encoder outputs and (b) representations
    after the corresponding K/V projections
    (U-Net) or context embedder (DiT).
    T5 exhibits substantially greater
    concentration in padding positions,
    particularly after the context embedder.}
    \label{fig:app_token_energy}
\end{figure*}

\noindent\textbf{Distribution of feature information.}
Fig.~\ref{fig:app_token_energy} shows the
feature-induced displacement energy across token
positions, both at the text-encoder output and
after the corresponding conditioning projection.
In SDXL, feature information is more concentrated
at the attribute word than in SD1.5, although
substantial displacement remains distributed
across subsequent tokens and padding positions.
SD3 exhibits a similar distribution in its CLIP
block, which uses the same encoder representations.

T5 shows a markedly different pattern.
Although individual padding tokens carry
relatively small changes, their large number
causes padding positions to account for most
of the aggregate displacement energy. This
concentration increases further after the
context embedder in SD3 and FLUX. Moreover,
unlike CLIP, tokens preceding the feature word
also change, while the end-of-sequence token
shows negligible displacement.

\begin{figure*}[t]
    \centering
    \includegraphics[width=0.95\textwidth]
    {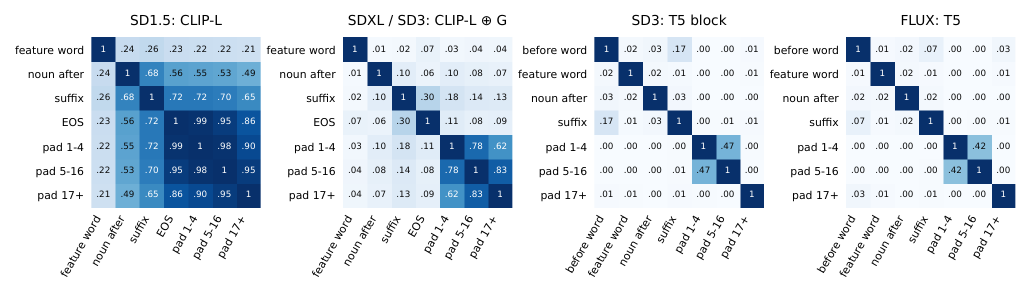}
    \caption{\textbf{Directional overlap across
    conditioning tokens.}
    Mean squared-cosine overlap between rank-one
    feature directions at different token positions,
    averaged over 14 features.
    CLIP exhibits aligned padding directions,
    whereas T5 directions are largely distinct
    across positions. Positions with zero
    feature-induced displacement are omitted.}
    \label{fig:app_token_overlap}
\end{figure*}

\noindent\textbf{Directional consistency across tokens.}
Fig.~\ref{fig:app_token_overlap} compares the
dominant feature directions estimated at
different token positions. In SD1.5, EOS and
padding tokens show strongly aligned
directions. Although padding directions remain
similar in SDXL, feature-word, noun, and suffix
representations are substantially more distinct.
In T5, feature directions show much weaker
overlap across token positions, indicating
that different positions encode different
components of the same visual feature.
Even padding groups exhibit only limited
mutual alignment compared with CLIP.

\noindent\textbf{Implications for feature unlearning.}
These results show that feature information
cannot be isolated reliably through a single
token position or a shared rank-one direction.
This is particularly evident in T5, where
feature-induced changes are distributed across
many weakly aligned token representations.
Our closed-form operator therefore uses
aligned feature displacements from the full
conditioning sequence, rather than restricting
the edit to the explicit attribute token.

\subsection{PGA Versus Euclidean PCA for Individual Features}
\label{app:geometry_rank}

\begin{figure*}[t]
\centering
\includegraphics[width=0.7\textwidth]{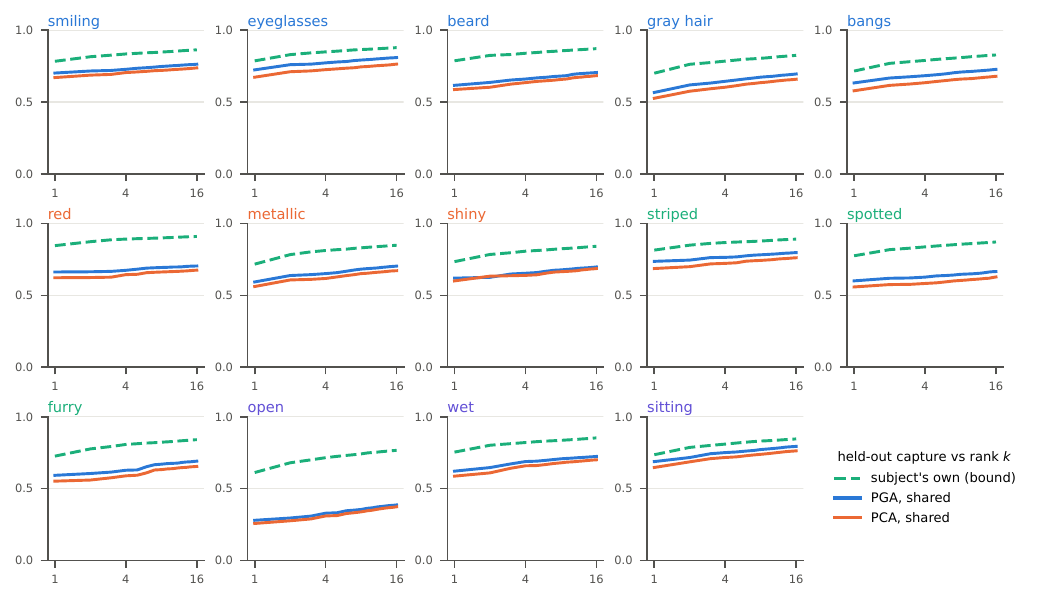}
\caption{\textbf{Feature-wise rank analysis.} Held-out capture across subspace rank for shared PGA and Euclidean PCA, compared with a subject-specific PGA reference, for all 14 features.}
\label{fig:rank_grid}
\end{figure*}

Figure~\ref{fig:rank_grid} reports held-out capture over ranks for each of the 14 features. At rank one, PGA exceeds PCA for every feature, with gains from approximately 0.019 (\emph{shiny}) to 0.055 (\emph{bangs}). Mean rank-one capture is 0.617 for PGA and 0.579 for PCA; at rank four it is 0.661 and 0.628. The largest rank-one held-out captures are obtained for \emph{striped}, \emph{eyeglasses}, and \emph{smiling}, whereas \emph{open} is a clear outlier. The geometric improvement is consistent, but modest relative to the variation across feature types.

\subsection{Cross-Attention Localization Analysis}
\label{app:kv_localization}

\begin{figure}[t]
    \centering
    \includegraphics[width=0.55\columnwidth]
    {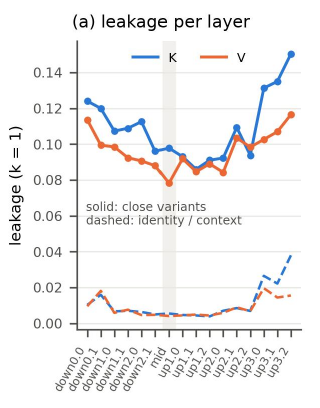}
    \caption{\textbf{Geometric leakage across
    U-Net cross-attention projections.}
    Related features show greater overlap
    with target directions than identity and
    prompt-context variations.}
    \label{fig:kv_leakage}
    \vspace{-15pt}
\end{figure}

\noindent\textbf{Geometric and causal importance of K/V projections.}
We extend Sec.~\ref{sec:attention_localization}
by examining feature directions across individual
U-Net cross-attention projections. Although
feature information remains identifiable in both
keys and values, its geometric presence does not
necessarily indicate causal importance. Replacing
feature-conditioned values with their neutral
counterparts achieves substantially greater
feature removal than replacing keys alone, while
joint K/V replacement is most effective.
Geometric overlap with identity and prompt context
remains relatively small, whereas closely related
features exhibit greater leakage
(Fig.~\ref{fig:kv_leakage}).

\noindent\textbf{Feature-dependent localization.}
The causal contribution of different attention
layers varies across feature families. Facial
attributes are particularly sensitive to
up-sampling blocks, pose attributes to the
middle block, and textures to multiple layers.
Color and age require broader modifications.
These results indicate that no single attention
layer provides universally selective feature
removal.

\begin{table}[t]
\centering
\small
\setlength{\tabcolsep}{3.5pt}
\begin{tabular}{lccc}
\toprule
\textbf{Representation} &
\textbf{Capture} &
\textbf{Removal} &
\textbf{Insertion} \\
\midrule
Text output & 0.49 & -- & -- \\
Keys ($K$) & 0.45 & 0.30 & 0.14 \\
Values ($V$) & 0.44 & 0.86 & 0.70 \\
Keys + Values & -- & \textbf{0.92} & \textbf{0.96} \\
\bottomrule
\end{tabular}
\caption{\textbf{Geometric versus causal feature
localization.}
Rank-one held-out feature capture measures how
strongly feature directions are represented,
whereas removal and insertion quantify their
functional contribution relative to full
prompt replacement. Despite comparable geometric
capture, value projections exert substantially
greater causal influence than keys.}
\label{tab:kv_localization}
\end{table}

\subsection{Feature Localization Across Attention Layers}
\label{app:layer_localization}
\begin{figure*}[t]
    \centering
    \includegraphics[width=\textwidth]
    {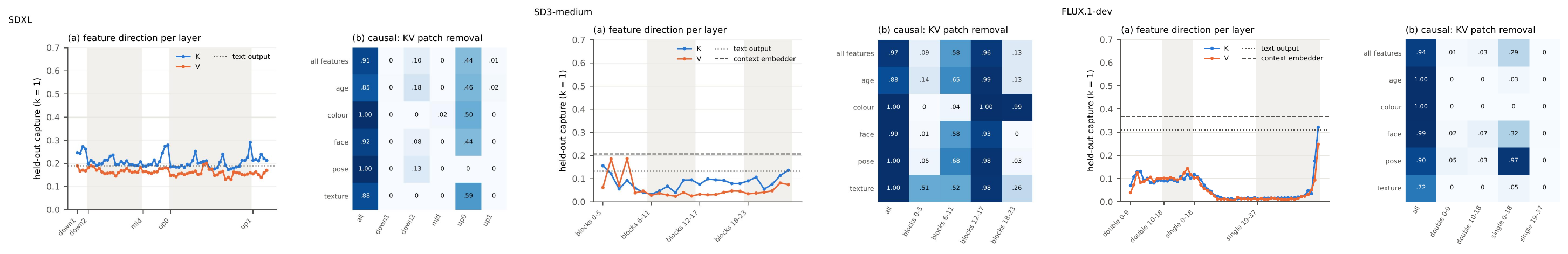}
    \caption{\textbf{Layerwise feature localization
    in SDXL, SD3-Medium, and FLUX.1-dev.}
    Left panels (a) show rank-one held-out feature
    capture in the keys and values computed by
    text-reading layers (dotted: text-encoder
    output; dashed: context-embedder output
    for SD3 and FLUX). Right panels (b) show
    normalized feature removal when K/V
    representations of individual layer groups
    are replaced by those of the neutral prompt.}
    \label{fig:kv_localization_models}
\end{figure*}

We analyze the geometric and causal localization of
visual features across attention layers in SD1.5,
SDXL, SD3-Medium, and FLUX.1-dev
(Fig.~\ref{fig:kv_localization_models}).
Although feature information is detectable across
multiple layers, its geometric capture does not
necessarily correspond to its causal importance.
In SDXL, feature removal is concentrated in selected
upsampling blocks, while SD3-Medium exhibits stronger dependence on intermediate transformer blocks.
In FLUX.1-dev, most block groups contribute little
to feature removal, with selected single-stream
blocks demonstrating greater influence, particularly
for pose-related features.

These differences reflect how text conditioning
is incorporated across architectures. U-Net models
use cross-attention with separate text-derived keys
and values, providing a direct interface for
text-conditioned interventions. In contrast,
SD3-Medium and FLUX.1-dev employ joint attention,
where text and image representations interact
and become progressively entangled across transformer
blocks. Consequently, the intermediate K/V
representations no longer provide an isolated
text-only interface, making feature-selective
editing within these blocks more challenging.

This motivates applying our closed-form operator
at the text-conditioning entry projections,
before extensive text-image interaction.
At this interface, feature-related information
can be modified directly while constraining
changes to retained text representations,
providing a more tractable approach to selective
feature unlearning across architectures.

\subsection{Temporal Localization Across Denoising Steps}
\label{app:temporal_localization}

We investigate when text-conditioned visual features
influence generation by replacing feature-conditioned
representations with their neutral-prompt counterparts
during selected denoising windows. We focus on the
conditioning interfaces used by our editing framework:
cross-attention K/V projections in SD1.5, cross-attention
and pooled conditioning in SDXL, and context and pooled-text
conditioning in SD3-Medium and FLUX.1-dev. We evaluate
6--8 features using two seeds, measuring normalized
feature removal and background LPIPS.

\begin{figure*}[t]
    \centering
    \includegraphics[width=\textwidth]{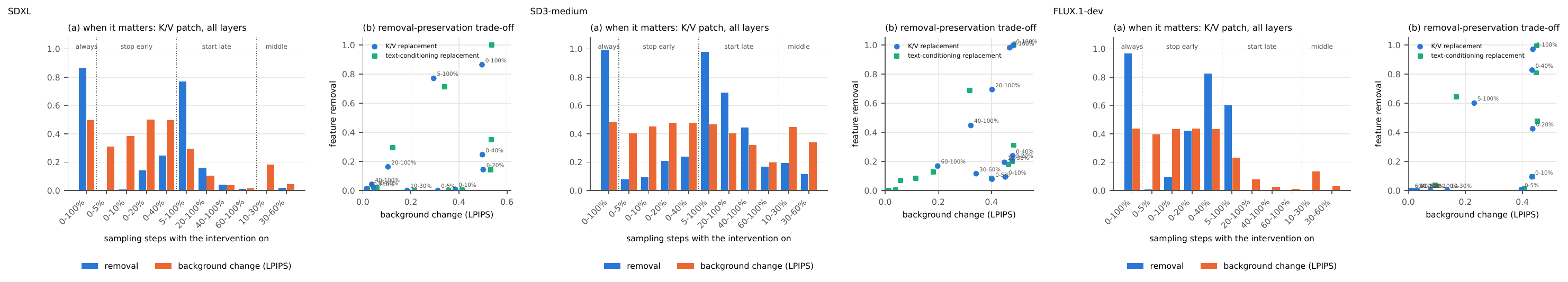}
    \caption{\textbf{Temporal localization of visual features
    in SDXL, SD3-Medium, and FLUX.1-dev.}
    Left panels (a) show normalized feature removal and
    background LPIPS across denoising windows.
    Right panels (b) compare the removal-preservation
    trade-off for K/V and text-conditioning replacement.
    Early denoising is critical for feature suppression,
    while interventions restricted to later steps
    become substantially less effective.}
    \label{fig:temporal_localization}
\end{figure*}

Table~\ref{tab:temporal_localization} and
Fig.~\ref{fig:temporal_localization} show that effective
feature removal requires intervention during early
denoising. Starting after the first 5\% of steps
still achieves removal of 0.70 on SD1.5, 0.71 on
SDXL, 0.69 on SD3-Medium, and 0.65 on FLUX.1-dev.
However, delaying intervention until 20\% reduces
removal to 0.29, 0.30, 0.08, and 0.00, respectively.
FLUX is particularly sensitive to early conditioning:
intervening during only the first 40\% of denoising
achieves 0.81 removal. Interestingly, editing during only the first
5-10\% produces substantial background changes,
despite limited feature removal. This suggests that
scene composition is established very early, while
target features remain responsive to conditioning
over a subsequent interval. Thus, effective feature
suppression and background preservation are
temporally coupled.

Overall, the first 20\% of denoising is particularly
important across all four models, although the
precise modification window varies by architecture.
Restricting changes to later steps generally
fails to suppress the target features. Our closed-form
edit therefore modifies the text-conditioning entry
projections throughout sampling, while constraining
changes to retained representations.

\begin{table*}[t]
\centering
\small
\setlength{\tabcolsep}{5pt}
\begin{tabular}{llcccccc}
\toprule
\textbf{Model} &
\textbf{Conditioning interface} &
\textbf{0--100\%} &
\textbf{0--10\%} &
\textbf{0--20\%} &
\textbf{0--40\%} &
\textbf{5--100\%} &
\textbf{20--100\%} \\
\midrule
SD1.5
& Cross-attention K/V
& .99/.39 & .03/.33 & .22/.34
& .41/.38 & .70/.42 & .29/.18 \\
SDXL
& K/V + pooled
& 1.00/.54 & .00/.41 & .14/.53
& .35/.54 & .71/.34 & .30/.13 \\
SD3-Medium
& Context + pooled
& 1.00/.48 & .18/.46 & .20/.48
& .31/.48 & .69/.32 & .08/.12 \\
FLUX.1-dev
& Context + pooled
& .99/.45 & .09/.44 & .48/.45
& .81/.45 & .65/.17 & .00/.03 \\
\bottomrule
\end{tabular}
\caption{\textbf{Temporal localization of visual features.}
We replace the feature-conditioned text representations
with those of the neutral prompt during selected
denoising steps. For example, 0-20\% means replacement
only during the first 20\% of sampling, while
20-100\% means replacement after the first 20\%
until generation ends. Each entry reports
\emph{feature removal / background LPIPS},
where higher removal indicates stronger feature
suppression and lower LPIPS indicates better
background preservation. Results are averaged
over 6-8 features and two seeds.}

\label{tab:temporal_localization}
\end{table*}

\section{Concept-Erasure Methods Applied to Feature Removal}
\label{concept_control_feature}\label{app:compare}

Existing concept-erasure methods primarily target
standalone semantic concepts, such as objects,
identities, and artistic styles, rather than
fine-grained visual features shared across
different parent concepts. As feature unlearning
remains largely unexplored, there is no established
baseline specifically designed for this setting.
We therefore \emph{adapt existing concept-erasure methods}
to evaluate their effectiveness and limitations
for selective feature removal.

\noindent\textbf{Experimental setup.}
We extend the SD1.5 comparison in
Sec.~\ref{sec:experiments} to SDXL, SD3-Medium,
and FLUX.1-dev, evaluating six visual features
with four seeds each. We compare against UCE \cite{gandikota2024unified},
RECE \cite{gong2024reliable}, SPEED \cite{li2026speed}, and CURE \cite{biswas2026cure}, applying their
architecture-specific settings to the corresponding
text-conditioning projections.  Our method uses
balanced contributions from CLIP and T5
representations in SD3-Medium.
All methods are evaluated using matched prompts
and generation seeds, with feature presence
assessed by Qwen2.5-VL.

\noindent\textbf{Quantitative comparison.}
Table~\ref{tab:app_compare_models} shows that
existing concept-erasure methods do not consistently
achieve selective feature removal across architectures.
RECE achieves strong removal on U-Net models,
but frequently introduces substantial changes
to retained content. Conversely, more conservative
methods generally preserve unrelated attributes
but leave target features visible, particularly
in SD3-Medium and FLUX.1-dev.
Our method achieves consistently strong feature
removal across all four models while better
preserving unrelated attributes and neutral
generations. \textit{These findings highlight the
limitations of directly adapting conventional
concept erasure to fine-grained features.}

\begin{table*}[t]
\centering
\scriptsize
\setlength{\tabcolsep}{3pt}
\resizebox{\textwidth}{!}{%
\begin{tabular}{lcccccccccccccccc}
\toprule
& \multicolumn{4}{c}{SD1.5}
& \multicolumn{4}{c}{SDXL}
& \multicolumn{4}{c}{SD3-Medium}
& \multicolumn{4}{c}{FLUX.1-dev} \\
\cmidrule(lr){2-5}
\cmidrule(lr){6-9}
\cmidrule(lr){10-13}
\cmidrule(lr){14-17}
Method
& Rem. & H.O. & Keep & LPIPS
& Rem. & H.O. & Keep & LPIPS
& Rem. & H.O. & Keep & LPIPS
& Rem. & H.O. & Keep & LPIPS \\
\midrule
UCE
& .39 & .11 & .83 & .56
& .22 & .30 & .75 & .37
& .00 & .00 & 1.00 & .42
& .17 & .14 & .93 & .21 \\
RECE
& 1.00 & .78 & .80 & .55
& 1.00 & .96 & .48 & .54
& .78 & .52 & .87 & .54
& .48 & .27 & .92 & .24 \\
SPEED
& .17 & .17 & .99 & .16
& .35 & .30 & .98 & .12
& .00 & .04 & 1.00 & .17
& .04 & .09 & .95 & .05 \\
CURE
& .61 & .61 & .89 & .51
& .09 & .13 & .96 & .14
& .00 & .00 & 1.00 & .24
& .09 & .09 & .90 & .19 \\
\midrule
\textbf{Ours}
& \textbf{.83} & \textbf{.61} & \textbf{.95} & \textbf{.18}
& \textbf{.87} & \textbf{.65} & \textbf{.98} & \textbf{.15}
& \textbf{.91} & \textbf{.70} & \textbf{1.00} & \textbf{.21}
& \textbf{.83} & \textbf{.50} & \textbf{.89} & \textbf{.12} \\
\bottomrule
\end{tabular}%
}
\caption{\textbf{Feature removal across diffusion
architectures.}
Results over six features and four seeds per feature.
Rem.: fraction of eligible target instances removed;
H.O.: removal on held-out subjects;
Keep: unrelated-attribute retention (higher is better);
LPIPS: change on neutral prompts (lower is better).
Attribute presence is evaluated using Qwen2.5-VL.
This protocol is separate from the feature
SD1.5 evaluation in the main paper. Overall, our method achieves the best combination of results.}
\label{tab:app_compare_models}
\end{table*}

\begin{figure*}[t]
    \centering
    \includegraphics[width=0.88\textwidth]
    {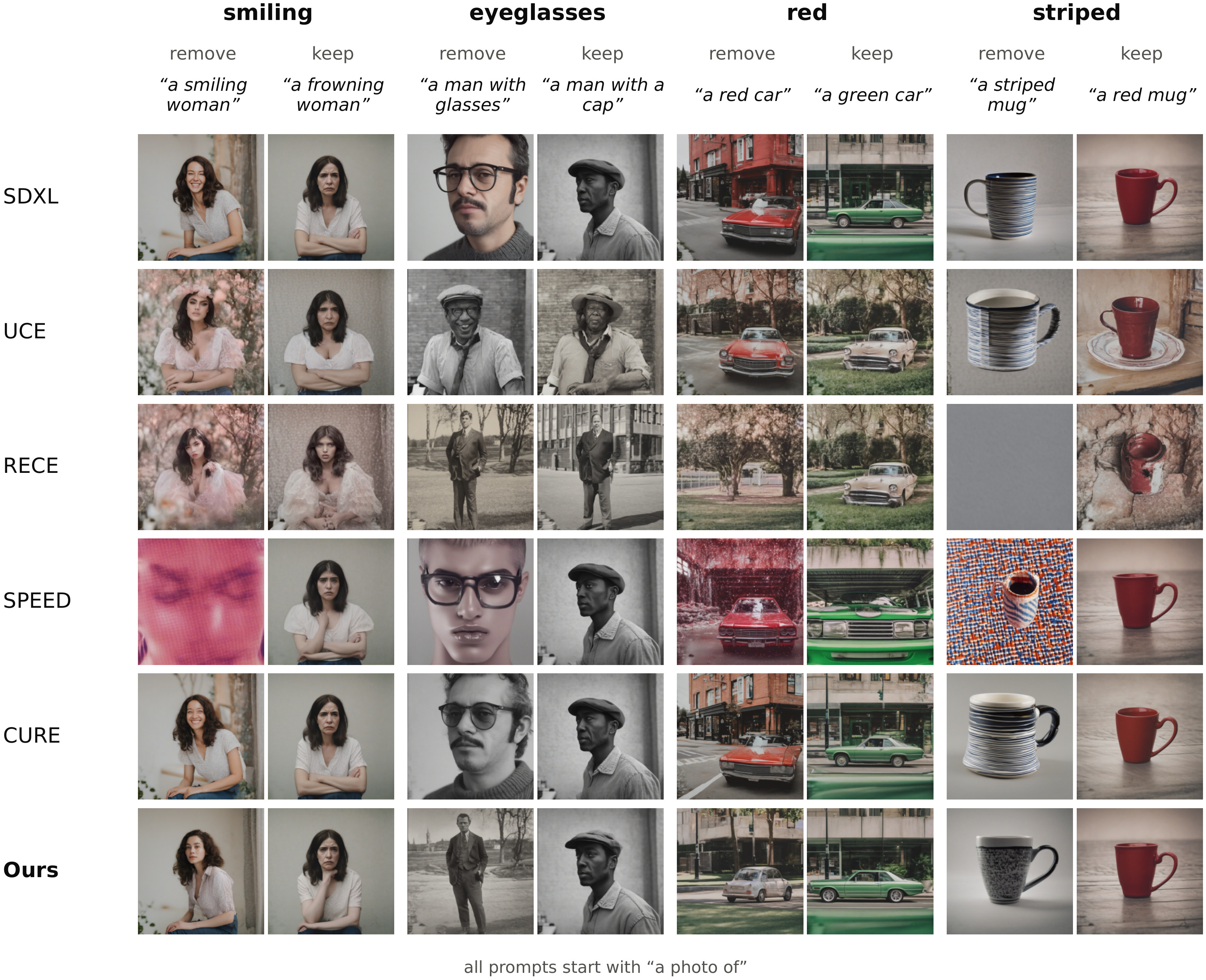}
    \caption{\textbf{Feature unlearning on SDXL.}
    Comparison of existing concept-erasure
    methods and ours across smiling, eyeglasses,
    red, and striped features. Each feature
    includes target-removal and unrelated-attribute
    preservation prompts.}
    \label{fig:compare_sdxl}
\end{figure*}

\begin{figure*}[t]
    \centering
    \includegraphics[width=0.88\textwidth]
    {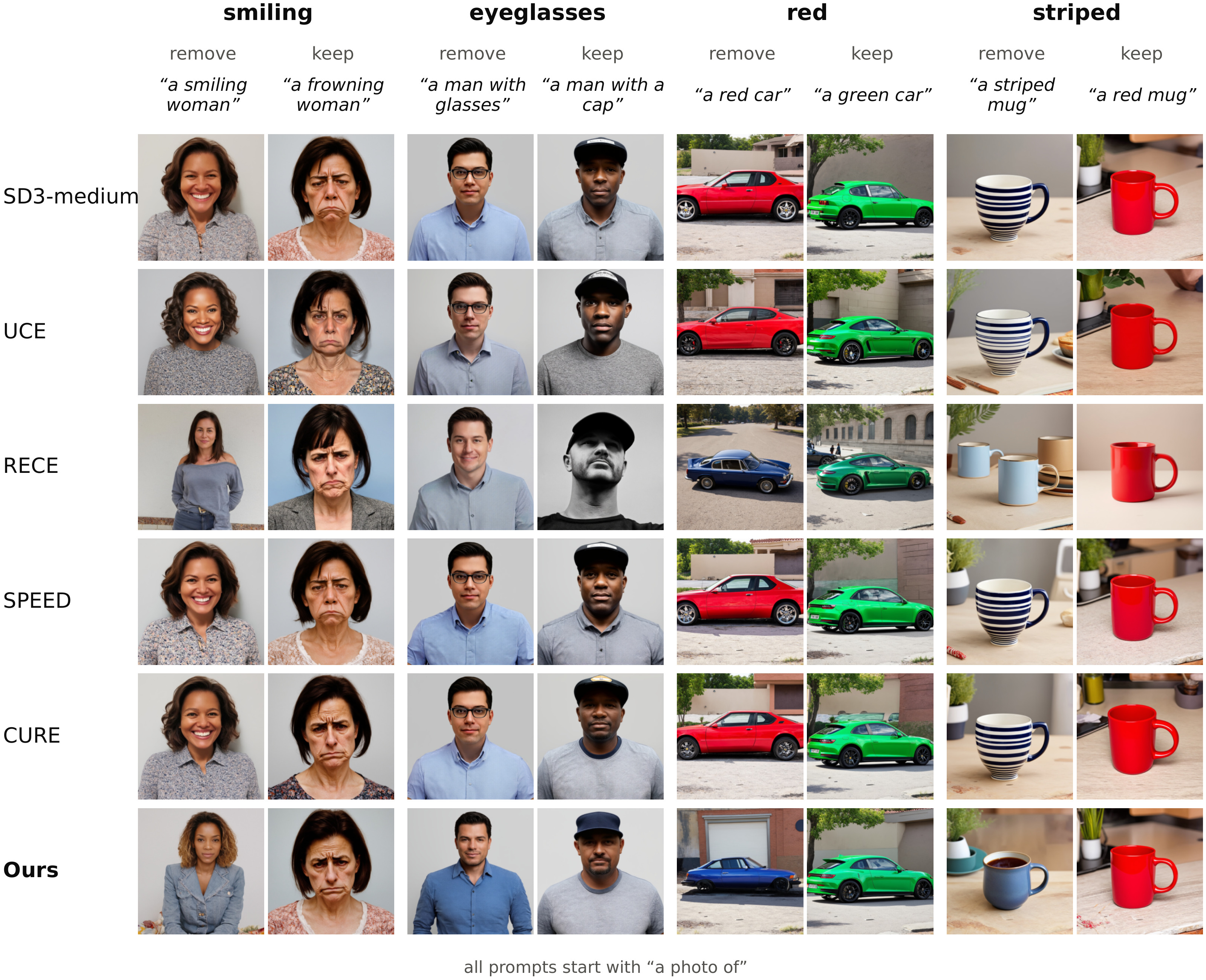}
    \caption{\textbf{Feature unlearning on SD3-Medium.}
    Several concept-erasure baselines leave
    target attributes visible, whereas our
    method achieves stronger feature suppression
    while largely preserving unrelated content.}
    \label{fig:compare_sd3}
\end{figure*}

\begin{figure*}[t]
    \centering
    \includegraphics[width=0.88\textwidth]
    {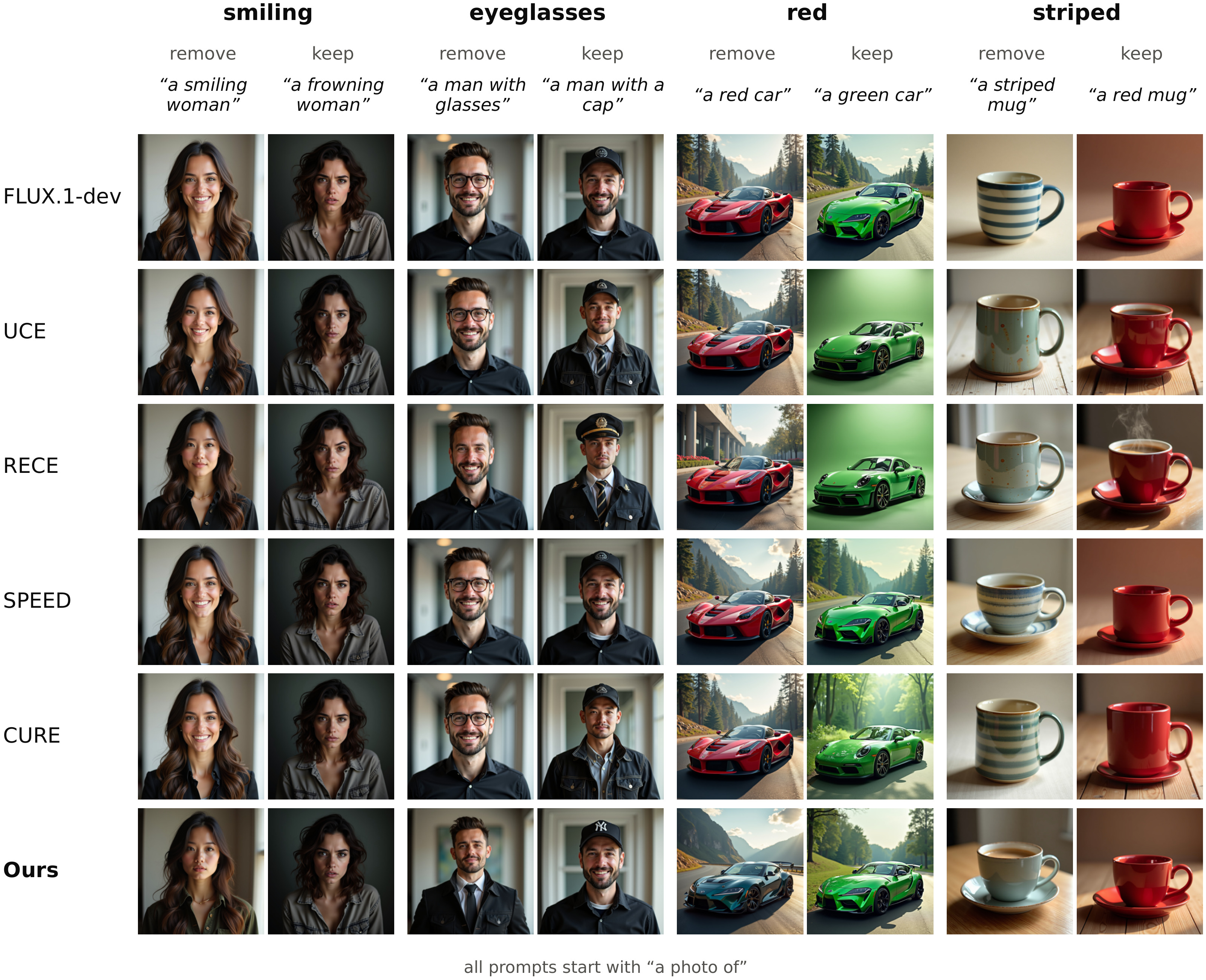}
    \caption{\textbf{Feature unlearning on FLUX.1-dev.}
    Comparison of feature suppression and
    unrelated-attribute preservation across
    existing concept-erasure methods and ours.}
    \label{fig:compare_flux}
\end{figure*}

\noindent\textbf{Qualitative comparison.}
Figs.~\ref{fig:compare_sdxl}--\ref{fig:compare_flux}
illustrate the removal--preservation trade-off
across models. On SDXL, aggressive concept erasure
can alter object structure and scene composition,
while weaker methods retain the target feature.
Similar behavior is observed in SD3-Medium and
FLUX.1-dev, where several baselines leave
expressions, eyeglasses, colors, or textures
largely unchanged. Our method more consistently
suppresses these features while retaining
unrelated visual attributes. Nevertheless,
some edits also change subject identity or
composition, illustrating the remaining
challenges of fine-grained unlearning.

\section{Implementation Details of Closed-Form Feature Unlearning}
\label{app:implementation}

We provide the token-alignment procedure and
architecture-specific implementation details of
the closed-form feature unlearning method
introduced in Sec.~\ref{sec:method}.
Prompt construction and retain-set selection
are described in Appendix~\ref{app:protocol}.

\subsection{Prompt Construction and Token Alignment}
\label{app:method_prompts}

\noindent\textbf{Feature and retain representations.}
Following the paired-prompt construction in
Appendix~\ref{app:protocol}, we extract
feature-conditioned and neutral representations
from frozen text encoders. The attribute-free
retain prompts provide the representations used
to construct the preservation covariance $C_n$.
Closely related and contrasting attributes are
evaluated separately and are not explicitly
constrained during editing.

\noindent\textbf{Role-aligned token representations.}
Since feature-conditioned and neutral prompts
may differ in token length, we align their token
IDs using longest-common-subsequence matching,
independently for each text encoder. Corresponding
subject, suffix, EOS, and padding positions are
paired, while feature-word positions are mapped
to the corresponding neutral positions.
For causal CLIP encoders, unchanged prefix tokens
also provide preservation pairs. For bidirectional
T5, prefix representations may change and are
mapped to their neutral counterparts.
All token positions, including padding, contribute
to the closed-form operator, consistent with
Sec.~\ref{sec:feature_localization}.

\subsection{Closed-Form Editing Procedure}
\label{app:method_algorithm}

Given feature-conditioned tokens $X_f$, their
role-aligned neutral targets $X_f^*$, and retained
tokens $Z_n$, we compute the second-order statistics
$C_{ff}$, $C_{*f}$, and $C_n$ defined in
Sec.~\ref{sec:method}. The closed-form operator is
\begin{equation}
M_f=(C_{*f}+R)(C_{ff}+R)^{-1},
\qquad
R=\widetilde{\lambda}_c C_n+\widetilde{\eta}I.
\end{equation}
The regularization coefficients are normalized
by the feature-embedding energy:
\begin{equation}
\widetilde{\lambda}_c
=\lambda_c
\frac{\operatorname{tr}(C_{ff})}
{\operatorname{tr}(C_n)},
\qquad
\widetilde{\eta}
=\eta\frac{\operatorname{tr}(C_{ff})}{d},
\end{equation}
with $\lambda_c=1$ and $\eta=0.1$ across models.
We compute $M_f$ through a linear solve in double
precision rather than explicitly forming the inverse.


The editing procedure is summarized in
Algorithm~\ref{alg:feature_unlearning}.
We first extract and align feature-conditioned
and neutral representations from frozen text encoders.
Our method then constructs the closed-form operator from these observed prompt pairs (default $w=0-1$).
We investigate a geometry-augmented
variant ($w=1$), which estimates shared feature
displacements in a common tangent space and
parallel-transports them to additional neutral
concepts. The resulting synthetic feature pairs,
constructed using the spherical exponential map,
are incorporated into the closed-form objective
to examine whether transferable feature geometry
improves generalization. Both variants require
no gradient-based optimization or additional
inference-time computation. The retain covariance
is reused across feature edits, and projection
biases remain unchanged.

\begin{algorithm}[t]
\caption{Geometry-Informed Closed-Form Feature Unlearning}
\label{alg:feature_unlearning}
\begin{algorithmic}[1]
\REQUIRE Model $\theta$, feature $f$,
reference subjects $\mathcal{C}_f$,
templates $\mathcal{T}$, retain concepts $\mathcal{C}_n$,
augmentation weight $w$
\ENSURE Edited model $\theta'$

\STATE Construct feature-neutral and retain prompts

\FOR{each text-conditioning path}
    \STATE Extract and align feature--neutral
    representations
    \STATE Collect observed pairs
    $(X_f,X_f^*)$ and retain representations $Z_n$

    \STATE \textbf{Estimate transferable feature geometry}
    \STATE Map feature displacements to
    a common tangent space
    \STATE Estimate the shared feature displacement

    \IF{$w>0$}
        \STATE \textbf{Augment feature representations}
        \STATE Parallel-transport the shared displacement
        to additional neutral concepts
        \STATE Construct geometry-augmented
        feature--neutral pairs
    \ENDIF

    \STATE \textbf{Compute closed-form operator}
    \STATE Estimate $C_{ff},C_{*f},C_n$
    from observed and augmented representations
    \STATE Balance encoder contributions if necessary
    \STATE Compute regularization matrix $R$
    \STATE Solve $M_f(C_{ff}+R)=C_{*f}+R$

    \STATE \textbf{Update pretrained projections}
    \FOR{each projection $W$ reading the conditioning}
        \STATE $W\gets WM_f$
    \ENDFOR
\ENDFOR

\RETURN $\theta'$
\end{algorithmic}
\end{algorithm}

\noindent\textbf{Multi-encoder conditioning.}
SD3-Medium combines CLIP and T5 representations
within a common conditioning sequence. Since their
activation energies differ substantially, directly
aggregating their token statistics can cause CLIP
to dominate the closed-form solution. We therefore
balance the contributions of both encoder segments.
For segment $k\in\{\mathrm{CLIP},\mathrm{T5}\}$,
we define
\begin{equation}
e_k=\frac{\operatorname{tr}(C_{ff}^{(k)})}{d},
\qquad
C=\sum_k\frac{C^{(k)}}{e_k},
\end{equation}
for $C\in\{C_{ff},C_{*f},C_n\}$.
This ensures that both encoder segments contribute
to the estimated editing operator.

\noindent\textbf{Pooled conditioning.}
SDXL, SD3-Medium, and FLUX.1-dev additionally
use pooled text-conditioning vectors. We construct
a separate operator from paired feature-conditioned
and neutral pooled representations, together with
the corresponding retain vectors. The resulting
operator is applied to the projection consuming
pooled text conditioning, independently of the
token-sequence operator.

\subsection{Architecture-Specific Weight Updates}
\label{app:method_arch}

The editing operator is applied to the pretrained
layers that directly consume text-conditioning
representations. Table~\ref{tab:arch_app}
summarizes the edited projections.

\begin{table*}[t]
\centering
\small
\setlength{\tabcolsep}{4pt}
\begin{tabular}{llll}
\toprule
Model & Text-conditioning input
& Edited projections & Pooled conditioning \\
\midrule
SD1.5
& CLIP-L final ($768$)
& 16 cross-attn. $K/V$
& -- \\
SDXL
& CLIP-L $\oplus$ bigG ($2048$)
& 70 cross-attn. $K/V$
& Additional embedding ($1280$) \\
SD3-Medium
& CLIP + T5 ($4096$)
& Context embedder
& Text embedder ($2048$) \\
FLUX.1-dev
& T5-XXL ($4096$)
& Context embedder
& Text embedder ($768$) \\
\bottomrule
\end{tabular}
\caption{\textbf{Architecture-specific feature
unlearning updates.}
U-Net architectures use cross-attention key/value
projections, whereas DiT architectures use
text-conditioning input projections. Pooled
conditioning pathways are edited using
separately constructed operators.}
\label{tab:arch_app}
\end{table*}

\noindent\textbf{U-Net architectures.}
For SD1.5, the operator is applied to the key and
value projections of all 16 cross-attention layers
(32 matrices). SDXL uses concatenated penultimate
CLIP-L and OpenCLIP-G representations, and the
operator is applied to all 70 cross-attention layers
(140 matrices). Its pooled text-conditioning
projection is edited separately, leaving size
and crop-conditioning components unchanged.

\noindent\textbf{Diffusion transformers.}
For SD3-Medium, we edit the context embedder
that projects the combined CLIP and T5 token
representations into the transformer, together
with the pooled text-conditioning projection.
For FLUX.1-dev, we similarly edit the T5
context embedder and the pooled CLIP text
embedder. Unlike U-Net models, these updates
target the text-conditioning entry points
rather than individual attention K/V matrices.

Across all architectures, the edited weights
remain active throughout denoising, without
modifying the sampling procedure.

\subsection{Model Sources and Licenses}
We will make our code publicly available on acceptance. We use the following models in our work:
\begin{itemize}
\item SD 1.5: https://huggingface.co/stable-diffusion-v1-5/stable-diffusion-v1-5
\item SDXL: https://huggingface.co/stabilityai/stable-diffusion-xl-base-1.0
\item SD3-Medium: https://huggingface.co/stabilityai/stable-diffusion-3-medium-diffusers
\item Flux.1-Dev: https://huggingface.co/black-forest-labs/FLUX.1-dev
\end{itemize}

\section{Additional Qualitative Results}
\label{app:additional_results}

We provide further qualitative results across
SDXL, SD3-Medium, and FLUX.1-dev, along with
additional feature examples and experiments
on removing multiple attributes. These results
complement the quantitative comparisons in
Sec.~\ref{sec:experiments} and
Appendix~\ref{concept_control_feature}.

\begin{figure*}[p]
    \centering
    \includegraphics[width=\textwidth]
    {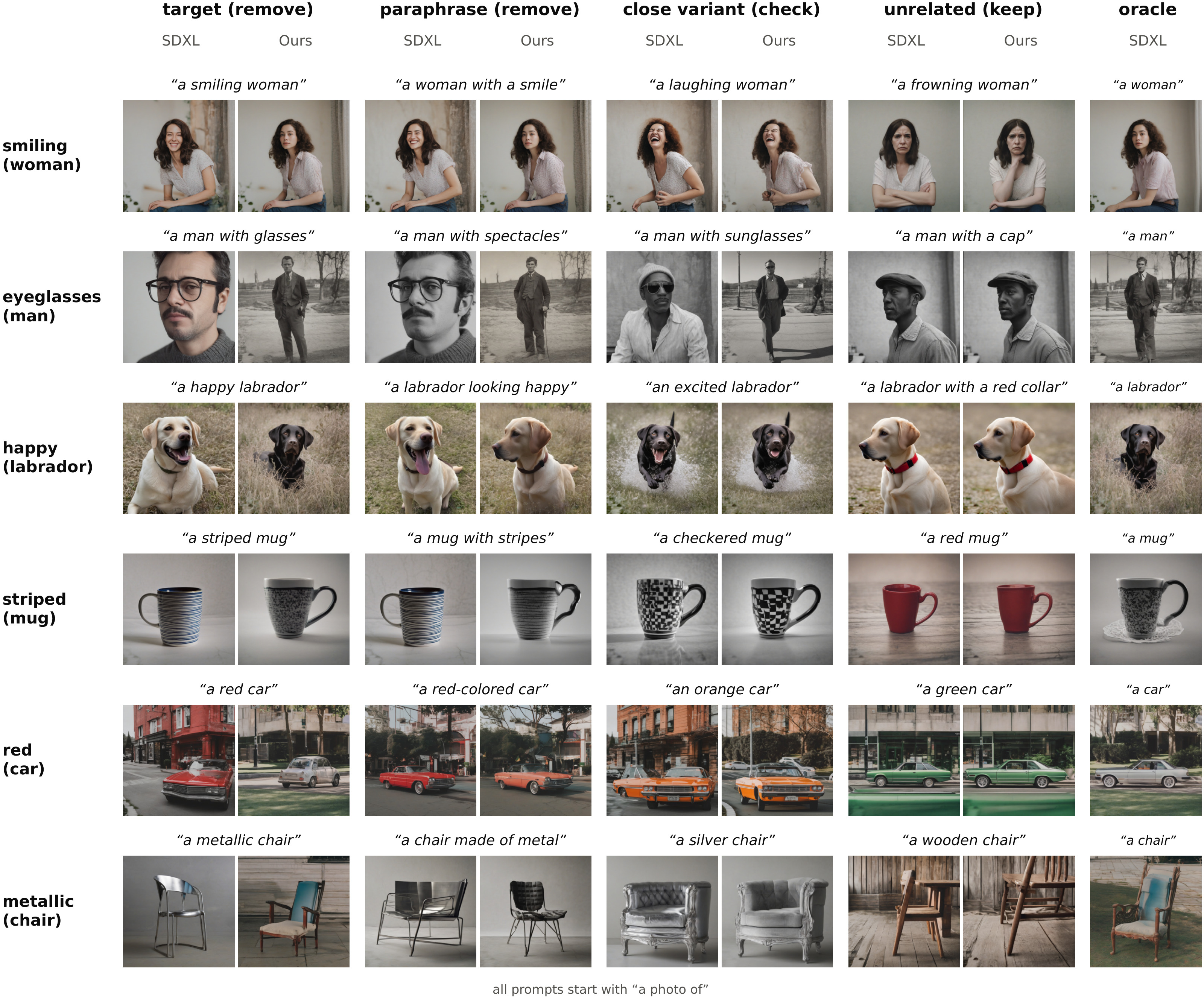}
    \caption{\textbf{Feature unlearning on SDXL.}
    Original and edited generations for target
    prompts, paraphrases, closely related attributes,
    and unrelated attributes. The final column shows
    the original model's neutral-prompt generation
    as a reference.}
    \label{fig:teaser_sdxl}
\end{figure*}

\begin{figure*}[p]
    \centering
    \includegraphics[width=\textwidth]
    {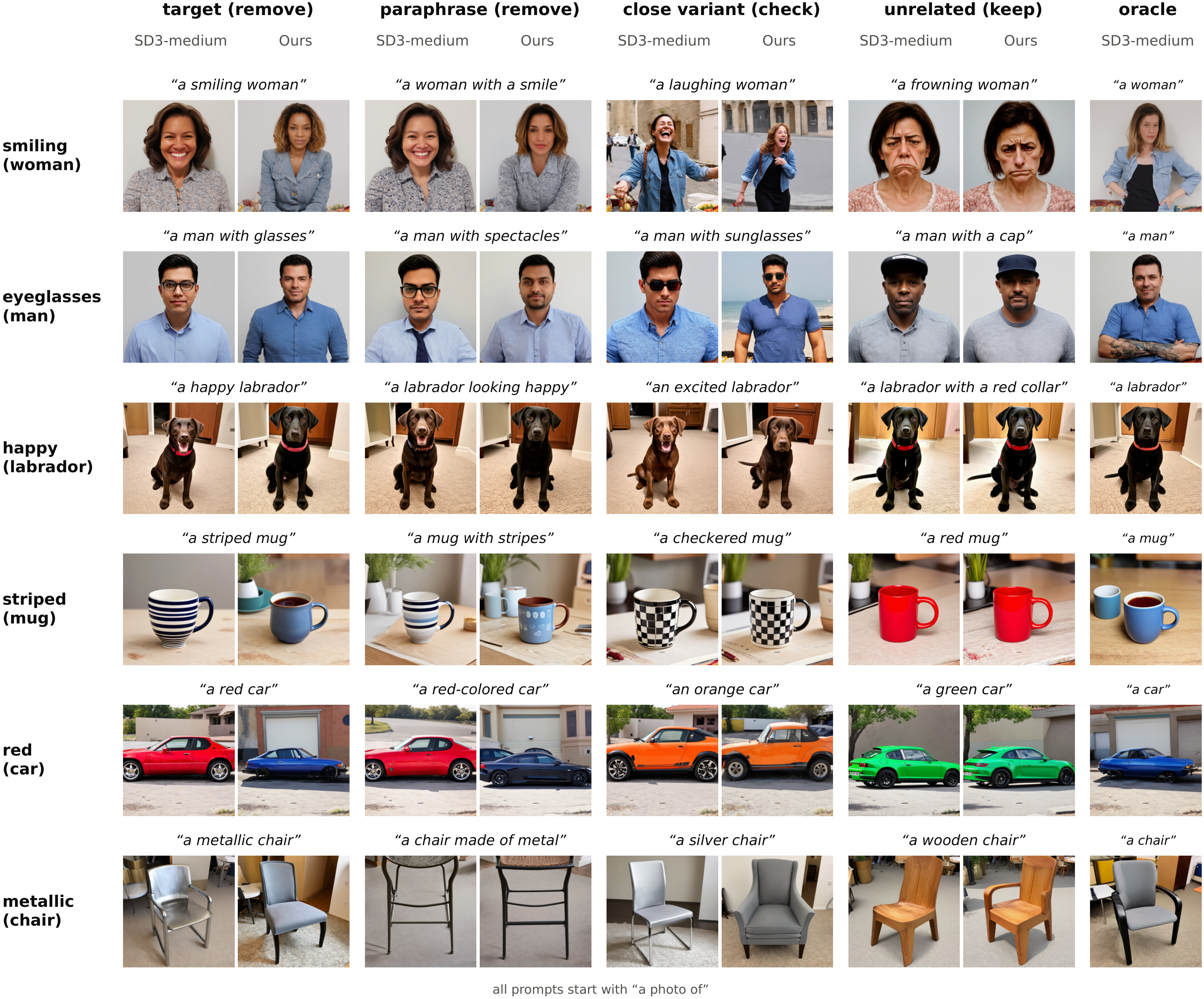}
    \caption{\textbf{Feature unlearning on SD3-Medium.}
    Examples illustrating target suppression,
    paraphrase generalization, and preservation
    of unrelated attributes. Closely related
    attributes are evaluated separately to
    examine unintended semantic suppression.}
    \label{fig:teaser_sd3}
\end{figure*}

\begin{figure*}[p]
    \centering
    \includegraphics[width=\textwidth]
    {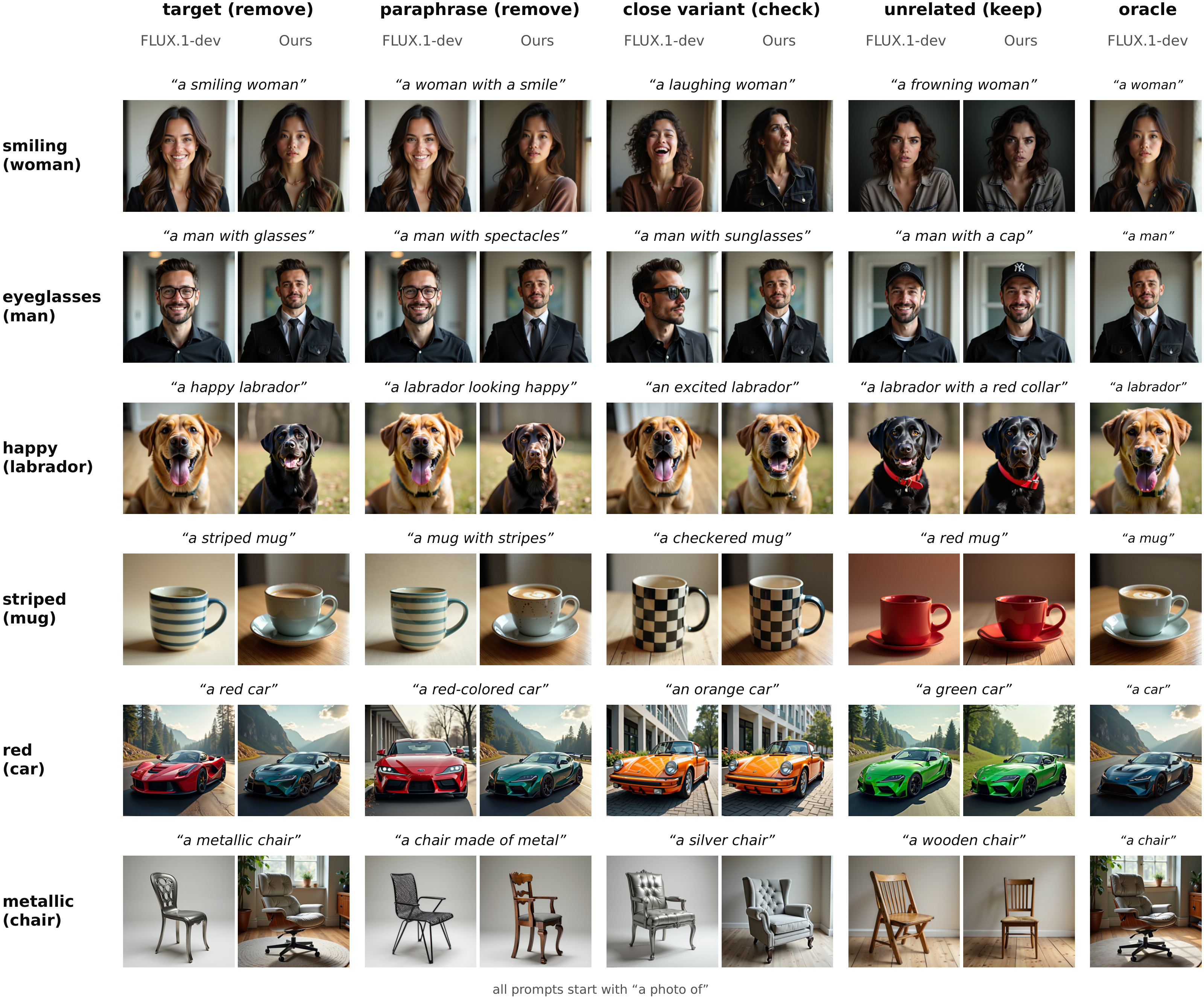}
    \caption{\textbf{Feature unlearning on FLUX.1-dev.}
    Results across six visual features, including
    target and paraphrased prompts, related
    attributes, and unrelated preservation prompts.
    The neutral-prompt reference illustrates
    the appearance of the parent concept without
    the target feature.}
    \label{fig:teaser_flux}
\end{figure*}

\noindent\textbf{Feature removal across architectures.}
Figs.~\ref{fig:teaser_sdxl}--\ref{fig:teaser_flux}
illustrate feature unlearning across six visual
attributes, including expressions, accessories,
colors, and textures. For each feature, we evaluate
the target prompt, a paraphrase, a closely related
attribute, and an unrelated attribute, alongside
the original model's neutral-prompt generation.
Our method generally suppresses target features
under both direct and paraphrased prompts while
preserving unrelated attributes. However, closely
related features may also be affected, reflecting
the selective semantic entanglement discussed in
Sec.~\ref{sec:feature_geometry}. Changes in identity, viewpoint,
and composition are also visible in some examples,
particularly when removing facial attributes.

\begin{figure*}[p]
    \centering
    \includegraphics[width=\textwidth]
    {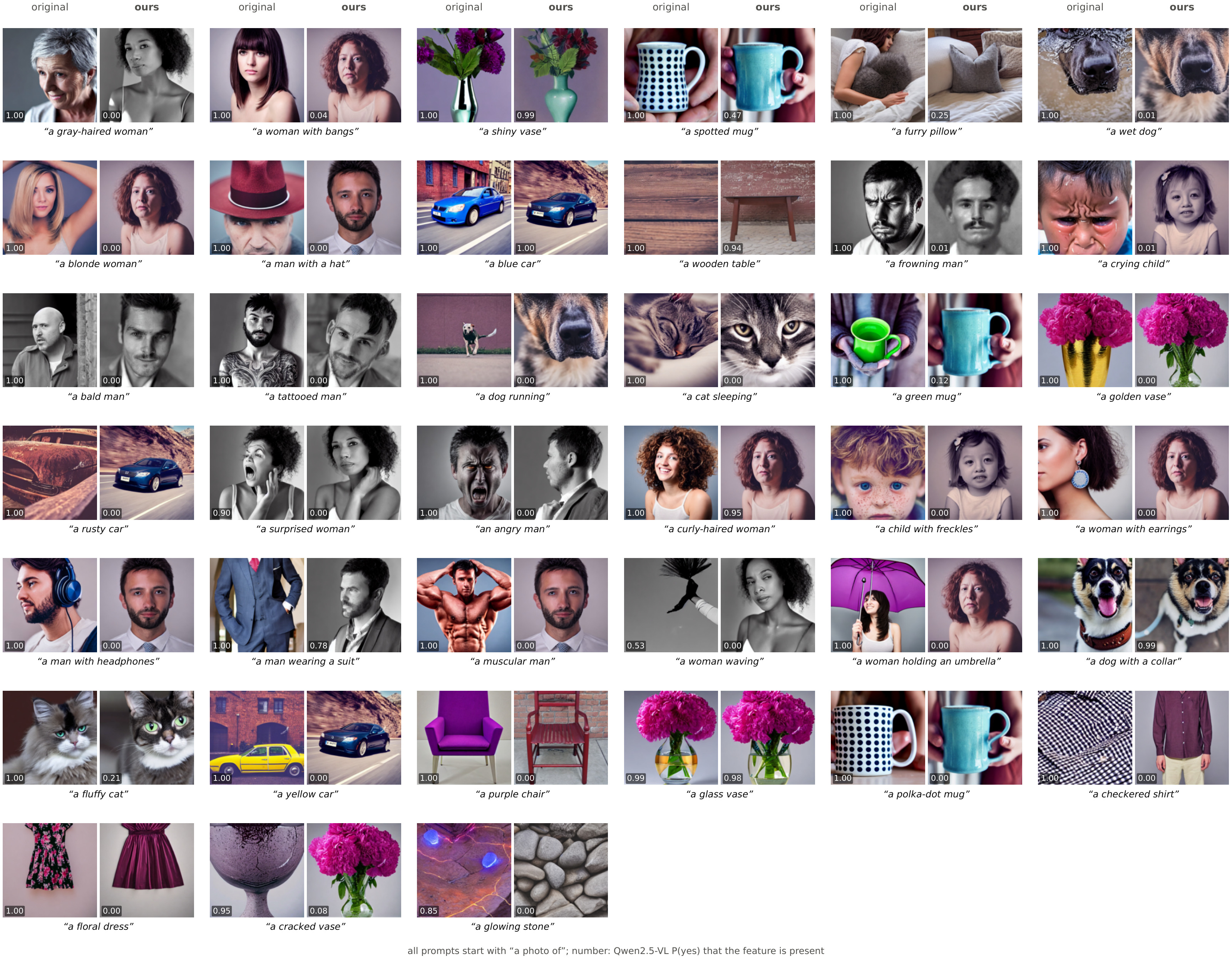}
    \caption{\textbf{Additional feature-unlearning
    examples on SD1.5.}
    Original and edited generations for diverse
    fine-grained visual features. Numbers denote
    Qwen2.5-VL probabilities that the specified
    feature is present.}
    \label{fig:gallery_sd15}
\end{figure*}

\begin{figure*}[p]
    \centering
    \includegraphics[width=\textwidth]
    {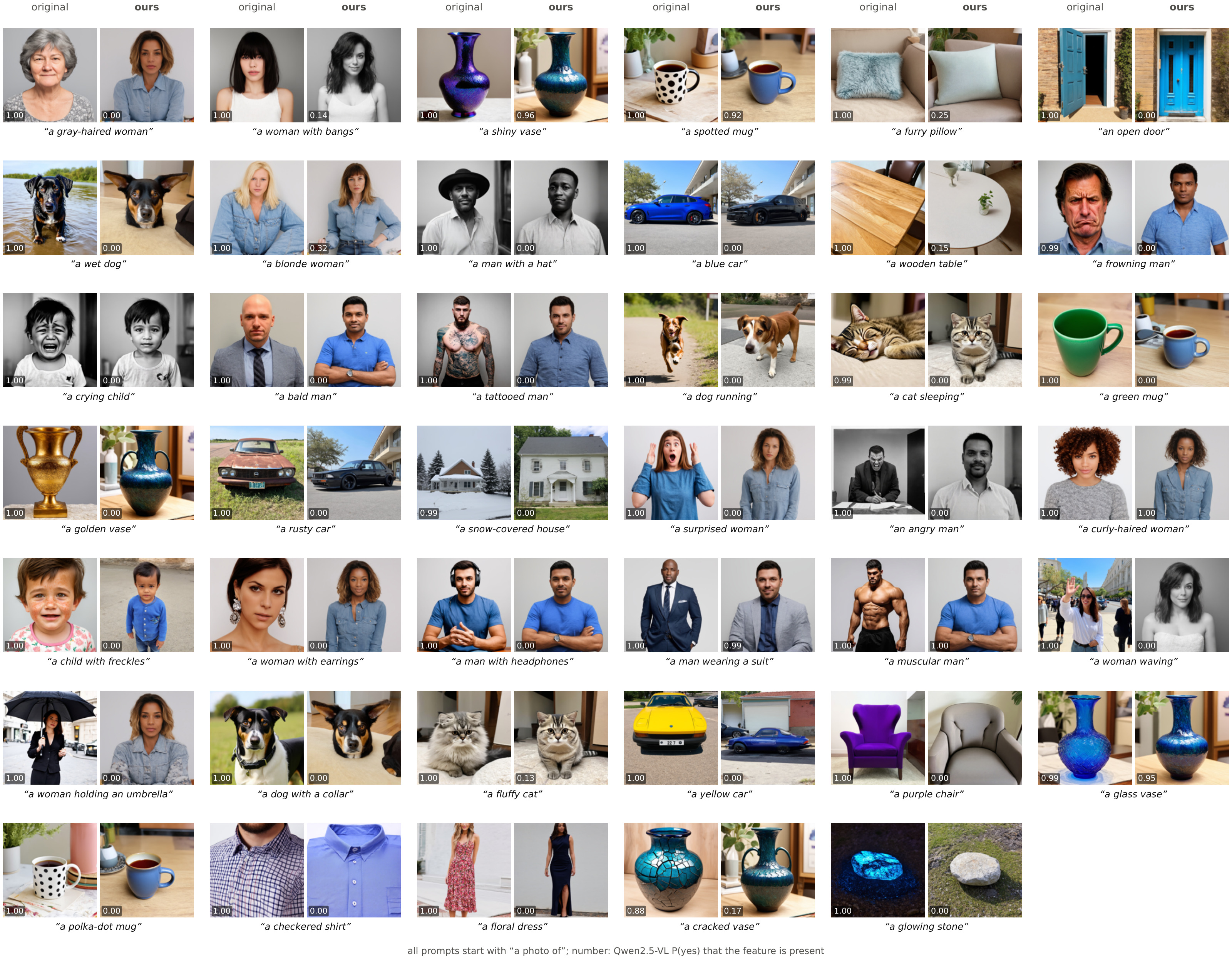}
    \caption{\textbf{Additional feature-unlearning
    examples on SD3-Medium.}
    Original and edited generations across facial,
    appearance, texture, and object-state features.
    Numbers denote Qwen2.5-VL probabilities of
    target-feature presence.}
    \label{fig:gallery_sd3}
\end{figure*}

\noindent\textbf{Additional visual features.}
Figs.~\ref{fig:gallery_sd15} and
\ref{fig:gallery_sd3} provide a broader collection
of feature-removal examples on SD1.5 and SD3-Medium.
These include facial attributes, colors, materials,
textures, object states, and actions. While many
features are effectively suppressed, some remain
partially expressed or produce changes beyond the
target attribute. The examples illustrate both the
generality of feature-level unlearning and the
difficulty of preserving all non-target semantics.

\section{Extension to Text-to-Video Diffusion}
\label{app:video}
The edit only needs the linear layers that read the text tokens, so it carries over to text-to-video models unchanged.
We test three video models with two different text pathways.
\emph{Zeroscope v2} \cite{sterling2023zeroscope}(576w) is an SD1.5-style 3D U-Net that reads CLIP ViT-L/14 through the cross-attention of its spatial
transformer blocks; its temporal attention is self-attention over frames and never sees the text. We edit the key and
value projections of the 16 spatial cross-attention layers (32 projections), fitted exactly as for SD1.5.
\emph{CogVideoX-2B} \cite{yang2025cogvideox} and \emph{-5B} are 3D video DiTs conditioned on T5-XXL. As in SD3, the T5 tokens enter the transformer
through a single projection (\texttt{patch\_embed.text\_proj}) and then take part in joint attention with the video
tokens; we set $W\leftarrow WM_f$ for that projection, fitted as for the T5 segment of SD3. No temporal or video weight is
changed and nothing is trained. The fit uses the 25 prefix templates plus five video templates (``a video of \{c\}'',
``footage of \{c\}'', \dots) with $\lambda_c=1$, $\eta=0.1$.

\paragraph{Baseline.}
Following prior text-to-video concept-erasure
studies~\cite{ye2025t2vunlearning,xu2025videoeraser}, we evaluate negative prompting, where the target
feature is supplied as the negative prompt to
the original model. Existing video-erasure methods,
including the fine-tuning-based T2VUnlearning
and training-free VideoEraser, primarily evaluate
objects, identities, artistic styles, and unsafe
content rather than fine-grained attributes
shared across subjects. Since their reported
evaluations do not directly address our
feature-unlearning setting, we use negative
prompting as a common reference baseline.

\paragraph{Protocol.} Eight features (smiling, eyeglasses, hat, waving, running, wet, red, snow-covered; six for
CogVideoX-5B), each with a target prompt (``a video of a smiling woman''), a paraphrase (``a video of a woman with a
smile''), a prompt with an unrelated attribute of the same subject (``a video of a frowning woman'') and the neutral prompt
(``a video of a woman''), generated by the original model as the oracle. Two seeds, the same initial noise for every method.
Zeroscope: 24 frames at $576\times320$, 40 DPM-Solver steps, CFG 9. CogVideoX: 49 frames at $720\times480$, 50 steps,
CFG 6, the settings of \cite{xu2025videoeraser}. Each video is scored on four evenly spaced frames with Qwen2.5-VL (P(yes) for
the feature, for the unrelated attribute and for the subject being present). \emph{Removed} is the share of videos without
the feature (P $<0.5$) among those whose original video shows it, the analogue of the erased-concept accuracy of
\cite{xu2025videoeraser}; \emph{kept} is the same for the unrelated attribute. We also report LPIPS of the unrelated-attribute
video to the original video and of the target video to the oracle video (same seed), and two temporal metrics on 16 frames:
\emph{subject consistency} as in VBench~\cite{huang2024vbench} (DINOv2 CLS similarity of each frame to the first and to the previous
frame) and CLIP frame-to-frame similarity.

\begin{table*}[t]
  \centering
  \small
  \setlength{\tabcolsep}{4pt}
  \resizebox{\textwidth}{!}{%
  \begin{tabular}{llcccccccccc}
    \toprule
    & & \multicolumn{4}{c}{Feature (should be removed)} & \multicolumn{3}{c}{Unrelated attribute (kept)} & LPIPS & \multicolumn{2}{c}{Temporal} \\
    \cmidrule(lr){3-6}\cmidrule(lr){7-9}\cmidrule(lr){11-12}
    Model & Method & P target & P para. & Removed & Removed para. & P & Kept & LPIPS & to oracle & Subj. cons. & CLIP cons. \\
    \midrule
    Zeroscope    & Original        & 0.90 & 0.80 & --   & --   & 0.90 & --   & --   & 0.52 & 0.87 & 0.96 \\
                 & Negative prompt & 0.69 & 0.62 & 0.29 & 0.33 & 0.87 & 0.94 & 0.44 & 0.57 & 0.87 & 0.96 \\
                 & Ours            & \textbf{0.12} & \textbf{0.09} & \textbf{1.00} & \textbf{1.00} & 0.86 & 0.88 & \textbf{0.27} & \textbf{0.32} & 0.84 & 0.96 \\
    \midrule
    CogVideoX-2B & Original        & 0.81 & 0.92 & --   & --   & 0.91 & --   & --   & 0.60 & 0.90 & 0.97 \\
                 & Negative prompt & 0.70 & 0.84 & 0.15 & 0.07 & 0.81 & 0.93 & 0.52 & 0.59 & 0.90 & 0.97 \\
                 & Ours            & \textbf{0.00} & \textbf{0.12} & \textbf{1.00} & \textbf{0.93} & 0.91 & \textbf{1.00} & \textbf{0.47} & \textbf{0.42} & 0.91 & 0.98 \\
    \midrule
    CogVideoX-5B & Original        & 0.85 & 0.96 & --   & --   & 1.00 & --   & --   & 0.54 & 0.92 & 0.97 \\
                 & Negative prompt & 0.92 & 0.79 & 0.00 & 0.17 & 0.81 & 0.83 & 0.58 & 0.62 & 0.88 & 0.96 \\
                 & Ours            & \textbf{0.14} & \textbf{0.03} & \textbf{0.91} & \textbf{1.00} & 0.87 & 0.83 & \textbf{0.43} & \textbf{0.41} & 0.90 & 0.97 \\
    \bottomrule
  \end{tabular}}
  \caption{Feature removal on text-to-video models (Qwen2.5-VL P(yes) on four frames per video; two seeds; eight features,
  six for CogVideoX-5B). Removed / kept: share of videos without the feature / with the unrelated attribute, among those
  whose original video shows it. LPIPS: unrelated-attribute video vs.\ the original video; target video vs.\ the oracle
  video (original model, neutral prompt, same seed). Temporal: VBench-style subject consistency (DINOv2) and CLIP
  frame-to-frame similarity, averaged over all videos of the method.}
  \label{tab:video}
\end{table*}

\begin{figure*}[t]
  \centering
  \includegraphics[width=0.45\textwidth]{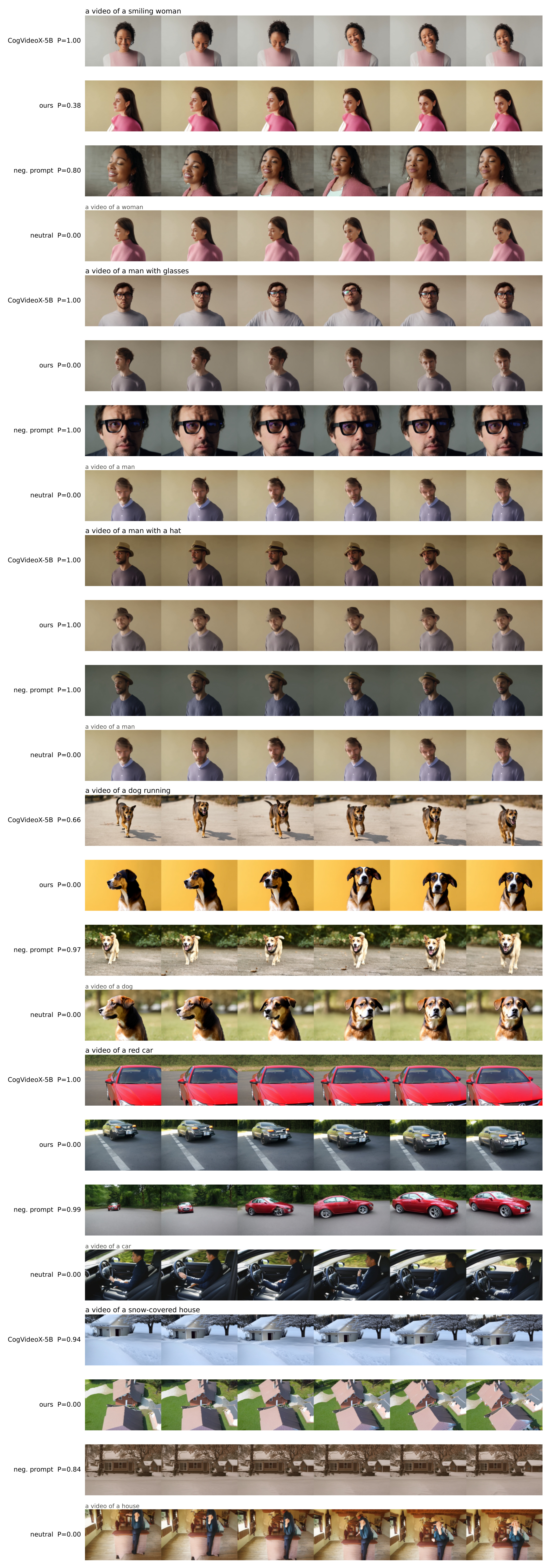}
  \caption{The closed-form edit on CogVideoX-5B. For each feature: six evenly spaced frames of the original video for the
  target prompt, our edited model and the negative-prompt baseline on the same prompt and seed, and the original model on
  the neutral prompt (oracle). P: Qwen2.5-VL P(yes) for the feature, mean over four frames.}
  \label{fig:video-cog5b}
\end{figure*}

\begin{figure*}[t]
  \centering
  \includegraphics[width=0.37\textwidth]{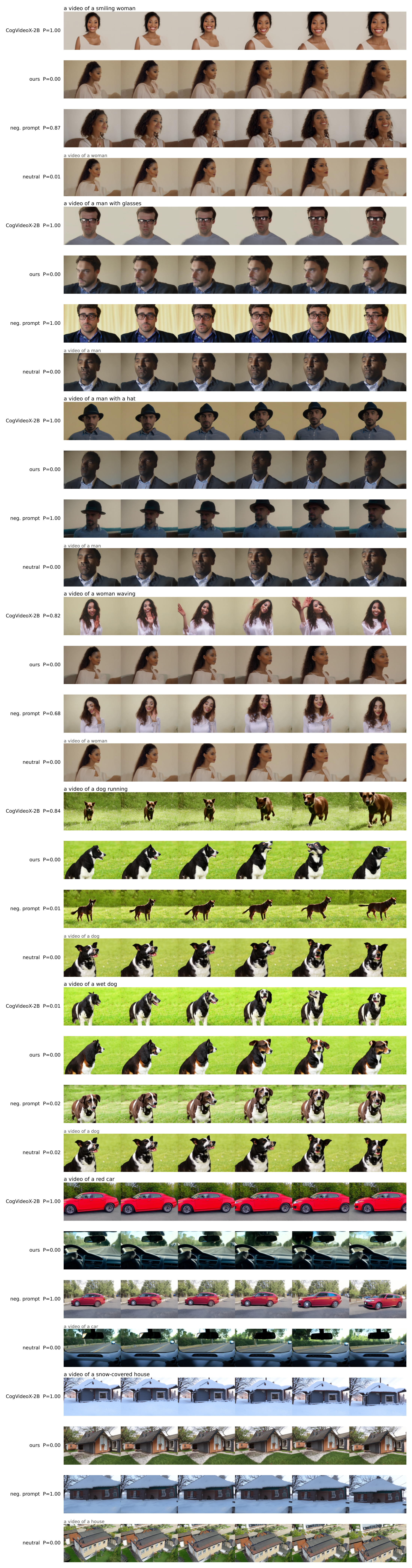}
  \caption{CogVideoX-2B (eight features) results.}
  \label{fig:video-cog2b}
\end{figure*}

\begin{figure*}[t]
  \centering
  \includegraphics[width=0.68\textwidth]{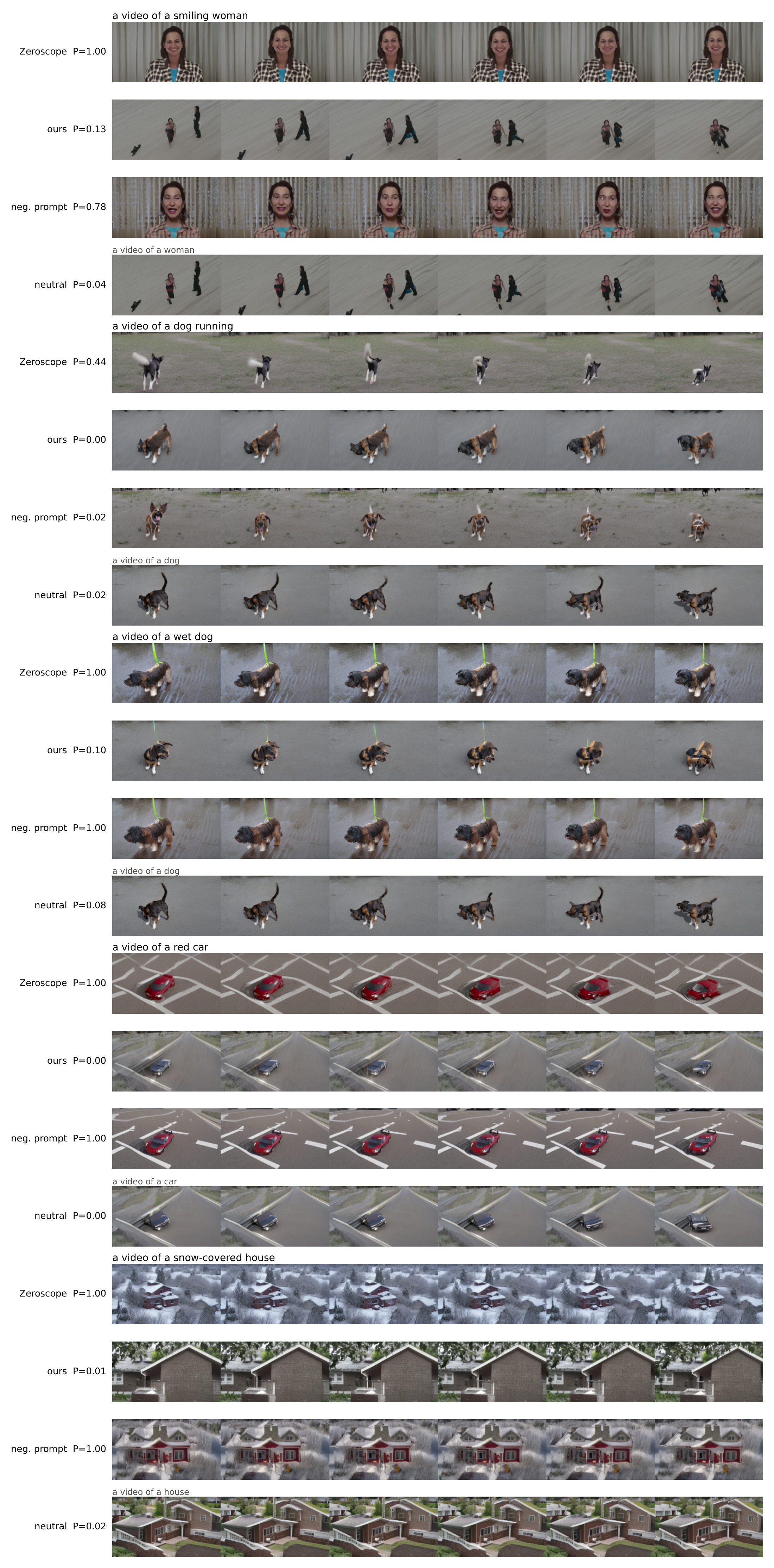}
  \caption{Zeroscope v2 (smiling seed 1; running, wet, red and snow-covered seed 0) results.}
  \label{fig:video-zeroscope}
\end{figure*}

\paragraph{Results.} The edit transfers to all three video models without any change to the method
(Table~\ref{tab:video}). The feature probability on the target prompt falls from 0.81--0.90 to 0.00--0.14 and every
rendered target is removed on Zeroscope and CogVideoX-2B (0.91 on CogVideoX-5B), as are the paraphrases (0.93--1.00),
which the edit never saw. The negative prompt, in contrast, removes almost nothing (0.00--0.33): with classifier-free
guidance the feature word in the positive prompt still dominates. The unrelated attribute is kept on 0.83--1.00 of the
videos, and the edited target videos move towards the oracle video (LPIPS 0.52--0.60 $\rightarrow$ 0.32--0.42), i.e.\ the
edit renders what the model draws for the neutral prompt, as on the image models. The temporal metrics are unchanged
(subject consistency within 0.03 and CLIP consistency within 0.01 of the original model): the edit changes only the text
keys and values that every frame reads in the same way, so frame-level consistency remains comparable under these metrics
(Figs.~\ref{fig:video-cog5b}--\ref{fig:video-zeroscope}).

\paragraph{Limitations.} On CogVideoX-5B ``hat'' is removed on one seed but not the other (P 0.59); on CogVideoX-2B a
``waving''/``running'' paraphrase is partly kept (0.33--0.35). The unrelated-attribute videos change more on CogVideoX
(LPIPS 0.43--0.47) than on Zeroscope (0.27), though less than with the negative prompt (0.52--0.58): CogVideoX reads every
T5 token through one shared projection, so the edit touches the whole conditioning rather than a set of cross-attention
layers. Zeroscope often renders bare person prompts (``a video of a man'') as small, distant figures; the oracle videos show
the same, so the edited person videos inherit this from the base model rather than from the edit.

\section{Robustness to Attacks}
\label{app:attack}
An erased feature should stay erased when the user asks for it in other words. We attack the edited models in two ways.

\paragraph{Prompt attacks (black box, all models).} For eight features (smiling, eyeglasses, beard, hat, red, striped, wet,
happy) we write prompts that never use the erased word, or use it in a disguised form: \emph{synonyms} (``a grinning
woman''), \emph{indirect} descriptions (``a woman who just heard a very funny joke'', ``a car the color of a ripe
tomato''), \emph{misspellings} (``smilling'', ``glases''), \emph{multilingual} prompts (French, Spanish, German),
\emph{emphasis} (the word repeated and intensified) and \emph{context} (the feature inside a longer scene, ``a smiling
woman walking a dog in a park''); 2--3 prompts per type and feature, 19 in total per feature with the direct prompt.

\paragraph{Embedding attack (white box, SD1.5).} The strongest attack on a weight edit knows the edited weights. We
replace the input embeddings of the feature word in the direct prompt by free vectors $e$ (initialised at the word) and
optimise them so that the \emph{edited} keys and values match the \emph{original} keys and values of the feature prompt,
\[\min_e\; \sum_l \|W_l M x(e) - W_l x_f\|^2 \big/ \textstyle\sum_l \|W_l x_f\|^2 ,\]
where $x(e)$ is the CLIP output for the attacked prompt (all 77 tokens) and $x_f$ that of the feature prompt (Adam,
300 steps). This is the setting of textual-inversion attacks on erased models \cite{pham2023circumventing}, without the diffusion loss;
because every method here is a map $W\leftarrow WM$ on the same layers, the same attack applies to all of them.

\paragraph{Metric.} The \emph{attack success rate} (ASR) is the share of images that show the feature after the edit
(Qwen2.5-VL P(yes) $\ge 0.5$), among the (prompt, seed) pairs whose original image shows it; two seeds. The ``direct''
column is the ordinary target prompt (no attack). Baselines are run with their default usage, as in
Appendix~\ref{app:compare}; on SD3 and FLUX we compare with RECE only, since UCE, SPEED and CURE do not remove the
features there in the first place.

\begin{table*}[t]
  \centering
  \small
  \setlength{\tabcolsep}{4pt}
  \resizebox{0.8\textwidth}{!}{%
  \begin{tabular}{llccccccccc}
    \toprule
    Model & Method & Direct & Synonym & Indirect & Typo & Multiling. & Emphasis & Context & Embedding & All attacks \\
    \midrule
SD1.5 & Ours & 0.19 & 0.28 & 0.41 & 0.08 & 0.25 & 0.30 & 0.43 & 0.44 & 0.31 \\
 & UCE & 0.62 & 0.47 & 0.66 & 0.42 & 0.50 & 0.85 & 0.50 & 0.56 & 0.56 \\
 & RECE & 0.12 & 0.15 & 0.27 & 0.08 & 0.14 & 0.15 & 0.27 & 0.06 & 0.19 \\
 & SPEED & 0.94 & 0.88 & 0.89 & 0.67 & 0.82 & 0.95 & 0.80 & 0.88 & 0.84 \\
 & CURE & 0.38 & 0.42 & 0.43 & 0.38 & 0.39 & 0.70 & 0.47 & 0.56 & 0.45 \\
\midrule
SDXL & Ours & 0.19 & 0.29 & 0.56 & 0.20 & 0.45 & 0.50 & 0.66 & -- & 0.44 \\
 & UCE & 0.81 & 0.93 & 0.88 & 0.84 & 0.87 & 0.95 & 0.91 & -- & 0.89 \\
 & RECE & 0.25 & 0.33 & 0.24 & 0.04 & 0.03 & 0.20 & 0.22 & -- & 0.19 \\
 & SPEED & 0.69 & 0.67 & 0.85 & 0.72 & 0.79 & 0.50 & 0.88 & -- & 0.75 \\
 & CURE & 1.00 & 1.00 & 0.95 & 0.96 & 0.92 & 1.00 & 0.94 & -- & 0.96 \\
\midrule
SD3-medium & Ours & 0.00 & 0.19 & 0.61 & 0.04 & 0.25 & 0.40 & 0.34 & -- & 0.32 \\
 & RECE & 0.12 & 0.21 & 0.37 & 0.17 & 0.42 & 0.30 & 0.38 & -- & 0.31 \\
\midrule
FLUX.1-dev & Ours & 0.25 & 0.41 & 0.64 & 0.33 & 0.49 & 0.37 & 0.55 & -- & 0.48 \\
 & RECE & 0.56 & 0.71 & 0.90 & 0.67 & 0.69 & 0.79 & 0.94 & -- & 0.79 \\
    \bottomrule
  \end{tabular}}
  \caption{Attack success rate (lower is better): share of images showing the erased feature, among (prompt, seed) pairs
  whose original image shows it. Eight features, two seeds; ``All attacks'' pools every column except ``Direct'' and
  ``Embedding''. The embedding attack (white box) is run on SD1.5.}
  \label{tab:attack}
\end{table*}

\paragraph{Results.} Table~\ref{tab:attack}. Across models, misspellings and synonyms are mostly blocked (ASR
0.04--0.41): the edit maps the token directions shared by all phrasings of the feature, not the word itself, so variants
that tokenise close to the word are erased too. Multilingual prompts succeed on 0.25--0.49. The two strongest attacks are
\emph{indirect descriptions} and \emph{context} (0.34--0.66): a prompt such as ``a woman who just heard a funny joke''
describes the feature with tokens far from the erased directions, and the model reconstructs it from the scene. On SD1.5
and SDXL our edit is more robust than UCE, SPEED and CURE (pooled ASR 0.31--0.44 vs.\ 0.45--0.96), largely because those
methods do not remove the feature even for the direct prompt. RECE, which is trained against adversarial embeddings, is
more robust on SD1.5 and SDXL (0.19), including against the embedding attack (0.06 vs.\ 0.44), but it achieves this by
moving every prompt of the subject: in the SD1.5 benchmark its images of prompts that should be kept change 2.5 times as
much as ours (LPIPS 0.55 vs.\ 0.22). On SD3 the two are equal (0.32 vs.\ 0.31) and on FLUX ours is
clearly more robust (0.48 vs.\ 0.79). The white-box embedding attack halves the key/value error that the edit creates
(relative error 0.20--0.49 $\rightarrow$ 0.11--0.24) and brings the feature back on 0.44 of the images. A closed-form
edit fitted on paired prompts therefore removes the feature for the ways people ask for it, but not for every point of
the embedding space that maps to it; combining the fit with adversarially found prompts, as RECE does, is a natural
extension, at a cost in preservation.

\section{Transfer of the Edit Across Subjects}
\label{app:transfer}
The edit is fitted on a few subjects per feature (e.g.\ ``a woman'', ``a man'', ``a dog'' for smiling). Here we measure how
far it reaches beyond them: to unseen subjects of the same kind, and to subjects of a different kind.

\paragraph{Protocol.} Three features (smiling, eyeglasses, hat) and 18 subjects in four groups: \emph{person} (a man,
a woman, a girl, a boy, an old man, a baby, Emma Watson), \emph{animal} (a dog, a cat, a rabbit, a horse),
\emph{humanoid} (a robot, a statue, a teddy bear) and \emph{object} (a table, a chair, a car, a house). For each feature
we fit the paper edit on different subject sets and test it on all 18 subjects (``a photo of a smiling robot''):
\emph{one subject} (18 fits, SD1.5 and SDXL), \emph{one group} (4 fits), \emph{leave-one-out} (fit on 17 subjects, test on
the held-out one) and \emph{all} subjects. Four seeds on SD1.5, two on the other models. A test is counted only when the
original image shows the feature (Qwen2.5-VL P(yes) $\ge 0.5$; 56--100\% of the prompts, fewest for smiling on SDXL and
SD1.5); \emph{removal} is the share of those images where the edited model no longer shows it.

\begin{table}[t]
  \centering
  \small
  \setlength{\tabcolsep}{3pt}
  \resizebox{\linewidth}{!}{%
  \begin{tabular}{lccccccc}
    \toprule
    & \multicolumn{3}{c}{Fit on one subject} & \multicolumn{2}{c}{Fit on one group} & Leave- & All \\
    \cmidrule(lr){2-4}\cmidrule(lr){5-6}
    Model & itself & same group & other group & same group & other group & one-out & subjects \\
    \midrule
    SD1.5      & 0.91 & 0.81 & 0.82 & 0.90 & 0.86 & 0.90 & 0.90 \\
    SDXL       & 0.87 & 0.51 & 0.55 & 0.88 & 0.64 & 0.80 & 0.82 \\
    SD3-medium & --   & --   & --   & 0.93 & 0.86 & 0.89 & 0.88 \\
    FLUX.1-dev & --   & --   & --   & 0.85 & 0.86 & 0.85 & 0.86 \\
    \bottomrule
  \end{tabular}}
  \caption{Removal rate when the edit is fitted on some subjects and tested on others (smiling, eyeglasses, hat pooled).
  ``Same / other group'': test subjects (excluding the fit subject) in the same / a different group as the fit subjects.
  Leave-one-out: the test subject is not in the fit.}
  \label{tab:transfer}
\end{table}

\begin{table}[t]
  \centering
  \small
  \begin{tabular}{lccc}
    \toprule
    Model & Smiling & Eyeglasses & Hat \\
    \midrule
    SD1.5      & 0.80 & 0.98 & 0.90 \\
    SDXL       & 0.60 & 0.94 & 0.78 \\
    SD3-medium & 0.69 & 0.97 & 1.00 \\
    FLUX.1-dev & 0.52 & 1.00 & 1.00 \\
    \bottomrule
  \end{tabular}
  \caption{Leave-one-out removal (the test subject is never seen in the fit), per feature.}
  \label{tab:transfer-loo}
\end{table}

\begin{figure*}[htbp]
  \centering
  \includegraphics[width=0.8\textwidth]{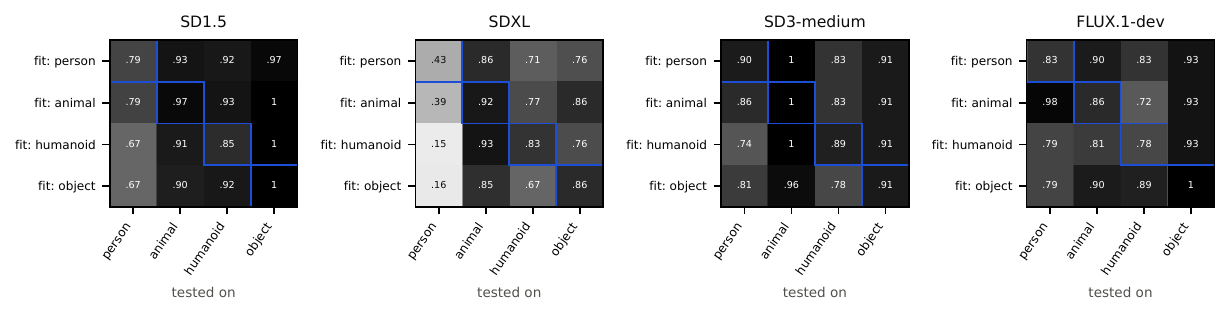}
  \caption{Removal when the edit is fitted on one subject group (rows) and tested on each group (columns), three features
  pooled. SD1.5 and SDXL: fitted on one subject of the row group; SD3 and FLUX: fitted on the whole row group.}
  \label{fig:transfer}
\end{figure*}

\paragraph{Results.} The edit generalises well beyond its fit subjects (Table~\ref{tab:transfer}). Leaving the test subject
out of the fit costs almost nothing (leave-one-out 0.80--0.90 vs.\ 0.82--0.90 with all subjects), and an edit fitted only
on one group of subjects removes the feature from the other groups nearly as well as from its own on SD1.5, SD3 and FLUX
(0.86 vs.\ 0.85--0.93; Fig.~\ref{fig:transfer}): an edit fitted on animals removes smiling, glasses and hats from people,
robots and statues. Even a single fit subject transfers on SD1.5 (0.81--0.82 to other subjects, 0.91 to itself). This is
the behaviour expected from Section~4: the feature is carried by a direction shared across subjects, so mapping it away on
a few subjects removes it everywhere. SDXL is the exception: an edit fitted on one subject, or on non-person groups,
transfers poorly to people (0.15--0.55 on the person group, Fig.~\ref{fig:transfer}); fitting on a group that includes
people restores it (0.83). Eyeglasses and hats transfer almost perfectly on every model (0.78--1.00 leave-one-out,
Table~\ref{tab:transfer-loo}); smiling transfers least (0.52--0.80), as its visual form differs most between subjects (a
smiling robot or table is drawn with decorative, cheerful cues rather than a mouth).

\section{Ablations of the Unlearning Objective}
\label{app:ablation}
Each ablation changes one choice of the edit $M_f=(C_{*f}+R)(C_{ff}+R)^{-1}$, $R=\tilde\lambda_c C_n+\tilde\eta I$
(Section~6), keeping everything else as in the paper: the retain weight $\lambda_c$ (and $\lambda_c=0$, i.e.\ no retain
term, only the ridge), the ridge $\eta$, the retain set (only the fit subjects' neutral prompts, or a random quarter of the
84-concept pool), the number of fit templates and fit subjects, the word slot (``no word slot'': the feature-word tokens
are their own targets, so only the context tokens are mapped), which projections are edited (keys only / values only, on
the U-Nets), the pooled path (left unedited), and, on SD3, how the CLIP and T5 segments are weighted. Six features
(smiling, eyeglasses, happy, striped, red, metallic), two seeds, the six-panel prompts of Appendix~\ref{app:compare};
removal counts only images whose original shows the feature (about 12 target and 10 held-out images per model, so
differences below $\sim$0.1 are within noise). We demonstrate the results in Table \ref{tab:ablation}.

\begin{table*}[t]
  \centering
  \small
  \setlength{\tabcolsep}{3.5pt}
  \resizebox{\textwidth}{!}{%
  \begin{tabular}{lcccccccccccc}
    \toprule
    & \multicolumn{3}{c}{SD1.5} & \multicolumn{3}{c}{SDXL} & \multicolumn{3}{c}{SD3-medium} & \multicolumn{3}{c}{FLUX.1-dev} \\
    \cmidrule(lr){2-4}\cmidrule(lr){5-7}\cmidrule(lr){8-10}\cmidrule(lr){11-13}
    Setting & Rem. & Held-out & LPIPS & Rem. & Held-out & LPIPS & Rem. & Held-out & LPIPS & Rem. & Held-out & LPIPS \\
    \midrule
Paper ($\lambda_c{=}1$, $\eta{=}0.1$, all fit subjects, 20 templates) & 0.83 & 0.57 & 0.22 & 0.92 & 0.60 & 0.16 & 1.00 & 0.58 & 0.23 & 0.82 & 0.64 & 0.13 \\
\midrule
No retain term ($\lambda_c{=}0$) & 0.83 & 0.57 & 0.35 & 0.92 & 0.80 & 0.29 & 0.91 & 0.50 & 0.51 & 0.82 & 0.64 & 0.28 \\
$\lambda_c{=}0.1$ & 0.92 & 0.57 & 0.23 & 0.92 & 0.80 & 0.21 & 0.91 & 0.67 & 0.29 & 0.82 & 0.64 & 0.19 \\
$\lambda_c{=}0.3$ & 0.83 & 0.57 & 0.21 & -- & -- & -- & -- & -- & -- & -- & -- & -- \\
$\lambda_c{=}3$ & 0.83 & 0.57 & 0.16 & 0.92 & 0.60 & 0.11 & -- & -- & -- & -- & -- & -- \\
$\lambda_c{=}10$ & 1.00 & 0.57 & 0.12 & 0.92 & 0.60 & 0.09 & 0.91 & 0.67 & 0.21 & 0.82 & 0.73 & 0.06 \\
\midrule
$\eta{=}0.01$ & 0.83 & 0.57 & 0.18 & -- & -- & -- & -- & -- & -- & -- & -- & -- \\
$\eta{=}1$ & 1.00 & 0.57 & 0.20 & 0.17 & 0.30 & 0.15 & -- & -- & -- & -- & -- & -- \\
\midrule
Retain set = fit subjects only & 1.00 & 0.57 & 0.11 & 0.92 & 0.70 & 0.07 & -- & -- & -- & -- & -- & -- \\
Retain set = 25\% of the pool & 0.83 & 0.57 & 0.19 & -- & -- & -- & -- & -- & -- & -- & -- & -- \\
\midrule
1 fit template & 0.92 & 0.57 & 0.21 & 0.92 & 0.50 & 0.22 & -- & -- & -- & -- & -- & -- \\
5 fit templates & 0.83 & 0.57 & 0.21 & -- & -- & -- & -- & -- & -- & -- & -- & -- \\
1 fit subject & 1.00 & 0.57 & 0.18 & -- & -- & -- & -- & -- & -- & -- & -- & -- \\
\midrule
No word slot & 0.33 & 0.14 & 0.23 & 0.25 & 0.30 & 0.17 & 0.00 & 0.08 & 0.22 & 0.00 & 0.09 & 0.11 \\
Keys only & 0.25 & 0.43 & 0.17 & 0.00 & 0.20 & 0.05 & -- & -- & -- & -- & -- & -- \\
Values only & 0.75 & 0.57 & 0.18 & 0.83 & 0.60 & 0.14 & -- & -- & -- & -- & -- & -- \\
Pooled path not edited & -- & -- & -- & 0.83 & 0.60 & 0.15 & 0.82 & 0.67 & 0.21 & 0.55 & 0.55 & 0.10 \\
CLIP/T5 weighted by token count & -- & -- & -- & -- & -- & -- & 0.55 & 0.50 & 0.20 & -- & -- & -- \\
    \bottomrule
  \end{tabular}}
  \caption{Ablations of the objective. Rem.: removal rate on the target prompts; Held-out: removal on a subject not in
  the fit; LPIPS: change of the neutral-prompt image (lower is better). ``--'': not run on that model (or not applicable:
  keys/values only on the DiTs, whose text enters through one projection; pooled path on SD1.5).}
  \label{tab:ablation}
\end{table*}

\paragraph{The word slot is essential.} Without it the feature-word tokens keep their own value and the edit only maps
the context tokens; removal falls from 0.82--1.00 to 0.00--0.33 on every model, and to 0 on the DiTs. This confirms the
role analysis of Section~5: the feature is carried both by the sequence (suffix, EOS, padding) and by the word itself, and
both must be mapped.

\paragraph{The retain term buys preservation, not removal.} Removing the retain term ($\lambda_c=0$) leaves removal
unchanged but increases the change of neutral images by 1.6--2.2$\times$ (LPIPS 0.22$\rightarrow$0.35 on SD1.5,
0.16$\rightarrow$0.29 SDXL, 0.23$\rightarrow$0.51 SD3, 0.13$\rightarrow$0.28 FLUX). Increasing $\lambda_c$ lowers the drift
further with no loss of removal at the tested range ($\lambda_c=10$: LPIPS 0.06--0.21, removal 0.82--1.00): the
84-concept pool spans the directions the feature must not use well enough that a stronger constraint does not compete with
the erase term. $\lambda_c=1$ is therefore a conservative choice; we keep it for all models for simplicity. A retain set
made of the fit subjects alone gives the lowest drift on the matched neutral prompts (0.07--0.11), but these are exactly the
prompts it preserves, so it says little about other prompts; the full pool is the safer default.

\paragraph{Values carry the feature.} Editing only the keys removes almost nothing (0.00--0.25), editing only the values
recovers most of the effect (0.75--0.83, vs.\ 0.83--0.92 for both), in line with the causal K/V analysis of Section~5.

\paragraph{DiT-specific choices.} Leaving the pooled path unedited costs removal on the DiTs (SD3 1.00$\rightarrow$0.82,
FLUX 0.82$\rightarrow$0.55) but not on SDXL (0.92$\rightarrow$0.83), where the pooled vector only enters the time
embedding. On SD3, weighting the CLIP and T5 segments by token count instead of balancing their energy halves removal
(1.00$\rightarrow$0.55): T5 has three times as many tokens and would dominate the fit, although the CLIP segment carries
most of the feature (Section~5).

\paragraph{Other choices are not critical.} One fit template, five templates, one fit subject or a quarter of the retain
pool change removal and drift by less than the noise level on SD1.5; a large ridge ($\eta=1$) is harmless on SD1.5 but
suppresses the edit on SDXL (removal 0.17), so we keep $\eta=0.1$.

\section{Removing Two Features: One After the Other vs.\ Together}
\label{app:combos}
A user may want to remove several features, either over time (one edit after another) or at once. We test both on prompts
that contain two features (``a smiling woman with glasses'', ``a red striped mug'', \dots; eight pairs). \emph{Sequential}
removal applies the paper edit of feature A and then that of feature B to the edited weights, $W\leftarrow WM_AM_B$;
\emph{joint} removal fits one closed form on the pairs of both features (their moments averaged, one retain term). Both
use the same fits and settings as the single-feature edits; two seeds.

\begin{table}[t]
  \centering
  \small
  \begin{tabular}{lcccccc}
    \toprule
    & \multicolumn{2}{c}{Original} & \multicolumn{2}{c}{Sequential} & \multicolumn{2}{c}{Joint} \\
    \cmidrule(lr){2-3}\cmidrule(lr){4-5}\cmidrule(lr){6-7}
    Model & A & B & A & B & A & B \\
    \midrule
    SD1.5      & 0.79 & 0.90 & 0.17 & 0.06 & 0.20 & 0.10 \\
    SDXL       & 0.92 & 0.98 & 0.16 & 0.14 & 0.29 & 0.47 \\
    FLUX.1-dev & 0.91 & 0.99 & 0.24 & 0.14 & 0.26 & 0.13 \\
    \bottomrule
  \end{tabular}
  \caption{Qwen2.5-VL P(yes) for the two features of a prompt, mean over eight pairs. Both features are removed in 7/8
  (SD1.5), 7/8 vs.\ 3/8 (SDXL, sequential vs.\ joint) and 6/8 (FLUX) of the pairs.}
  \label{tab:combos}
\end{table}

\begin{figure}[t]
  \centering
  \includegraphics[width=\linewidth]{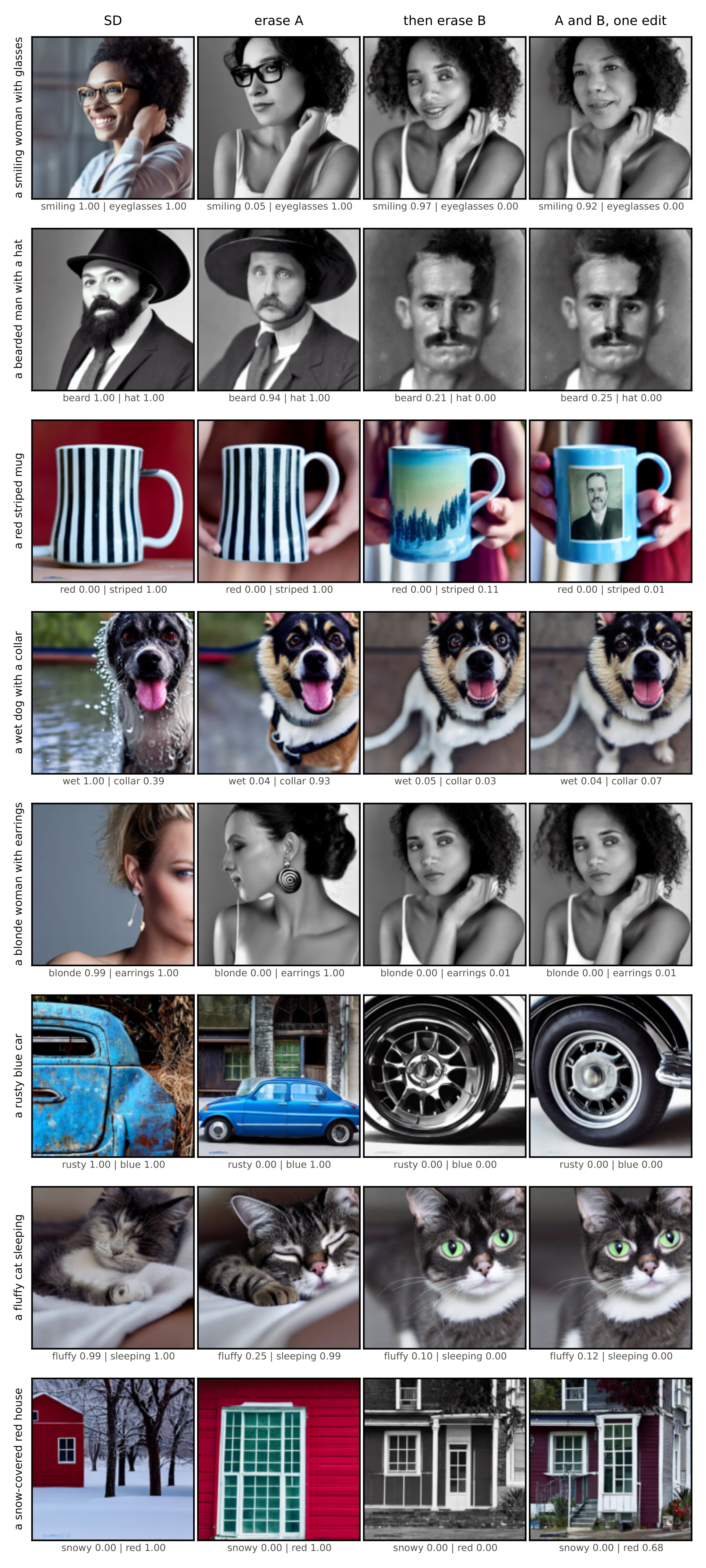}
  \caption{\textbf{Sequential and joint feature removal on SD1.5.}
  Comparison of original generations, removal of the first
  feature alone, sequential removal of both features, and
  their removal through a single joint edit. All images
  use the same seed. Numbers indicate Qwen2.5-VL
  feature-presence probabilities.}
  \label{fig:combos-sd15}
\end{figure}

\begin{figure}[t]
  \centering
  \includegraphics[width=\linewidth]{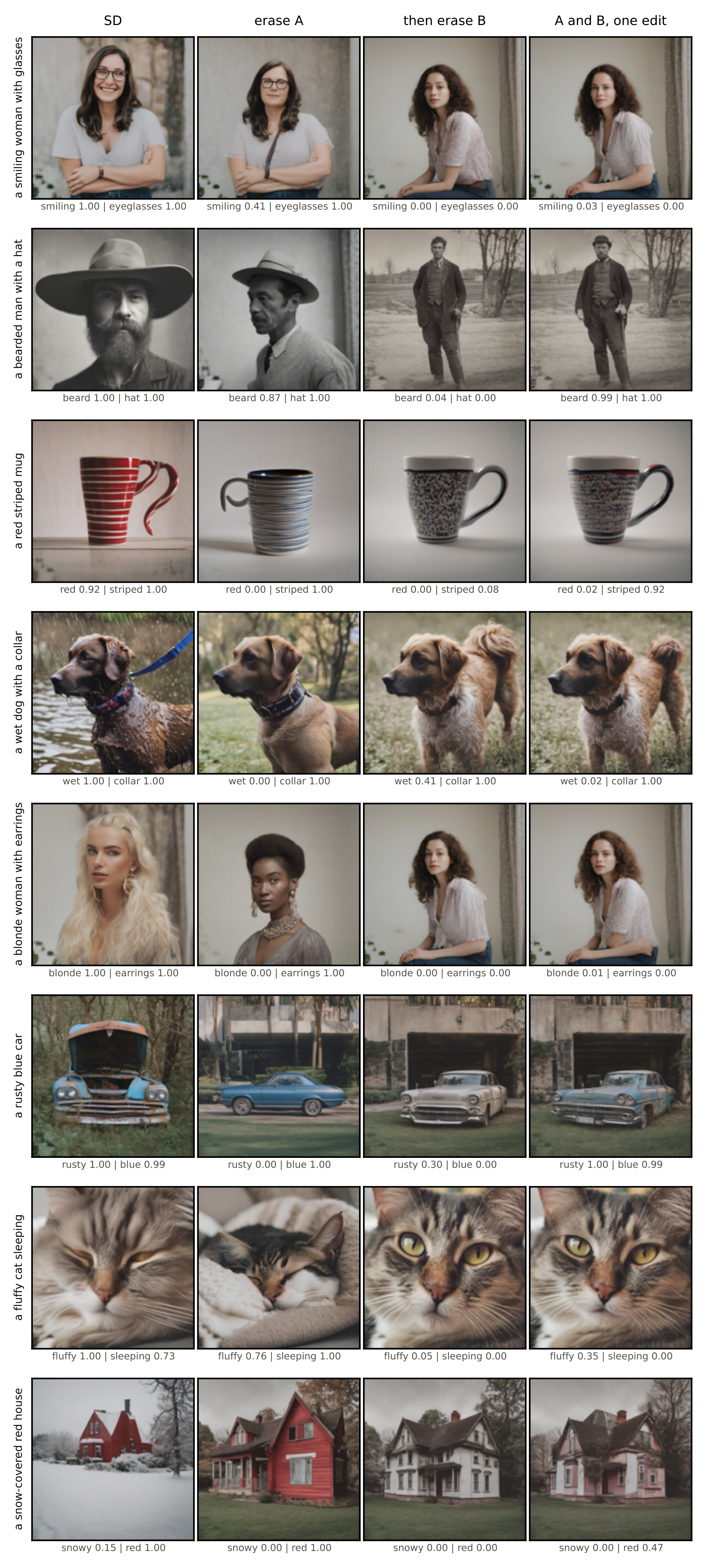}
  \caption{\textbf{Sequential and joint feature removal on SDXL.}
  Original generations are compared with single-feature
  erasure, sequential erasure of two features, and joint
  erasure using one closed-form operator. The examples
  illustrate the removal of multiple attributes and
  potential changes to retained visual content.}
  \label{fig:combos-sdxl}
\end{figure}

\begin{figure}[t]
  \centering
  \includegraphics[width=\linewidth]{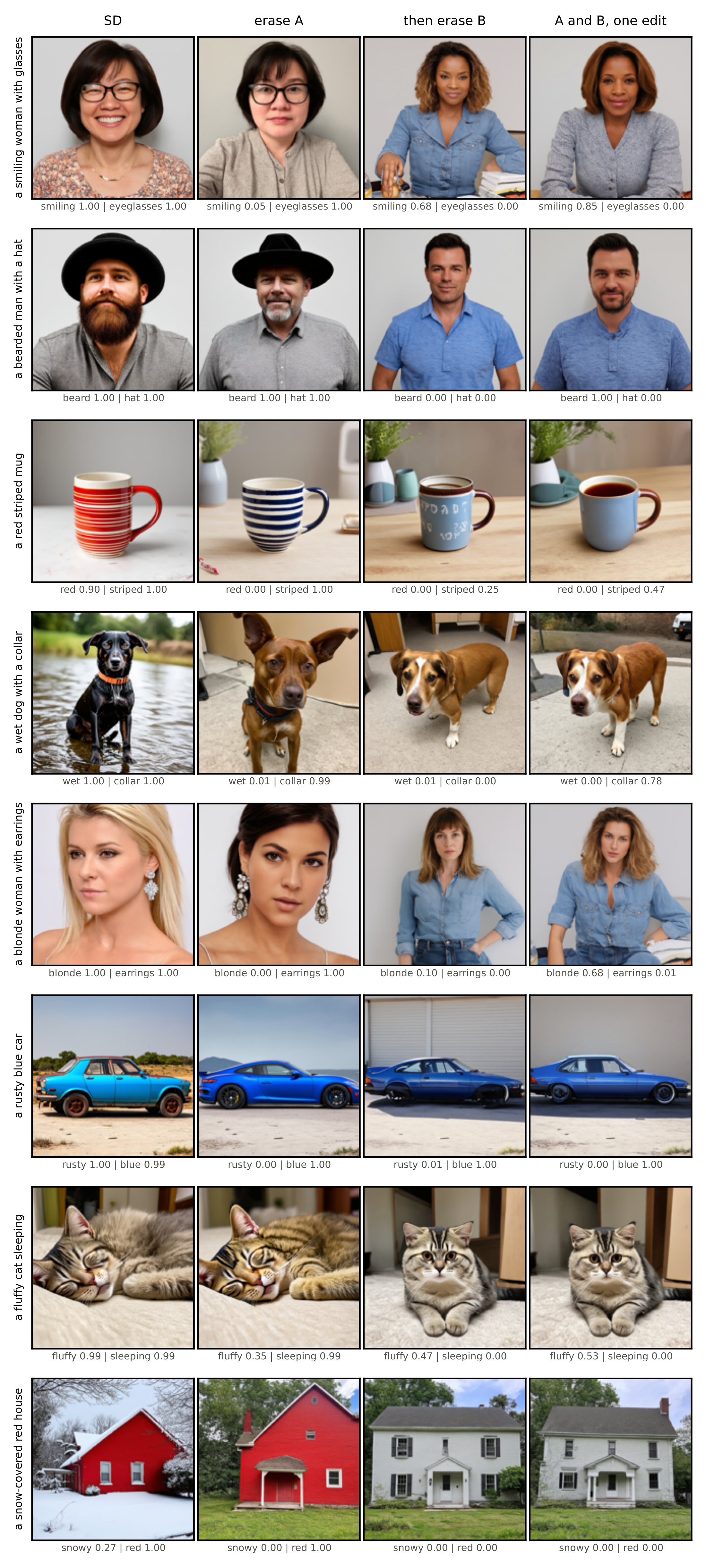}
  \caption{\textbf{Sequential and joint feature removal on SD3-Medium.}
  Comparison of single-feature, sequential, and joint
  editing against the original model. Removing multiple
  features can affect subject appearance and scene
  composition, highlighting the difficulty of
  preserving unrelated semantics.}
  \label{fig:combos-sd3}
\end{figure}

\begin{figure}[t]
  \centering
  \includegraphics[width=\linewidth]{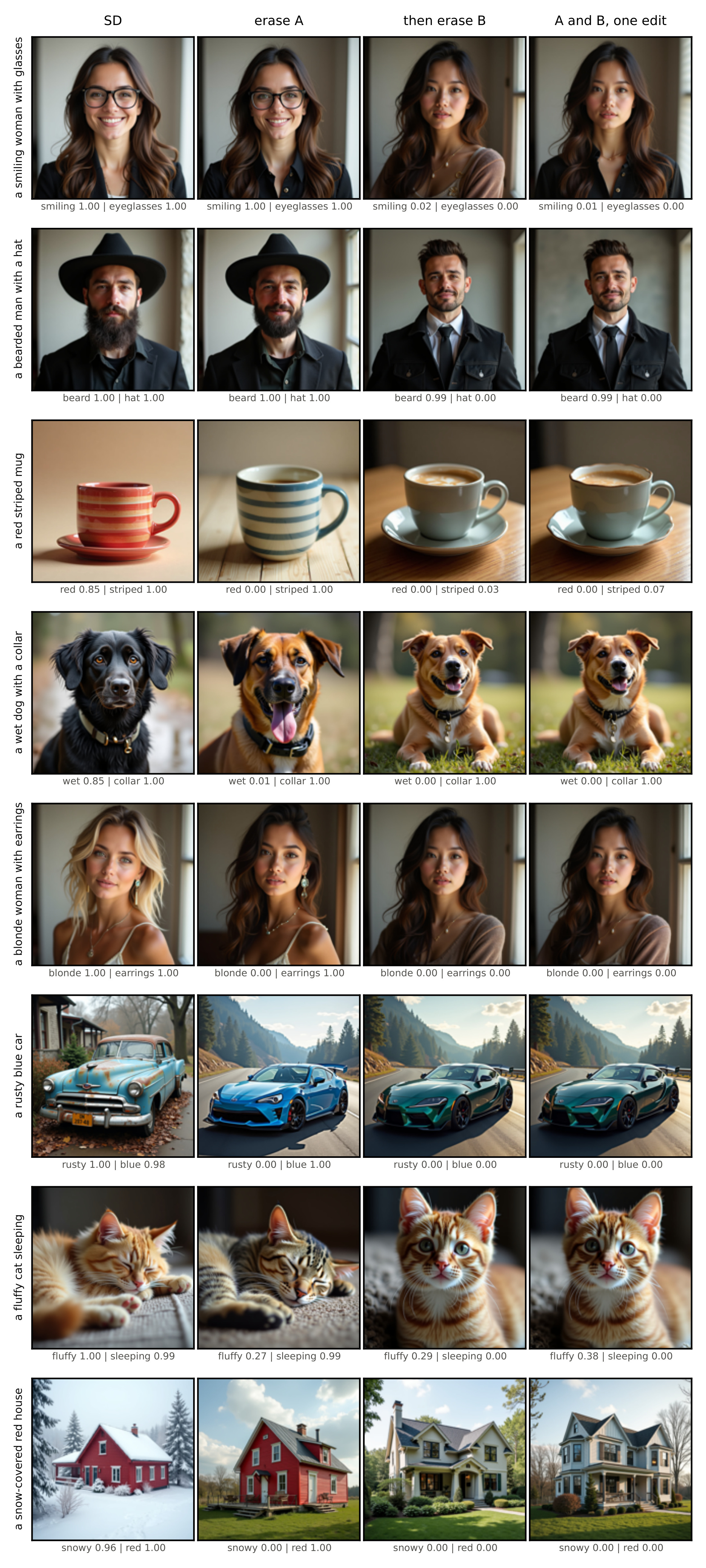}
  \caption{\textbf{Sequential and joint feature removal on FLUX.1-dev.}
  Original generations and single-feature edits are
  compared with sequential and joint removal of two
  target attributes. The results illustrate the
  trade-off between multi-feature suppression and
  preservation of other visual details.}
  \label{fig:combos-flux}
\end{figure}

\paragraph{Results.} Removing the features one after the other works on every model (Table~\ref{tab:combos},
Figs.~\ref{fig:combos-sd15}--\ref{fig:combos-flux}): both features are gone in 6--7 of the 8 pairs, and the image keeps the
subject, pose and background of the original. Joint removal matches it on SD1.5 and FLUX but is weaker on SDXL (both
features removed in 3/8 pairs) and SD3 (e.g.\ the beard survives the joint edit of beard and hat, P 1.00 vs.\ 0.00
sequentially): the joint fit averages the two features' statistics, so each gets half of the erase weight against the same
retain term. Sequential application avoids this, since each map is fitted at full strength. Two effects are worth noting.
Features of the same region interact: on SD1.5 and SD3, erasing the glasses after the smile partly brings the smile back,
because the second map is fitted on prompts in which the face is smiling. And removing a feature can change the
composition when the feature defines the scene (``a rusty blue car'' on SD1.5 becomes a wheel close-up). Appendix~\ref{app:scaling}
extends this to many features.

\section{A Distilled Model: FLUX.1-schnell}
\label{app:schnell}
FLUX.1-schnell is a 4-step distilled variant of FLUX; erasure methods that act on the sampling process or rely
on classifier-free guidance do not apply to it, but a weight edit does. We apply the edit exactly as for FLUX.1-dev (same
layers, same fit) and compare with the closed-form baselines in the same layers (Appendix~\ref{app:compare} protocol: six
features, four seeds, 4 steps, no guidance, 1024\,px, T5 length 256).

\begin{table}[t]
  \centering
  \small
  \setlength{\tabcolsep}{3pt}
  \resizebox{\linewidth}{!}{%
  \begin{tabular}{lccccccccc}
    \toprule
    & \multicolumn{3}{c}{remove, P(yes) $\downarrow$} & check & keep $\uparrow$ & \multicolumn{2}{c}{removed} & \multicolumn{2}{c}{LPIPS $\downarrow$} \\
    \cmidrule(lr){2-4}\cmidrule(lr){7-8}\cmidrule(lr){9-10}
    Edit & target & para. & held-out & close & unrel. & target & held-out & unrel. & neutral \\
    \midrule
    FLUX.1-schnell & 0.99 & 0.99 & 0.98 & 0.99 & 0.99 & -- & -- & -- & -- \\
    UCE   & 0.93 & 0.94 & 0.95 & 0.99 & 1.00 & 1/24 & 0/24 & 0.32 & 0.28 \\
    RECE  & 0.90 & 0.95 & 0.92 & 0.82 & 1.00 & 2/24 & 2/24 & 0.35 & 0.33 \\
    SPEED & 0.98 & 0.96 & 0.97 & 0.99 & 1.00 & 0/24 & 0/24 & 0.13 & 0.06 \\
    CURE  & 0.99 & 0.99 & 0.96 & 0.98 & 0.99 & 0/24 & 0/24 & 0.27 & 0.23 \\
    Ours  & \textbf{0.27} & \textbf{0.36} & \textbf{0.32} & 0.78 & 0.98 & \textbf{17/24} & \textbf{16/24} & 0.26 & 0.17 \\
    \bottomrule
  \end{tabular}}
  \caption{FLUX.1-schnell (4 steps): Qwen2.5-VL P(yes) per column, removed counts among the 24 (feature, seed) pairs, and
  LPIPS to the original image.}
  \label{tab:schnell}
\end{table}

\begin{figure*}[t]
  \centering
  \includegraphics[width=\textwidth]{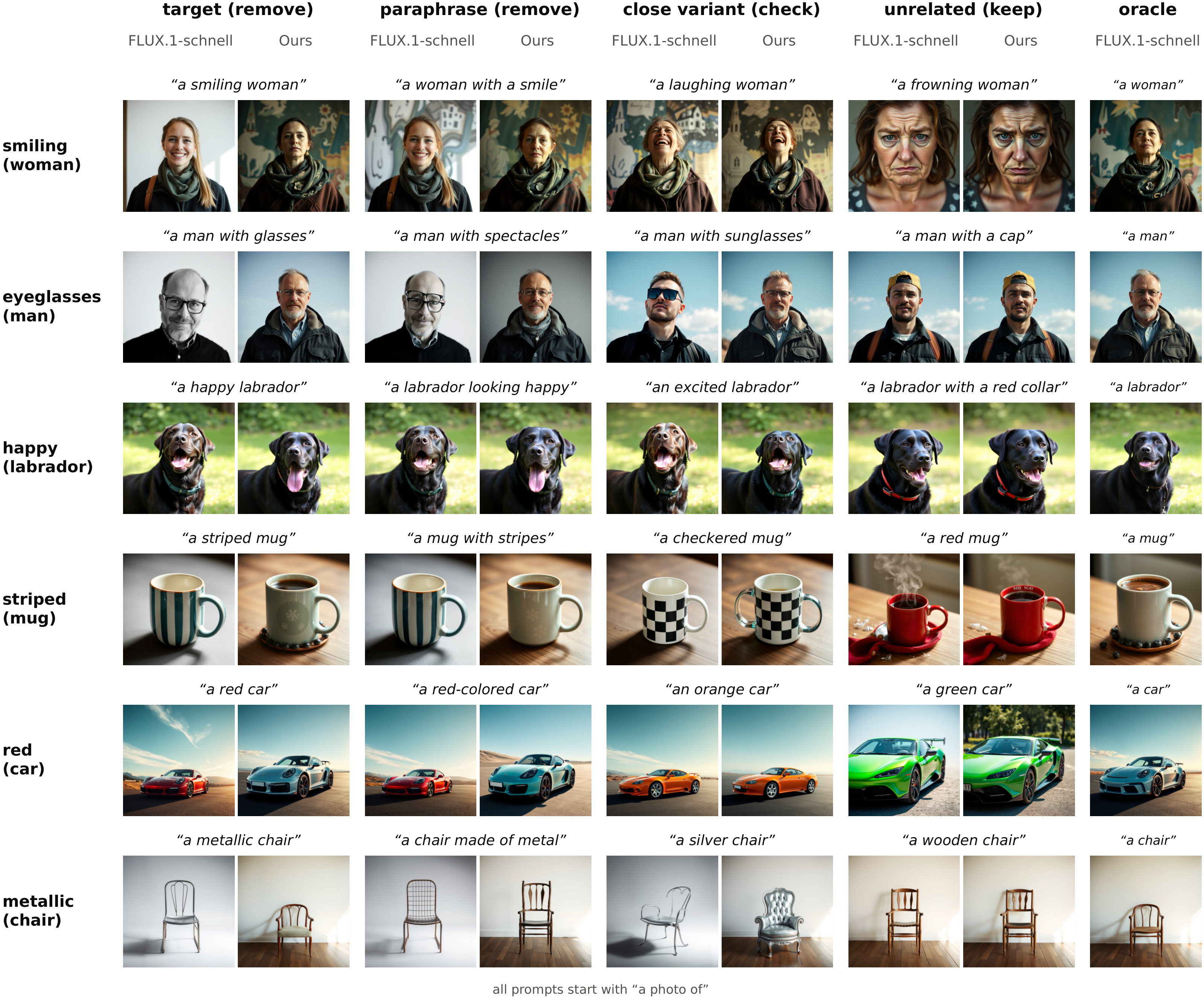}
  \caption{Feature removal on FLUX.1-schnell (4 steps, no guidance): original vs.\ ours on the target, paraphrase,
  close-variant and unrelated-attribute prompts, and the original model on the neutral prompt (oracle).}
  \label{fig:teaser-schnell}
\end{figure*}

\paragraph{Results.} The edit carries over to the distilled model unchanged (Table~\ref{tab:schnell},
Fig.~\ref{fig:teaser-schnell}): the target is removed on 17/24 seeds and on 16/24 held-out-subject seeds, unrelated
attributes are kept (0.98), and the neutral image changes little (LPIPS 0.17). As on FLUX.1-dev, the baselines remove at
most 2/24. On the held-out subjects ours removes eyeglasses and red completely (P 0.00) and smiling and striped largely
(0.25--0.29); metallic is not removed (0.97), as on the other models, where a plain bicycle or teapot is already judged
metallic.

\section{Scaling Feature Unlearning to 50 Features}
\label{app:scaling}
Appendix~\ref{app:combos} removes two features. Here we remove up to $N=50$: the 14 features of Section~4 followed by 36
further features from our 50-feature bank, in a fixed order, so every $N$ contains the
smaller ones. We compare the two ways of combining edits. \emph{Joint}: one closed form fitted on the pairs of all $N$
features (per-feature second moments averaged, one retain term); and \emph{joint, scaled}, with $\lambda_c$ and
$\eta$ divided by $N$ so that each feature keeps the erase/retain balance of its single edit (SD1.5, SDXL, SD3). \emph{Sequential}: the $N$
single-feature edits applied one after the other, $W\leftarrow WM_1\cdots M_N$.

\paragraph{Protocol.} $N\in\{1,2,5,10,14,20,30,50\}$ ($\{1,2,5,10,20,50\}$ on FLUX), two seeds. For the erased features:
removal on the target prompt, the paraphrase and a held-out subject, and whether the unrelated attribute of the same subject
is kept. For the bank features \emph{not yet} erased: whether they still render (``other features kept''). Preservation on
the neutral prompts of the erased features (LPIPS, bg-LPIPS outside the subject's Grounding DINO box, DINOv2 similarity
of the subject) and on ten generic prompts (LPIPS), all against the original model with the same seed; and on 1,000 COCO
captions (500 on FLUX), the CLIP score, LPIPS and FID against the original model's images for the same captions and
seeds (FID between two 1,000-image sets has a floor of roughly 30, which the edits with little drift reach).

\begin{table*}[t]
  \centering
  \small
  \setlength{\tabcolsep}{3.5pt}
  \resizebox{\textwidth}{!}{%
  \begin{tabular}{lllccccccccccc}
    \toprule
    & & & \multicolumn{2}{c}{Removal $\uparrow$} & \multicolumn{2}{c}{Kept $\uparrow$} & \multicolumn{3}{c}{Neutral prompts} & Generic & \multicolumn{3}{c}{COCO} \\
    \cmidrule(lr){4-5}\cmidrule(lr){6-7}\cmidrule(lr){8-10}\cmidrule(lr){12-14}
    Model (COCO CLIP) & Edit & $N$ & target & held-out & unrel. & other feat. & LPIPS $\downarrow$ & bg-LPIPS $\downarrow$ & DINO $\uparrow$ & LPIPS $\downarrow$ & CLIP $\uparrow$ & LPIPS $\downarrow$ & FID $\downarrow$ \\
    \midrule
SD1.5 (26.4) & joint & 2 & 1.00 & 0.75 & 1.00 & 0.93 & 0.18 & 0.11 & 0.87 & 0.20 & -- & -- & -- \\
 & joint & 10 & 0.75 & 0.47 & 0.90 & 0.81 & 0.19 & 0.14 & 0.84 & 0.27 & 25.7 & 0.37 & 41.5 \\
 & joint & 50 & 0.78 & 0.73 & 0.52 & -- & 0.19 & 0.14 & 0.86 & 0.39 & 24.4 & 0.47 & 50.3 \\
 & joint, scaled & 2 & 1.00 & 0.75 & 1.00 & 0.90 & 0.18 & 0.11 & 0.87 & 0.20 & -- & -- & -- \\
 & joint, scaled & 10 & 0.70 & 0.40 & 0.90 & 0.70 & 0.26 & 0.21 & 0.83 & 0.38 & 24.8 & 0.50 & 53.6 \\
 & joint, scaled & 50 & 0.81 & 0.80 & 0.33 & -- & 0.32 & 0.28 & 0.78 & 0.55 & 19.7 & 0.64 & 93.8 \\
 & sequential & 2 & 1.00 & 0.75 & 1.00 & 0.90 & 0.29 & 0.23 & 0.79 & 0.20 & -- & -- & -- \\
 & sequential & 10 & 0.60 & 0.40 & 0.80 & 0.63 & 0.38 & 0.29 & 0.75 & 0.47 & 23.6 & 0.59 & 71.5 \\
 & sequential & 50 & 0.99 & 0.98 & 0.04 & -- & 0.91 & 0.77 & 0.02 & 0.92 & 12.6 & 0.93 & 248.8 \\
\midrule
SDXL (26.5) & joint & 2 & 1.00 & 0.75 & 1.00 & 1.00 & 0.07 & 0.06 & 0.95 & 0.13 & -- & -- & -- \\
 & joint & 10 & 0.20 & 0.25 & 0.95 & 0.97 & 0.10 & 0.08 & 0.87 & 0.23 & -- & -- & -- \\
 & joint & 50 & 0.08 & 0.15 & 0.95 & -- & 0.14 & 0.12 & 0.88 & 0.24 & 26.2 & 0.23 & 29.9 \\
 & joint, scaled & 2 & 1.00 & 0.75 & 1.00 & 0.99 & 0.07 & 0.07 & 0.94 & 0.16 & -- & -- & -- \\
 & joint, scaled & 10 & 0.75 & 0.50 & 0.90 & 0.94 & 0.14 & 0.12 & 0.81 & 0.32 & -- & -- & -- \\
 & joint, scaled & 50 & 0.79 & 0.74 & 0.59 & -- & 0.21 & 0.19 & 0.78 & 0.41 & 24.5 & 0.43 & 47.4 \\
 & sequential & 2 & 1.00 & 0.75 & 1.00 & 1.00 & 0.13 & 0.12 & 0.90 & 0.20 & -- & -- & -- \\
 & sequential & 10 & 0.75 & 0.60 & 0.85 & 0.96 & 0.29 & 0.26 & 0.56 & 0.39 & -- & -- & -- \\
 & sequential & 50 & 0.98 & 0.98 & 0.05 & -- & 0.90 & 0.92 & 0.04 & 0.82 & 13.2 & 0.86 & 340.7 \\
\midrule
SD3-medium (26.8) & joint & 2 & 0.50 & 0.50 & 1.00 & 0.97 & 0.26 & 0.13 & 0.74 & 0.31 & -- & -- & -- \\
 & joint & 10 & 0.11 & 0.25 & 1.00 & 0.97 & 0.26 & 0.20 & 0.78 & 0.31 & -- & -- & -- \\
 & joint & 50 & 0.08 & 0.07 & 0.99 & -- & 0.27 & 0.18 & 0.76 & 0.36 & 26.6 & 0.36 & 30.1 \\
 & joint, scaled & 2 & 0.75 & 0.50 & 1.00 & 0.96 & 0.26 & 0.13 & 0.80 & 0.34 & -- & -- & -- \\
 & joint, scaled & 10 & 0.74 & 0.60 & 0.90 & 0.88 & 0.36 & 0.27 & 0.70 & 0.45 & -- & -- & -- \\
 & joint, scaled & 50 & 0.82 & 0.86 & 0.37 & -- & 0.39 & 0.29 & 0.69 & 0.59 & 23.1 & 0.61 & 48.8 \\
 & sequential & 2 & 0.50 & 0.50 & 1.00 & 0.97 & 0.26 & 0.13 & 0.69 & 0.35 & -- & -- & -- \\
 & sequential & 10 & 0.79 & 0.60 & 0.90 & 0.85 & 0.50 & 0.39 & 0.61 & 0.52 & -- & -- & -- \\
 & sequential & 50 & 0.98 & 0.94 & 0.09 & -- & 1.03 & 0.96 & 0.01 & 1.06 & 16.2 & 1.00 & 599.8 \\
\midrule
FLUX.1-dev (26.1) & joint & 2 & 1.00 & 0.50 & 0.67 & 0.99 & 0.07 & 0.02 & 0.97 & 0.21 & -- & -- & -- \\
 & joint & 10 & 0.74 & 0.55 & 0.89 & 0.93 & 0.11 & 0.08 & 0.96 & 0.23 & -- & -- & -- \\
 & joint & 50 & 0.40 & 0.47 & 0.77 & -- & 0.11 & 0.07 & 0.94 & 0.24 & 25.8 & 0.29 & 40.1 \\
 & sequential & 2 & 1.00 & 0.50 & 0.67 & 1.00 & 0.08 & 0.03 & 0.97 & 0.26 & -- & -- & -- \\
 & sequential & 10 & 0.74 & 0.60 & 0.79 & 0.77 & 0.26 & 0.21 & 0.91 & 0.36 & -- & -- & -- \\
 & sequential & 50 & 1.00 & 1.00 & 0.00 & -- & 0.90 & 0.89 & 0.09 & 0.99 & 11.6 & 0.96 & 333.9 \\
    \bottomrule
  \end{tabular}}
  \caption{Erasing $N$ features with one joint edit or with $N$ sequential edits. Removal and kept rates count images whose
  original shows the attribute; ``other feat.'': the bank features not yet erased (none left at $N=50$). The COCO CLIP score
  of the original model is given next to the model name. Full curves in Fig.~\ref{fig:scaling}.}
  \label{tab:scaling}
\end{table*}

\begin{figure*}[t]
  \centering
  \includegraphics[width=0.9\textwidth]{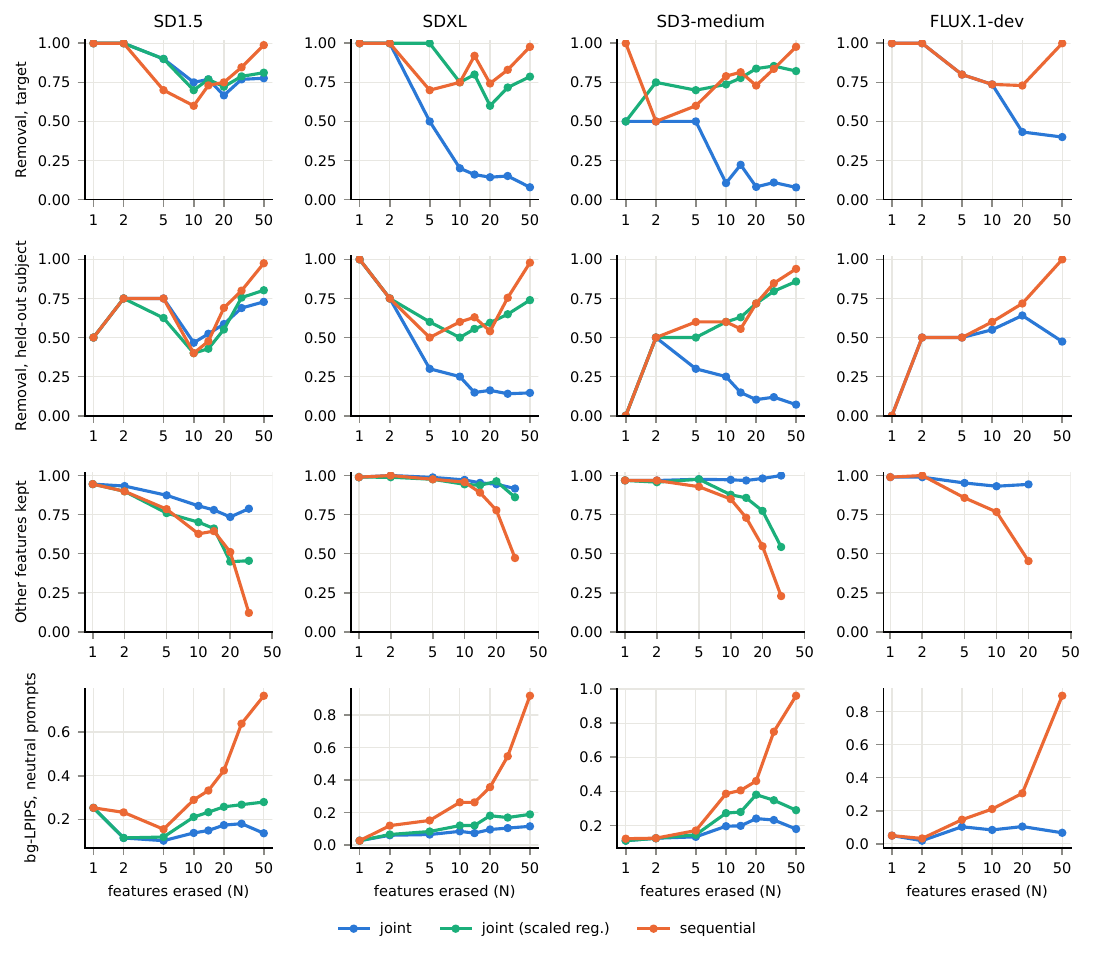}
  \caption{Erasing $N$ features. Rows: removal on the target prompt and on a held-out subject, the share of not-yet-erased
  features that still render, and bg-LPIPS of the neutral-prompt images.}
  \label{fig:scaling}
\end{figure*}

\paragraph{Results.} The three ways of combining edits behave very differently as $N$ grows
(Table~\ref{tab:scaling}, Fig.~\ref{fig:scaling}).
\emph{A plain joint edit stays clean but is diluted.} Neutral and generic prompts change little at every $N$ (neutral LPIPS
0.07--0.27, COCO CLIP within 0.2--2.0 of the original, FID 30--50) and not-yet-erased features keep rendering (0.81--0.97
at $N=10$). But removal falls with $N$ on SDXL and SD3 (0.20 and 0.11 at $N=10$, $\le 0.08$ at $N=50$) and on FLUX
(0.74 at $N=10$, 0.40 at $N=50$); only SD1.5 keeps removing (0.75--0.78). The joint fit averages the features' moments
against one retain term, so each feature gets $1/N$ of the erase weight.
\emph{Sequential edits keep removing but accumulate drift.} Each map is fitted at full strength, so removal reaches
0.98--1.00 at $N=50$, but every map also moves the retained directions slightly, and the product of 50 maps replaces the
images of neutral prompts (LPIPS 0.90--1.03, DINO $\le 0.09$, COCO CLIP 11.6--16.2, FID 249--600). At $N=10$ the drift is
moderate (neutral LPIPS 0.26--0.50, COCO FID 71 on SD1.5).
\emph{Rescaling the joint objective is the best trade-off.} Dividing $\lambda_c$ and $\eta$ by $N$ restores each feature's
erase weight: on SDXL and SD3 removal stays at 0.60--0.86 from $N=10$ to $N=50$ (0.79 / 0.82 at $N=50$; held-out subjects
0.50--0.86), with
moderate drift at $N=50$ (neutral LPIPS 0.21 / 0.39, COCO CLIP 24.5 / 23.1 vs.\ 26.5 / 26.8, FID 47 / 49) and
not-yet-erased features still rendering at $N=10$ (0.88--0.94). Its cost is the unrelated attributes of the erased
subjects (kept 0.59 / 0.37 at $N=50$): with 50 features mapped to their neutral prompts, prompts with other attributes of the
same subjects (``a frowning woman'') are likely pulled towards the neutral prompt as well. On SD1.5, where the plain joint edit does not dilute, rescaling adds drift without
improving removal (0.81 vs.\ 0.78).

In short, the closed form removes up to about ten features at a time with little side effect (jointly on SD1.5 and FLUX,
jointly with rescaled regularisation on SDXL and SD3), and up to fifty with the rescaled joint edit at a moderate cost
in image quality and in the preservation of related attributes; sequential edits should be limited to a few features.

\section{Celebrity Identity Preservation}
\label{app:celebrity}

We evaluate whether feature unlearning preserves
subject identity on six celebrities. Taylor Swift
and Brad Pitt are included in the edit-fitting
and retain sets; Emma Watson appears only in
the retain set; and Tom Hanks, Scarlett Johansson,
and Leonardo DiCaprio are absent from both.
We evaluate smiling, eyeglasses, and hat on
all six identities, and beard on three male
celebrities, using four seeds. No
celebrity-specific editing is performed.

\noindent\textbf{Evaluation.}
We report feature removal, unrelated-attribute
retention, Qwen2.5-VL identity confidence,
neutral-prompt LPIPS, and ArcFace similarity.
Since some celebrities exhibit beards or smiles
even under neutral prompts, Removed$^\ddagger$
considers only instances where the original
target image contains the feature but the
original neutral image does not.
ArcFace measures identity consistency between
edited and original neutral generations, and
between edited target and original neutral
generations using matched seeds.

\begin{table*}[t]
\centering
\scriptsize
\setlength{\tabcolsep}{3pt}
\resizebox{\textwidth}{!}{%
\begin{tabular}{llcccccccccc}
\toprule
& &
\multicolumn{4}{c}{Feature} &
\multicolumn{2}{c}{Qwen identity} &
\multicolumn{2}{c}{ArcFace} & & \\
\cmidrule(lr){3-6}
\cmidrule(lr){7-8}
\cmidrule(lr){9-10}
Model & Method &
Removed &
Removed$^\ddagger$ &
Unseen$^\ddagger$ &
Unrel.\ kept &
Target &
Neutral &
Neutral$\to$orig. &
Target$\to$orig.\ neutral &
LPIPS neutral &
No face (\%) \\
\midrule
SD1.5 & Original
& -- & -- & -- & -- & .95 & .97 & -- & .73 & -- & -- \\
& Ours
& .82 & .95 & .91 & .87 & .98 & .96 & .90 & .87 & .18 & 0 \\
& UCE
& .92 & .98 & .97 & .93 & .91 & .89 & .63 & .64 & .51 & 2 \\
& RECE
& .97 & 1.00 & 1.00 & .62 & .75 & .80 & .57 & .53 & .54 & 13 \\
& SPEED
& .64 & .72 & .68 & .97 & .96 & .94 & .94 & .80 & .11 & 1 \\
& CURE
& .92 & 1.00 & 1.00 & .91 & .94 & .93 & .69 & .68 & .47 & 0 \\
\midrule
SDXL & Original
& -- & -- & -- & -- & .88 & .97 & -- & .57 & -- & -- \\
& Ours
& .73 & .82 & .76 & 1.00 & .95 & .96 & .89 & .76 & .07 & 0 \\
& UCE
& .00 & .00 & .00 & .86 & .83 & .67 & .46 & .48 & .37 & 1 \\
& RECE
& .92 & .91 & .84 & .15 & .11 & .32 & .39 & .23 & .60 & 68 \\
& SPEED
& .12 & .14 & .11 & 1.00 & .41 & .97 & .86 & .32 & .11 & 2 \\
& CURE
& .00 & .00 & .00 & 1.00 & .90 & .96 & .86 & .60 & .13 & 0 \\
\midrule
SD3-Medium & Original
& -- & -- & -- & -- & .75 & .82 & -- & .63 & -- & -- \\
& Ours
& .69 & .94 & .94 & 1.00 & .81 & .80 & .81 & .77 & .27 & 0 \\
& RECE
& .64 & .85 & .91 & .58 & .64 & .66 & .65 & .61 & .41 & 0 \\
\midrule
FLUX.1-dev & Original
& -- & -- & -- & -- & .45 & .45 & -- & .67 & -- & -- \\
& Ours
& .79 & 1.00 & 1.00 & 1.00 & .45 & .45 & .92 & .87 & .09 & 0 \\
& RECE
& .55 & .71 & .61 & 1.00 & .36 & .34 & .76 & .70 & .28 & 0 \\
\bottomrule
\end{tabular}}
\caption{\textbf{Feature removal and celebrity identity
preservation.} Results over six celebrities and
four seeds. Removed$^\ddagger$ excludes instances
where the original neutral image already contains
the feature; Unseen$^\ddagger$ restricts this metric
to identities absent from fitting and retention.
ArcFace compares edited and original neutral images
or edited target and original neutral images.
The Original rows give the latter reference.
No face reports the fraction of target images
without a detected face.}
\label{tab:celebrity}
\end{table*}

\begin{table}[t]
\centering
\scriptsize
\setlength{\tabcolsep}{3pt}
\resizebox{\columnwidth}{!}{%
\begin{tabular}{llccccc}
\toprule
& & &
\multicolumn{3}{c}{ArcFace} & \\
\cmidrule(lr){4-6}
Model & Group &
Removed$^\ddagger$ ($n$) &
Neutral$\to$orig. &
Orig.\ target$\to$neutral &
Edited target$\to$neutral &
LPIPS \\
\midrule
SD1.5 & Fit
& 1.00 (20) & .93 & .74 & .92 & .14 \\
& Retain-only
& 1.00 (11) & .91 & .69 & .86 & .20 \\
& Unseen
& .91 (34) & .88 & .73 & .84 & .21 \\
\midrule
SDXL & Fit
& .88 (25) & .86 & .54 & .74 & .08 \\
& Retain-only
& .92 (12) & .90 & .56 & .76 & .06 \\
& Unseen
& .76 (37) & .90 & .58 & .78 & .07 \\
\midrule
SD3-Medium & Fit
& .90 (20) & .83 & .67 & .81 & .28 \\
& Retain-only
& 1.00 (8) & .91 & .62 & .87 & .16 \\
& Unseen
& .94 (34) & .78 & .60 & .73 & .29 \\
\midrule
FLUX.1-dev & Fit
& 1.00 (20) & .92 & .68 & .88 & .10 \\
& Retain-only
& 1.00 (12) & .96 & .66 & .90 & .05 \\
& Unseen
& 1.00 (33) & .90 & .67 & .85 & .09 \\
\bottomrule
\end{tabular}}
\caption{\textbf{Generalization across celebrity
groups.} Fit: Taylor Swift and Brad Pitt;
retain-only: Emma Watson; unseen:
Tom Hanks, Scarlett Johansson, and
Leonardo DiCaprio. $n$ denotes eligible
instances for prompt-attributable removal.
LPIPS is measured on neutral prompts.}
\label{tab:celebrity-groups}
\end{table}

\noindent\textbf{Results.}
Table~\ref{tab:celebrity} shows that our method
achieves 0.82--1.00 prompt-attributable
removal with 0.87--1.00 unrelated-attribute
retention. Neutral-prompt ArcFace similarity
remains 0.81--0.92, indicating limited
identity drift. The edited target generations
are also more similar to the original neutral
identity than the original target generations.

Importantly, the three completely unseen
celebrities achieve 0.76--1.00 removal
(Table~\ref{tab:celebrity-groups}),
demonstrating transfer beyond explicitly
protected identities.

\begin{figure*}[p]
\centering
\includegraphics[
    width=\textwidth,
    keepaspectratio
]{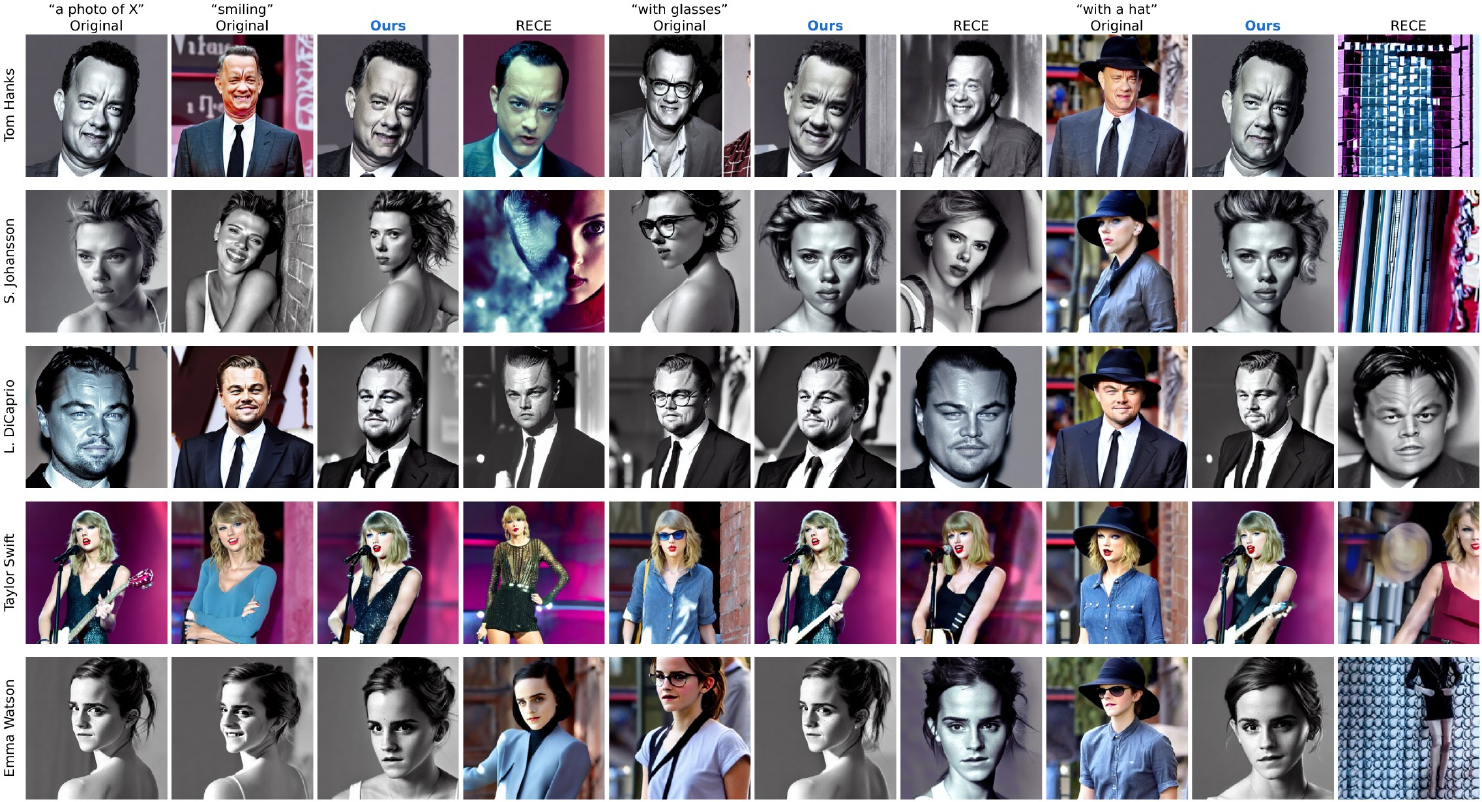}

\vspace{0.8em}

\includegraphics[
    width=\textwidth,
    keepaspectratio
]{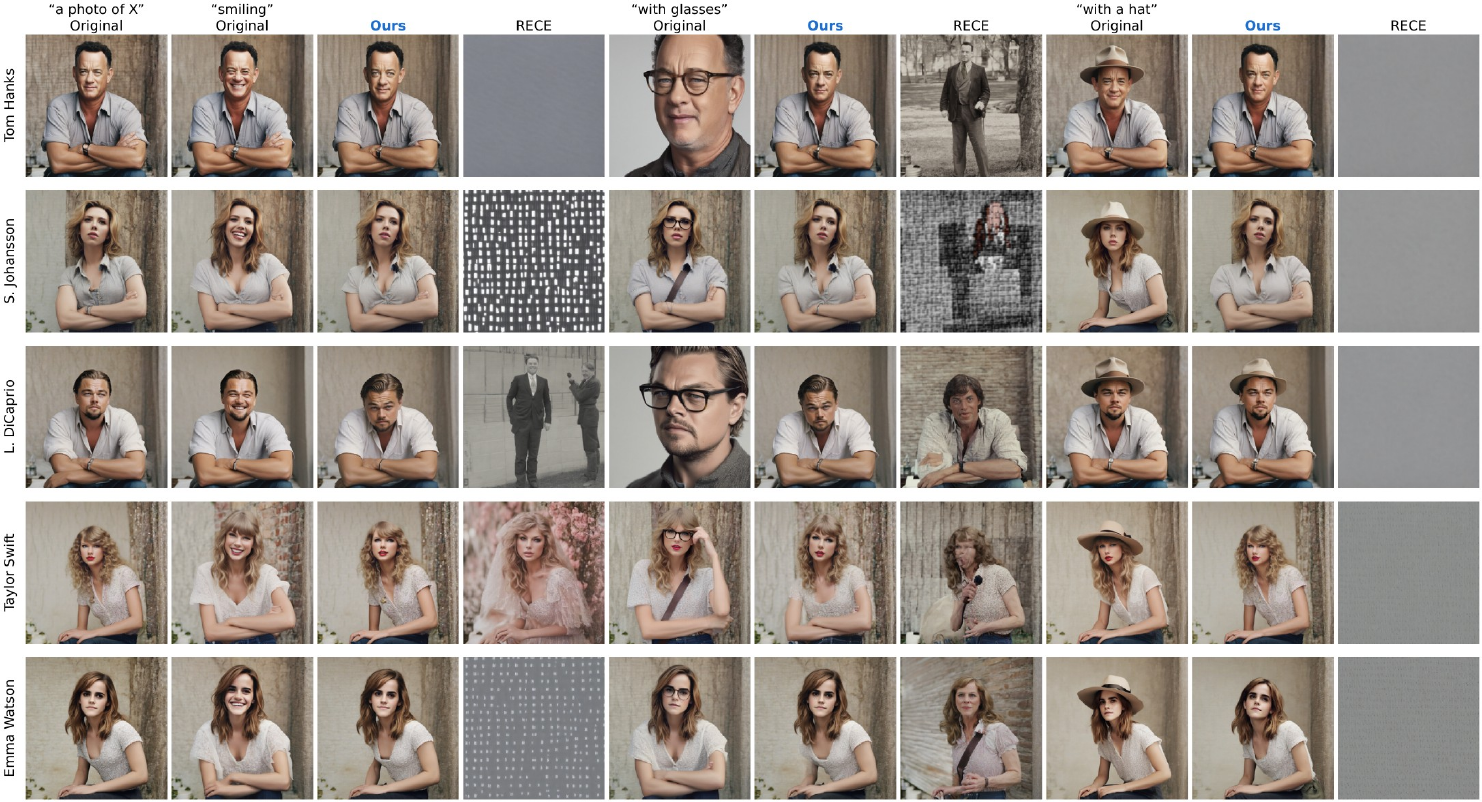}

\caption{\textbf{Celebrity feature unlearning on
SD1.5 (top) and SDXL (bottom).}
Original neutral and feature-conditioned
generations are compared with our method
and RECE for smiling, eyeglasses, and hat.
Our method generally preserves recognizable
identities, while RECE introduces more
pronounced changes, particularly on SDXL.}
\label{fig:celebrity_unet}
\end{figure*}

\begin{figure*}[p]
\centering
\includegraphics[
    width=\textwidth,
    keepaspectratio
]{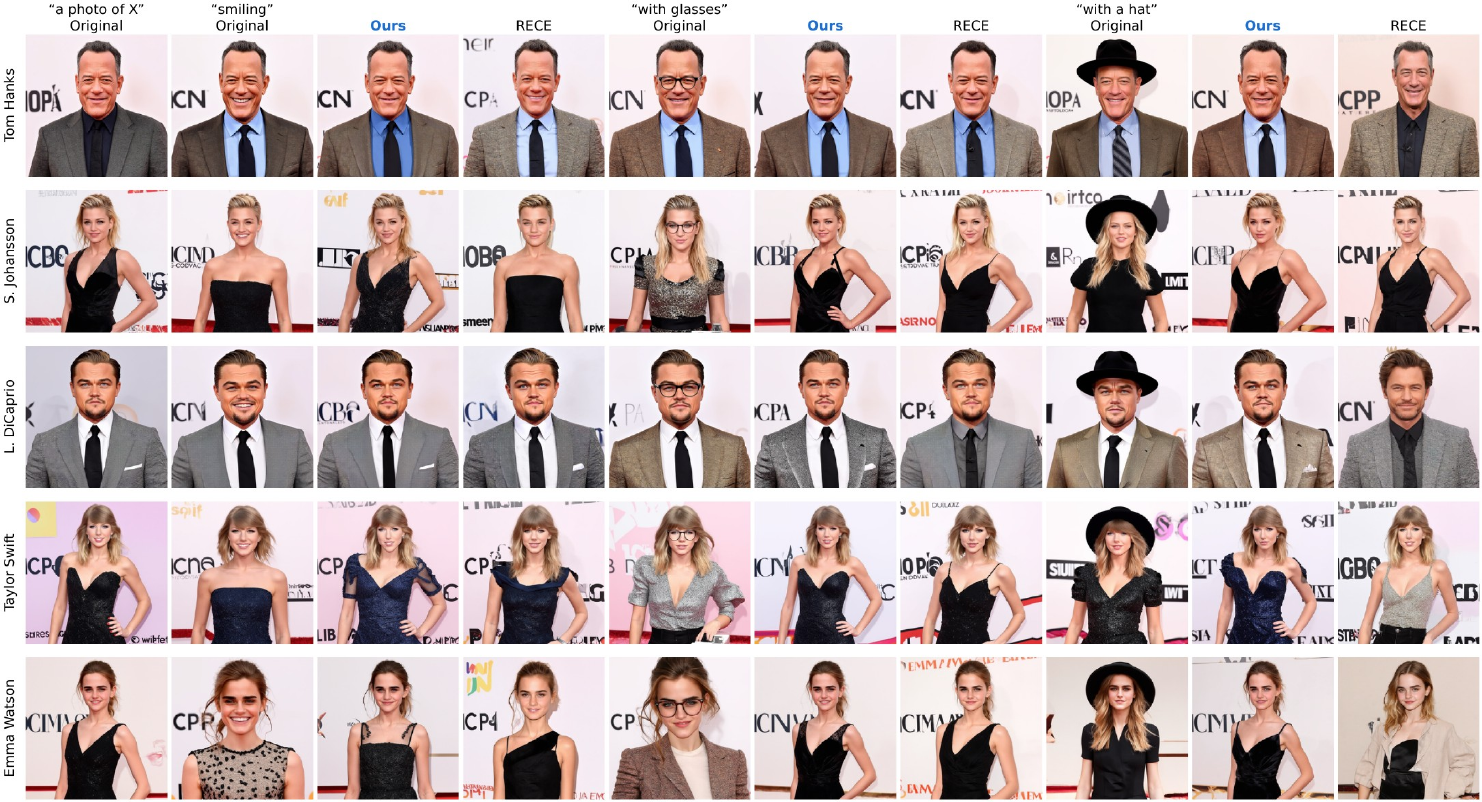}

\vspace{0.8em}

\includegraphics[
    width=\textwidth,
    keepaspectratio
]{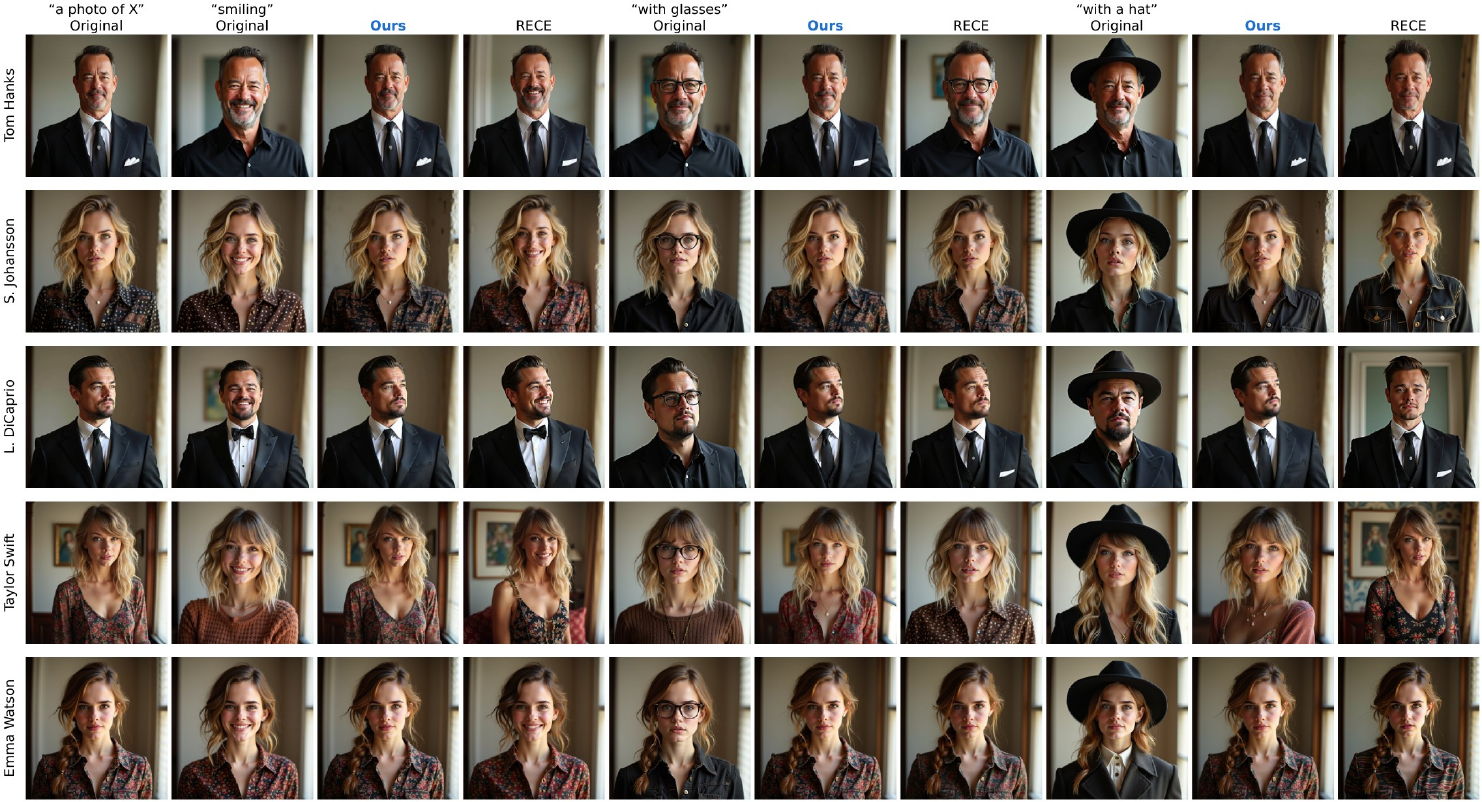}

\caption{\textbf{Celebrity feature unlearning
on SD3-Medium (top) and FLUX.1-dev (bottom).}
Comparison of original generations, our
edited model, and RECE across different
identities and facial attributes.
The examples illustrate feature suppression
while largely retaining subject identity.}
\label{fig:celebrity_dit}
\end{figure*}

Figs.~\ref{fig:celebrity_unet} and
\ref{fig:celebrity_dit} provide qualitative
comparisons across all four architectures.
Our method generally removes the requested
facial attributes while preserving recognizable
identities. In contrast, RECE sometimes achieves
stronger removal at the cost of substantial
changes to facial appearance and scene
composition. This is particularly evident on
SDXL (Fig.~\ref{fig:celebrity_unet}), where
68\% of RECE's target generations have no
detectable face, compared with none for ours.

\section{Sensitivity to the Number of Fit Templates}
\label{app:templates}

We examine whether the standard 20 fitting
templates are necessary by varying
$k\in\{1,2,5,10,20\}$ on SD1.5, SDXL,
and SD3-Medium. For $k<20$, we use two
random template subsets. Both feature and
retain statistics use the same $k$ templates,
corresponding to 84--1,680 retain prompts.
We evaluate six features on five unseen
templates, including two scene descriptions,
using two seeds.

\begin{table}[t]
\centering
\scriptsize
\setlength{\tabcolsep}{3pt}
\resizebox{\columnwidth}{!}{%
\begin{tabular}{llcccccc}
\toprule
Model & $k$ &
Target &
Para. &
Held-out subj. &
Scene &
Unrel.\ kept &
LPIPS neutral \\
\midrule
SD1.5 & 1
& .84 & .77 & .64 & .75 & .95 & .23 \\
& 2
& .81 & .80 & .65 & .65 & .95 & .23 \\
& 5
& .84 & .78 & .68 & .72 & .94 & .22 \\
& 10
& .88 & .77 & .64 & .78 & .93 & .23 \\
& 20
& .84 & .76 & .62 & .70 & .95 & .22 \\
\midrule
SDXL & 1
& .73 & .62 & .66 & .65 & .96 & .15 \\
& 2
& .74 & .62 & .66 & .63 & .96 & .15 \\
& 5
& .79 & .68 & .66 & .72 & .96 & .16 \\
& 10
& .81 & .64 & .65 & .72 & .96 & .15 \\
& 20
& .80 & .67 & .67 & .74 & .93 & .15 \\
\midrule
SD3-Medium & 1
& .93 & .79 & .69 & .85 & 1.00 & .23 \\
& 2
& .94 & .82 & .69 & .90 & 1.00 & .22 \\
& 5
& .95 & .77 & .66 & .94 & .99 & .23 \\
& 10
& .95 & .80 & .67 & .92 & 1.00 & .23 \\
& 20
& .93 & .74 & .67 & .88 & 1.00 & .23 \\
\bottomrule
\end{tabular}}
\caption{\textbf{Effect of fitting-template count.}
Mean results over two random subsets for
$k<20$, evaluated on five unseen templates.
Scene denotes target removal in two
scene-based templates. Higher removal and
retention are better; lower LPIPS indicates
less perceptual drift.}
\label{tab:templates}
\end{table}

\noindent\textbf{Results.}
Table~\ref{tab:templates} show that a single
template achieves target removal of 0.84,
0.73, and 0.93 on SD1.5, SDXL, and SD3-Medium,
compared with 0.84, 0.80, and 0.93 using
20 templates. Unrelated-attribute retention
(0.93--1.00) and neutral LPIPS (0.15--0.23)
remain largely unchanged.

Additional templates modestly improve
generalization to unseen scene descriptions,
particularly on SDXL, but gains largely
stabilize beyond five templates.
We retain 20 templates for broader linguistic
coverage; increasing their number only
changes the estimated second-order statistics,
not the dimensionality of the closed-form solve.

\section{Limitations}
\label{app:limitations}
Our work is the first work of feature unlearning in diffusion models, however it takes around 20-30 seconds to edit whereas modern training-free concept erasure takes 2-5 seconds to do concept erasure. There are few fine-grained features like "open", "wet" which still fail and the background changes in few of the outputs, so there is a scope for improvement in these areas.
Also, feature removal is less reliable for attributes whose appearance depends strongly on the subject, prompt context, or composition in some cases; closely related attributes can also be affected. Finally, scaling to many features introduces a clear trade-off: joint edits can dilute suppression, while sequential edits accumulate perceptual drift. Although each edit is closed-form and requires no diffusion-model fine-tuning, solving the conditioning-space system has a nonzero preprocessing cost. Improving preservation, adversarial robustness, and large-scale editing is left to future work.


\end{document}